\documentclass[twoside]{article}

\usepackage[preprint]{aistats2026}
\usepackage[utf8]{inputenc} 
\usepackage[T1]{fontenc}    
\usepackage{hyperref}       
\usepackage{url}            
\usepackage{booktabs}       
\usepackage{amsfonts}       
\usepackage{nicefrac}       
\usepackage{microtype}      
\usepackage{xcolor}         

\usepackage{graphicx}
\usepackage[numbers]{natbib}
\usepackage{subcaption}
\usepackage{amsmath}
\usepackage{amssymb}
\usepackage{mathtools}
\usepackage{amsthm}
\usepackage{algorithm}
\usepackage{algorithmic}
\usepackage{multirow}
\usepackage{enumitem}
\usepackage{comment}
\usepackage{tabularx}
\usepackage{makecell}
\usepackage{pifont}
\usepackage[table]{xcolor}

\usepackage{tikz}
\usetikzlibrary{positioning,arrows.meta}

\theoremstyle{plain}
\newtheorem{theorem}{Theorem}[section]
\newtheorem{proposition}[theorem]{Proposition}
\newtheorem{lemma}[theorem]{Lemma}

\theoremstyle{definition}
\newtheorem{definition}[theorem]{Definition}

\theoremstyle{remark}
\newtheorem{remark}[theorem]{Remark}

\graphicspath{ {./images/} }

\newcommand{\norm}[1]{\left\| #1 \right\|}

\def\pd<#1>{\left\langle #1 \right\rangle}
\def\pow[#1,#2]{#1^{(#2)}}
\def\tensor[#1,#2]{#1^{\otimes #2}}

\newcommand{\rd}{\mathrm{d}}
\renewcommand{\d}{\mathrm{d}}

\newcommand{\bE}{\mathbb{E}}

\newcommand{\bP}{\mathbb{P}}
\newcommand{\bR}{\mathbb{R}}

\newcommand{\cF}{\mathcal{F}}

\newcommand{\cH}{\mathcal{H}}

\newcommand{\cP}{\mathcal{P}}
\newcommand{\cR}{\mathcal{R}}
\newcommand{\cT}{\mathcal{T}}
\newcommand{\cX}{\mathcal{X}}
\newcommand{\cY}{\mathcal{Y}}

\newcommand{\KL}{\mathrm{KL}}
\newcommand{\TV}{\mathrm{TV}}

\input{macros/environments}

\newcommand{\TODO}{\textcolor{red}{TODO}}

\begin{document}

%

%
\runningtitle{Semi-stochastic Sinkhorn for Imbalanced Supports}
\runningauthor{Anzelle Lee, Guillaume Wang, Kenji Kawaguchi, Atsushi Nitanda}

\twocolumn[
\aistatstitle{A Semi-stochastic Sinkhorn Algorithm for Entropic
Optimal Transport in the Imbalanced Support-size Regime}

\aistatsauthor{
Anzelle Lee$^{1,2, \dagger}$
\And
Guillaume Wang$^{3}$
\And
Kenji Kawaguchi$^{1}$
\And
Atsushi Nitanda$^{2,4, \ddagger}$
}
\vspace{0.2cm}
\aistatsaddress{
$^{1}$\textit{National University of Singapore}, $^{2}$\textit{Agency for Science, Technology and Research (A*STAR)},\\
$^{3}$\textit{New York University},
$^{4}$\textit{Nanyang Technological University}\\[0.15cm]
{\small Email: $^\dagger$\texttt{anzellelee@nus.edu.sg}, $^\ddagger$\texttt{atsushi\_nitanda@a-star.edu.sg}
 }
}
]

\begin{abstract}
  Over the past decade, \textit{entropic optimal transport} (EOT) has proven to be a versatile tool in a wide range of machine learning applications. Much of its success can be attributed to the availability of an efficient method for EOT computation: the \textit{Sinkhorn algorithm}.
    While Sinkhorn continues to serve as the canonical algorithm for solving discrete EOT problems, its per-iteration cost can be prohibitive in the imbalanced support-size regime, where the support sizes of the source ($m$) and target ($n$) marginals are highly unequal. In this paper, we propose and analyze a stochastic variant of Sinkhorn, termed \textit{semi-stochastic Sinkhorn} (SSS), which is inspired by the \textit{Sinkhorn flow} framework introduced in \citet{karimi2024sinkhorn}. We establish that SSS achieves $O(\min(m,n) \cdot b)$ per-iteration cost, $b$ being the minibatch size, while benefitting from the same total computational complexity guarantees as Sinkhorn. Moreover, we show that locally around the optimum, SSS can be interpreted as the \textit{Gauss-Seidel} analogue of Sinkhorn. We validate SSS empirically, demonstrating convergence rates competitive with benchmark vanilla Sinkhorn variants.
\end{abstract}

\section{Introduction} \label{sec:intro}

Ideas from the mathematically well-grounded field of \textit{optimal transport} (OT) have proved instrumental in the development of many modern computational methods \citep{villani2009optimal, santambrogio2015optimal, peyre2019computational}. 
Central to these developments is the availability of efficient algorithms for solving the \textit{entropy-regularized optimal transport} (EOT) problem, chief among which is the
renowned \textit{Sinkhorn algorithm} \citep{cuturi2013sinkhorn, sinkhorn1967concerning}.
In addition to the usefulness of entropy regularization as an algorithmic tool,
the EOT problem is also closely related to the \textit{Schr\"{o}dinger bridge} (SB) problem \citep{leonard2012schrodinger, leonard2014survey}, a mathematical object of central importance in several areas of machine learning, recently leading to 
successful applications in 
image generation \citep{bortoli2021diffusion,shi2023diffusion,wang2021deep},
and in trajectory inference for biology \citep{chizat2022trajectory, kawakita2022quantifying, lavenant2024toward, lee2024disco}.
Consequently, designing and analyzing algorithms for solving EOT (and variants of the Sinkhorn algorithm) 
has become an active area of investigation \citep{chamboelle2022accelerated, guo2019fast, li2025fast, lin2022efficient, luo2023improved}.

While much of the existing computational OT literature 
implicitly focuses on settings
where the support sizes of the source ($m$) and target ($n$) distributions are similar $(m \approx n)$, this does not always hold in practice. Support-size imbalance arises in several modern applications: 
(i) In \textit{prototypical OT}, where a small set of $m$ prototypes is matched to a larger set of $n$ features \citep{wang2025prototypical, yang2023prototypical}, it is natural to expect that $m \ll n$. (ii) In the theory of \textit{lossy compression}, exponentially large $n$ is required to achieve the optimal trade-off between compression rate and reconstruction error -- although there is no corresponding requirement on $m$, a small $m$ is often used in  practice \citep{yang2023estimating}. (iii) Many successful generative modeling techniques rely on matching a large number $m$ of points drawn from a known source distribution (e.g., Gaussian) to a target empirical distribution of $n$ data samples \citep{pooladian2025plugin}; such techniques typically operate in the $m \gg n$ regime. In such imbalanced settings, the computational performance of Sinkhorn can be hampered by its high $O(mn)$ per-iteration cost. This motivates the development of a Sinkhorn variant that can solve the imbalanced support-size EOT problem without incurring large per-iteration costs.

In this paper, we propose and analyze the \textit{Semi-stochastic Sinkhorn} algorithm (SSS), inspired by the Sinkhorn flow framework of \citet{karimi2024sinkhorn}, designed to address issues arising in the imbalanced support-size regime, i.e., when $m \gg n$ or $m \ll n$. 
It runs with the significantly reduced per-iteration cost of $O(\min(m,n))$, while retaining the same total computational complexity guarantees as Sinkhorn, making it more practically suitable for EOT with imbalanced support sizes. 

\subsection{Contributions}

We introduce and provide guarantees for a Sinkhorn variant, called Semi-stochastic Sinkhorn (SSS). 

\begin{itemize}
    \item We demonstrate that SSS runs with a fixed per-iteration cost of $O(\min(m,n))$, instead of $O(mn)$ for classical Sinkhorn. This is achieved by, at each iteration, performing a stochastic coordinate update on the dual potential corresponding to the larger marginal, followed by a full update on the dual potential for the smaller marginal. 
    \item For fixed regularization and bounded cost, SSS achieves expected marginal $\ell_1$-accuracy $\varepsilon$ with a total computational complexity of $O(mn/ \varepsilon)$ , matching the best known rate for vanilla Sinkhorn. 
   SSS thus benefits from the same theoretical guarantees, albeit with cheaper per-iteration cost.
    \item SSS extends naturally to minibatches by updating a subset of the coordinates of the dual potential corresponding to the larger marginal. This yields GPU-friendly updates with a per-iteration cost of $O(\min(m,n) \cdot b)$ for minibatch size $b \leq \max(m,n)$, while preserving the same total computational complexity bound.
    \item We establish that under imbalanced supports, SSS can be viewed locally as the \textit{Gauss-Seidel} (GS) analogue of Sinkhorn, whose local dynamics correspond to a \textit{Jacobi}-type iteration. We also identify conditions under which GS is no slower than Jacobi, yielding a convergence advantage for SSS.
\end{itemize}

\subsection{Related Work} \label{subsec:intro:related_work}

\paragraph{Algorithms for EOT} Although Sinkhorn remains the canonical method for solving EOT, several notable variants have emerged. For instance, \textit{Greenkhorn} \citep{altschuler2017near} only updates the row/column with maximum marginal violation, while \textit{Greedy Stochastic-Sinkhorn} \citep{abid2018stochastic} generalizes this notion by selecting individual rows or columns to update according to some pre-defined probability distribution. Similarly, other methods update a subset of rows and/or columns at each iteration, based on different selection criteria \citep{lin2022efficient, alaya2019screening, kostic2022batch}. Accelerated algorithms based on gradient descent \citep{lin2022efficient,dvurechensky2018computational, xie2023accelerated,luo2023improved} or on Sinkhorn itself \citep{ba2022accelerating, tang2024accelerating} have also been proposed.
Other approaches exploit the semi-dual formulation of EOT, which can be more efficient in large-scale settings \citep{li2025fast, genevay2016stochastic,genans2025stochastic}. However, as both accelerated schemes and semi-dual methods require problem-specific hyperparameter tuning, adding another layer of complexity, we restrict our comparisons to the baseline Sinkhorn methods: vanilla Sinkhorn, Greenkhorn and Stochastic-Sinkhorn.\footnote{``Stochastic-Sinkhorn'' simply refers to the Sinkhorn scaling of a randomly selected row/ column at each iteration.} 

\paragraph{Reducing Sinkhorn's per-iteration cost}
It is well-known that each Sinkhorn iteration costs $O(mn)$ time \citep{cuturi2013sinkhorn}. Several proposed Sinkhorn variants update only one row or column at a time \citep{altschuler2017near, abid2018stochastic}, but these updates still require worst-case $O(\max(m, n))$ per-iteration cost, and are thus ill-suited to the imbalanced setting. Sampling-based Sinkhorn variants which sparsify the kernel matrix \citep{altschuler2019massively, le2021robust, li2023importance}, as well as Sinkhorn with low rank factorization \citep{scetbon2020linear, scetbon2021linear}, have also been shown to successfully reduce per-iteration cost significantly. However, these methods incur a non-vanishing approximation error, contrary to Sinkhorn which converges to an exact solution of the EOT problem. 

\paragraph{Sinkhorn flow} Recently, a series of works \citep{mensch2020online, aubin2022mirror, ballu2023mirror, leger2021gradient, mischenko2019sinkhorn} showed that Sinkhorn can be viewed as a special case of \textit{mirror descent} \citep{beck2003mirror, nemirovsky1983problem} in the space of probability measures. In particular, the classical Sinkhorn algorithm corresponds to mirror descent with a constant step-size $\gamma=1$. Following this line of work, \citet{karimi2024sinkhorn} proposed $\gamma$-Sinkhorn for arbitrary step sizes. In the limit $\gamma \rightarrow 0$, the \textit{Sinkhorn flow} framework is obtained, which \citet{karimi2024sinkhorn} used to devise novel Sinkhorn schemes using unbiased stochastic gradients.

\subsection{Notations}
We use $\cP(\cX), \cP(\cY)$ to denote the set of all probability measures supported on finite sets $\cX = \{ x_1, \dots, x_m\}$ and $\cY = \{ y_1 , \dots y_n\}$ respectively. Let $X:\cX \times \cY \rightarrow \cX$ and $Y:\cX\times \cY \rightarrow \cY$ denote the coordinate projection maps, so that for any $\pi \in \cP(\cX \times \cY)$, the pushforwards $X_\sharp \pi, Y_\sharp \pi$ represent the $x$- and $y$-marginals of $\pi$ respectively. 
We denote the \textit{Kullback-Leibler (KL) divergence} (a.k.a.\ \textit{relative entropy}) between two probability distributions by $\KL(\pi \Vert \pi') \coloneq \int  \log \left(\frac{\d \pi}{\d \pi'} \right)\d \pi$. We also use $\rho(M)$ for the spectral radius of a square matrix $M$.

The remainder of the paper is organized as follows. Section \ref{sec:prelim} reviews background on EOT and Sinkhorn solvers. Section \ref{sec:main} details our proposed SSS algorithm, alongside our global and local convergence analysis. Section \ref{sec:exp} reports our empirical results.

\section{Preliminaries} \label{sec:prelim}

\subsection{Entropic optimal transport}

For a transport cost function $c: \cX \times \cY \to \bR$, entropic regularization parameter $\tau>0$, and source resp.\ target marginals $\mu \in \cP(\cX), \nu \in \cP(\cY)$, the EOT problem is
\begin{equation} \label{eq:prelim:EOT}
    \min_{\pi \in \Pi(\mu, \nu)}
    \iint c(x,y) \,\pi(\d x, \d y) + \tau \KL(\pi \| \mu \otimes \nu),
\end{equation}
where $\Pi(\mu, \nu)$ denotes the set of couplings: $\Pi(\mu, \nu) = \left\{ \pi \in \cP(\cX \times \cY) ; X_\sharp \pi = \mu, Y_\sharp \pi = \nu \right\}$.
In this paper, we focus on the case where the domains $\cX$ and $\cY$ are finite and have highly unequal cardinalities, while the corresponding measures $\mu, \nu$ have full support on $\cX$ and $\cY$ respectively. The convex dual of Eq. (\ref{eq:prelim:EOT}) is
\begin{align}
    &\underset{f, g}{\max}  \int f(x) \, \mu (\d x) + \int g(y) \, \nu (\d y) \nonumber \\
    &~-\iint \exp \left( f(x) + g(y) - \frac{c(x,y)}{\tau}\right) \mu (\d x ) \nu (\d y) \label{eq:prelim:EOT_dual},
\end{align}
where the $\max$ is over all functions $f: \cX \rightarrow \bR, g: \cY \rightarrow \bR$, called the \textit{dual potentials}. The KKT stationarity condition relating the primal and dual variables is
\begin{equation}\label{eq:prelim:recovering_from_duals}
    \pi [f, g](x,y) = \exp\left( f(x)+g(y)-\frac{c(x,y)}{\tau} \right) \mu( \d x) \nu (\d y).
\end{equation}
%
Furthermore, for any $g: \cY \to \bR, f: \cX \to \bR$, we define
\begin{subequations}\label{eq:prelim:c-transform}
\begin{align}
    f[g](x) &= - \log \int\exp \left(g(y)-\frac{c(x,y) }{\tau}\right) \nu(\d y), \label{eq:prelim:c-transform_f}\\
    g[f](y) & = - \log \int \exp \left(f(x)-\frac{c(x,y) }{\tau}\right) \mu(\d x). \label{eq:prelim:c-transform_g}
\end{align}
\end{subequations}
These transformations are classical in the EOT literature and are sometimes referred to as the \textit{soft-$c$-transform} and \textit{soft-$\bar{c}$-transform} respectively \citep{mensch2020online}. 
Thanks to them,
access to a single dual variable enables us to recover the other, and consequently, the primal variable $\pi$. Since $|\cX| = m$ and $|\cY| = n$ are finite, we view $f$ and $g$ as vectors in $\bR^m$ and $\bR^n$ respectively.

\subsection{Vanilla Sinkhorn variants}

The Sinkhorn algorithm alternates full updates of $g$ and $f$, thereby updating all coordinates of each dual potential. In contrast, Greenkhorn and stochastic Sinkhorn perform at each iteration a single coordinate correction
\begin{equation*}
\text{\scalebox{0.9}{$\displaystyle
    f(x_i) = f(x_i) - \log \frac{X_\sharp \pi(x_i)}{\mu(x_i)},
    ~\text{or}~
    g(y_j)= g(y_j) - \log\frac{Y_\sharp \pi(y_j)}{\nu(y_j)}.
$}}
\end{equation*}
Greenkhorn selects the row or column coordinate with the largest marginal violation, whereas stochastic Sinkhorn samples uniformly from the $m+n$ dual coordinates. Thus, these methods differ only in their coordinate selection rule: Sinkhorn updates all coordinates, whereas Greenkhorn and stochastic Sinkhorn update one coordinate greedily and uniformly at random, respectively. Since their per-iteration costs differ, we later compare the algorithms in
terms of their computational cost rather than iteration count for fairness.

Let us also review the known convergence guarantees for Sinkhorn and Greenkhorn. The standard convergence metric \citep{altschuler2017near} for the primal iterate $\pi^k$ is
\begin{equation} \label{eq:prelim:convergence_metric}
    E_k = \norm{X_\sharp \pi^k - \mu}_{\TV} + \norm{Y_\sharp \pi^k - \nu}_{\TV}.
\end{equation}
Three upper bounds on $E_k$ are known: polynomial $\mathcal{O}(k^{-1/2})$ with a good pre-factor \citep{altschuler2017near, abid2018stochastic, leger2021gradient}; polynomial $\mathcal{O}(k^{-1})$ with a worse pre-factor \citep{lin2022efficient, luo2023improved, dvurechensky2018computational}; exponential $\mathcal{O}(\kappa^k)$ with a poor constant $\kappa$ (very close to $1$) \citep{luo2023improved_complexity}. Here ``good'' refers to the constants' scaling in the regime where $\tau$ is small and $\norm{c}_\infty$ is large.

\subsection{Sinkhorn flow}

We recall the variable step-size variant of Sinkhorn introduced in \citet[Definition 1]{karimi2024sinkhorn}, as follows.

\begin{definition} \label{definition:main:gamma_sinkhorn_iterates}
For a sequence of step-sizes $\gamma_k$, the $\gamma$-Sinkhorn iterates are defined by the update rule
\begin{equation*} \label{eq:prelim:gamma_sinkhorn_iteration}
    \pi^{k+1}_\gamma \!=\! \underset{\pi ; X_\sharp\pi = \mu}{\arg \min} \int\frac{\delta F}{\delta \pi}[\pi^k_\gamma]( \pi - \pi^k_\gamma) (\d x, \d y) 
    + \frac{\KL(\pi \Vert \pi^{k}_\gamma)}{\gamma_k},
\end{equation*}
where $\frac{\delta F}{\delta \pi}[\pi](y) = \log \frac{\d Y_\sharp \pi}{\d \nu}(y)$ is the first variation
of $F(\pi) \coloneqq \KL(Y_\sharp\pi \Vert \nu)$.
\end{definition}

Note that Definition \ref{definition:main:gamma_sinkhorn_iterates} is equivalent to the standard mirror descent formulation when taking the Bregman potential to be the entropy.
Then, as $\gamma \rightarrow 0$, for $\pi^\text{ref}=\pi^1=\pi[f^1,g^1]$, we get the following continuous time analogue of Sinkhorn, known as Sinkhorn flow:
    \begin{equation*} \label{eq:prelim:sinkhorn_flow}
    \frac{\d}{\d t} \log \frac{\d \pi^t}{\d \pi ^{\text{ref}}} (x, y) = - \log \frac{\d  Y_\sharp \pi^t}{\d \nu}(y) + \bE_{\pi^t(\cdot \vert x)} \left[ \log \frac{\d Y_\sharp \pi^t}{\d \nu}\right].
\end{equation*}
Intuitively, we see that $Y_\sharp \pi$ is driven towards $\nu$ while preserving $X_\sharp \pi = \mu$, by ensuring that for each $x$, the mass over $y$ remains normalized. 

\citet{karimi2024sinkhorn} also proposed a stochastic variant of $\gamma$-Sinkhorn, by utilizing an unbiased estimator $G^k$ of $\frac{\delta F}{\delta \pi}[\pi^k]$. Although not explicitly named, we refer to this particular method as \textit{stochastic $\gamma$-Sinkhorn} for convenience. \citet[Theorem 3.3]{karimi2024sinkhorn} states that if $\bE \{ \Vert G^k \Vert ^2_\infty\} \leq \sigma^2 < \infty$ for all $k$, then the ergodic convergence rate of iterates $\bar{\pi}^k_\gamma \coloneq \frac{1}{k} \sum^k_{s=1} \pi^s_\gamma$ for a constant $\gamma$ is 
\begin{equation} \label{eq:prelim:sinkhorn_flow_ergodic_convergence_rate}
    \bE \left[\KL \left( Y_\sharp (\bar{\pi}^k_\gamma) \Vert \nu \right) \right] \leq \frac{\KL(\pi^* \Vert \pi^{\text{ref}})}{\gamma k} + \gamma \sigma^2.
\end{equation}
From Eq. (\ref{eq:prelim:sinkhorn_flow_ergodic_convergence_rate}), we can observe the trade-off induced by the choice of $\gamma$: larger $\gamma$ makes the algorithm converge faster initially but contributes to the bias term. On the contrary, smaller $\gamma$ allows for a higher degree of accuracy at the expense of requiring more iterations.

{\section{Main Results} \label{sec:main}
In this section, we introduce and analyze SSS,
a particular instance of stochastic $\gamma$-Sinkhorn. 
Note that in the case where $m \gg n$, swapping the target and source marginals would result in equivalent transport plans (up to orientation). Hence, without loss of generality, we set $m \ll n$ throughout the rest of the paper. We defer all proof details to Appendix \ref{sec_apx:proofs}, and highlight only the key lemmas and theorems in the main text.

\subsection{Update rules for stochastic \texorpdfstring{$\gamma$}{g}-Sinkhorn} \label{subsec:main:update_rules}
We begin by making the stochastic $\gamma$-Sinkhorn iterates explicit, thereby facilitating the subsequent analysis.
\begin{lemma}[Primal updates for stochastic $\gamma$-Sinkhorn]\label{lemma:main:stochastic_gamma_sinkhorn} 
    Let $G^k$ be an unbiased estimator of $\frac{\delta F}{\delta \pi}(\pi^k)$ at iteration $k$ with $\bE[G^k \vert \cF_k]  = \log\frac{Y_\sharp\pi^k}{\nu}$, where $\cF_k$ is the filtration generated by the algorithm up to iteration $k$. Then for $\gamma \in (0, 1]$, we get:
        \begin{align*} \label{eq:main:stochastic_gamma_sinkhorn}
        &\pi^{k+1} (y \vert x) = p^k_\gamma(y \vert x), \\
        &\pi^{k+1} (x, y) = \mu(x) p^k_\gamma(y \vert x)= \frac{\exp(- \gamma G^k(y)) \pi^k(x,y)}{Z_\gamma(x)},
        \end{align*}
    where $p^k_\gamma(y|x) = \exp(-\gamma G^k(y))\pi^k(y|x)/Z_\gamma(x) $ and $Z_\gamma(x)=\int \exp(-\gamma G^k(y)) \pi^k(y \vert x) \d y$.
\end{lemma}
\begin{proof}[Proof sketch] Substituting $G^k$ into Definition \ref{definition:main:gamma_sinkhorn_iterates} yields a weighted KL divergence, giving the result.
\end{proof}

\begin{proposition}[Dual updates for stochastic $\gamma$-Sinkhorn] \label{prop:main:dual_stochastic_gamma_sinkhorn} Under the same settings as  Lemma \ref{lemma:main:stochastic_gamma_sinkhorn}, set $g^1= 0$ and $f^1(x)= -\log \int\exp(-c(x,y)/\tau) \nu (\d y)$. Then the dual iterates are: 
\begin{equation} 
    g^{k+1}(y) = -\gamma \sum^k_{s=1}G^s(y), ~~f^{k+1}(x) = f[g^{k+1}](x).\label{eq:main:stochastic_gamma_sinkhorn_update}
\end{equation}
\end{proposition}
\begin{proof}[Proof sketch] Expanding the equations in Lemma \ref{lemma:main:stochastic_gamma_sinkhorn} gives the dual update for $g(y)$. On the other hand, the corresponding update for $f$ is simply the soft-$c$-transform defined in Eq. (\ref{eq:prelim:c-transform_f}).
\end{proof}

\subsection{Semi-stochastic Sinkhorn}
We now formally introduce SSS, with a brief overview of its implementation in Algorithm \ref{alg:sgs_summary}. Let $j_k$ be a uniform random variable over $n$ i.e., $j_k \sim \text{Unif}(\{ 1, \dots n\})$ and set $\gamma \in (0, 1/n]$. Then $ \forall y_j \in \cY$, we define $G^k$ as
\begin{equation}\label{eq:main:random_coordinate}
 G^k(y_j) =  
 \begin{cases}
    n \log \frac{Y_\sharp \pi^k}{\nu}(y_j), & \text{if $j_k=j$}, \\
    0,       & \text{else}.
 \end{cases}
\end{equation}
The dual variables are initialized and updated according to Eq. (\ref{eq:main:stochastic_gamma_sinkhorn_update}). In essence, we randomly select a single coordinate $j_k$ of $g^k$ at each iteration to update, followed by updating all coordinates of $f^k$. While our convergence guarantees in Section \ref{subsec:main:SSS_convergence} hold for any $\gamma \in (0, 1/n]$, we adopt the maximum choice of $\gamma = 1/n$, to enable the fastest convergence permitted by our theory. 
\begin{figure}[H]
\vspace{-0.5em}
\begin{algorithm}[H] 
\caption{Overview of Semi-stochastic Sinkhorn}
\begin{algorithmic}[1] \label{alg:sgs_summary}
\REQUIRE $\mu, \nu, c, \gamma=\frac{1}{n}, \tau >0$, max iterations $T > 0$
\STATE Initialize $g^1= 0$
\STATE Initialize $f^1= - \log \int \exp(-c(x,y)/ \tau) \nu (\d y)$
\FOR{$k = 1, \dots, T$}
    \STATE Sample $j_k \sim \text{Unif} \{1, \dots, n \}$
    \STATE Compute $Y_\sharp \pi^k(y_{j_k})$ (without materializing $\pi^k$)
    \STATE Compute $G^k$ according to Eq. (\ref{eq:main:random_coordinate})
    \STATE Use $G^k$ to obtain $f^{k+1}, g^{k+1}$ according to the update rules in Eq. (\ref{eq:main:stochastic_gamma_sinkhorn_update})
\ENDFOR
\STATE \textbf{return} $f^{T+1}, g^{T+1}$
\end{algorithmic}
\end{algorithm}
\vspace{-0.5em}
\end{figure}
We emphasize that after $f^1$ is computed once at initialization, updates of $g^k$ require only $O(m)$ operations since we merely compute the pushforward of a single coordinate $y_j$. Subsequent updates for each $x$ in the support of $\mu$ can also be done in $O(1)$, as only a single component of $g$ is updated. Together, these steps yield an overall fixed per-iteration cost of $O(m)$. See Appendix \ref{sec_apx:algo} for the full details on efficient implementation and concrete justification on how the $O(m)$ per-iteration cost is obtained.

\subsection{Global convergence analysis of SSS} \label{subsec:main:SSS_convergence}
We first state our main convergence result, before presenting the key lemmas underlying its proof. 

\begin{theorem}[Convergence of the marginal] \label{theorem:faster_marginal} Let $\{\pi^s\}^k_{s=1}$ denote the primal iterates recovered from the dual iterates of SSS using Eq. (\ref{eq:prelim:recovering_from_duals}), initialized as in Algorithm \ref{alg:sgs_summary}, with step-size $\gamma = 1/n$. Then, under bounded cost $\Vert c \Vert _\infty < \infty$, for every $k \ge 2$, we have
\begin{equation*}
    \bE \Vert\nu - Y_\sharp \pi^k\Vert_1 \leq K \frac{n\norm{c}_\infty}{\tau k}
\end{equation*}
for some universal constant $K$.
\end{theorem}

Theorem \ref{theorem:faster_marginal} shows that the marginals achieve a convergence rate of $O(n/(\tau k))$ in TV-distance for the last iterate returned by Algorithm \ref{alg:sgs_summary}. Factoring per-iteration cost, we get $O(mn/ (\tau \varepsilon))$ total complexity, which is similar to that of Sinkhorn and Greenkhorn. This bound also illustrates the contrast between SSS and Sinkhorn. SSS performs many cheap iterations as opposed to the latter, which converges in fewer iterations, at the expense of more costly updates. 

We now develop the lemmas used for Theorem \ref{theorem:faster_marginal}. 


\begin{lemma}[One-step descent of the coupling] \label{lemma:ergodic_SSS} Let $\pi^*$ denote the optimal coupling. Consider SSS with the initialization and sampling rule of Algorithm \ref{alg:sgs_summary}, with a fixed step-size $\gamma \in (0, 1/n]$. For every $k \ge 1$, we have
\begin{align} 
        &\bE[ \KL(\pi^* \| \pi^{k+1}) | \cF_k ]
    \leq  - \gamma \KL(\nu \| Y_\sharp\pi^k) \nonumber\\
    & \quad + \KL(\pi^* \| \pi^k ) -\gamma (1-\gamma n) D_{\alpha}( X_\sharp\pi^{k+\frac{1}{2}} \| \mu),\label{eq:main:lemma1_intermediate_2}
    \end{align}
    where $(\cF_k)_{k \ge 1}$ is the filtration generated by the algorithm, and $\pi^{k+1/2}(x,y) \coloneqq \nu(y) \pi^k(x \vert y)$. Here, $D_\alpha$ is the $\alpha$-divergence \citep{amari1985lecture, amari2000methods} for $\alpha = 2\gamma n - 1$, such that $D_\alpha (p \| q) = 4(1 - \sum_{i=1}^m p_i^{(1+\alpha)/2} q_i^{(1-\alpha)/2} )/(1- \alpha^2)$ when $\alpha \neq \pm 1$; $D_1(p \Vert q ) = \KL(p \Vert q)$ when $\alpha = 1$; and $D_{-1}(p \Vert q ) = \KL(q \Vert p)$ when $\alpha = -1$ .
\end{lemma}
\begin{proof}[Proof sketch]  For $\cF_k$ (history before sampling at iteration $k$), we expand $\bE[ \KL(\pi^* \| \pi^{k+1}) | \cF_k ]$ using Lemma \ref{lemma:main:stochastic_gamma_sinkhorn} and the definition of $G^k$. The desired result then follows by applying both Hölder's inequality and the $\alpha$-divergence. To seamlessly cover the case where $\alpha = \pm 1$, we note that $D_\alpha$ converges to the corresponding KL-divergence as
$\alpha \to \pm 1$, without altering the bound. 
\end{proof}

We highlight that when $\gamma = 1/n$, the coefficient $(1-\gamma n)$ in Eq. \eqref{eq:main:lemma1_intermediate_2} becomes 0. Lemma \ref{lemma:ergodic_SSS} bounds the conditional expected decrease in coupling KL by the marginal divergence terms, thus yielding convergence by telescoping. Summing Eq. (\ref{eq:main:lemma1_intermediate_2}) over $s\in \{ 1, \dots, k \}$ and taking expectation w.r.t all history, we get
\begin{align} \label{eq:main:ergodic_sum}
        &\frac{1}{k} \sum_{s=1}^k \left\{ (1-\gamma n) \bE[ D_{\alpha}( X_\sharp\pi^{s+\frac{1}{2}} \| \mu ) ]
    + \bE[\KL(\nu \| Y_\sharp \pi^s)] \right\} \nonumber\\
    & \quad \leq \frac{1}{\gamma k} \KL(\pi^* \| \pi^1 ).
    \end{align}

Comparing Eq. (\ref{eq:main:ergodic_sum}) and \citet[Theorem 3.3]{karimi2024sinkhorn}, we see that SSS achieves a similar sublinear convergence rate but without any dependency on the bias term $O(\gamma)$ i.e., our result does not exhibit the trade-off in $\gamma$. 

Moreover, we highlight that the boundedness of the cost makes the dependence on $\tau$ explicit. Let $(f^*, g^*)$ denote the optimal dual potentials and choose $g^*$ such that $\min_j g^*(y_j)=0$. From $g^* = g[f^*]$ (Eq. \eqref{eq:prelim:c-transform_g}), we get $\max_j g^*(y_j)-\min_j g^*(y_j) \le 2\|c\|_\infty/\tau$, and thus, $0\le g^*\le 2\|c\|_\infty/\tau$. Furthermore, since $f^*=f[g^*]$ and $f^1=f[0]$, we have $f^*\le f^1$. Using $g^1=0$, it then follows that $\KL(\pi^*\|\pi^1) =\int(f^*-f^1)\,d\mu+\int g^*\,d\nu \le2\|c\|_\infty/\tau$. Consequently, Eq. \eqref{eq:main:ergodic_sum} with $\gamma=1/n$ yields an ergodic marginal-KL rate of $O(n/(\tau k))$.

Since the preceding bound only controls the marginal KL-divergence averaged over the iterates, we next establish a last-iterate bound on the coupling.
\begin{lemma}[Last-iterate analysis of coupling]\label{lemma:main:last-iterate} Under identical settings as Lemma \ref{lemma:ergodic_SSS} and $\Vert c \Vert_\infty< \infty$, for every $k \ge 2$, we have
\begin{equation} \label{eq:main:faster_marginal}
    \bE[ \KL(\pi^* \Vert \pi^k)] \leq \frac{C^2}{2\gamma(k-1)},
\end{equation}
where $C \coloneqq 2 \max \{\Vert f^1-f^* \Vert_\infty, \Vert g^* \Vert_\infty \}$.
\end{lemma}
\begin{proof}[Proof sketch] Adapting \citet[Lemma 3.1]{lin2022efficient} gives $\|g^k-g^*\|_\infty\le C/2$. The symmetrized-KL identity and Pinsker's inequality yield $\KL(\pi^*\|\pi^k)\le(C/\sqrt{2})
\sqrt{\KL(\nu\|Y_\sharp\pi^k)}$. Jensen's inequality and Eq.~\eqref{eq:main:lemma1_intermediate_2} then give a quadratic recursion. The resulting quadratic descent recursion yields the claimed bound by a standard reciprocal argument.
\end{proof}

Under the normalization above, the soft-$c$-transform relations also give $\|f^1-f^*\|_\infty\le\|g^*\|_\infty$, and hence, $C\le4\|c\|_\infty/\tau$. Lemma \ref{lemma:main:last-iterate} thus yields an $O(n/(\tau^2 k))$ last-iterate bound when $\gamma = 1/n$. Combining this bound with Lemma \ref{lemma:ergodic_SSS} proves Theorem \ref{theorem:faster_marginal}, establishing the convergence rate of the SSS marginals.

\paragraph{Extension to the minibatch setting} Although Algorithm \ref{alg:sgs_summary} specifies single coordinate updates for $g^k$, SSS can also be easily extended to the minibatch setting. Let $b$ denote the minibatch size where $1 \le b \le n$. Then for $\gamma \in (0, b/n]$ and uniformly random minibatch $S_k \subset \{ 1, \dots, n \}$ of size $b$, we define $G^k$ as 
\begin{equation}\label{eq:main:minibatch_coordinate}
 G^k(y_j) =  
 \begin{cases}
    \frac{n}{b} \log \frac{Y_\sharp \pi^k}{\nu}(y_j), & \text{if $j \in S_k$}, \\
    0,      & \text{else}.
 \end{cases}
\end{equation}
Following identical update rules as SSS, the per-iteration cost becomes $O(bm)$. Even under the minibatch setting, SSS achieves a similar bound as in Theorem \ref{theorem:faster_marginal}. Using the maximum choice of $\gamma = b/n$, the bound becomes $O(n/(\tau bk))$, resulting in $O(n/(\tau b\varepsilon))$ iteration complexity needed to achieve $\varepsilon$ error. Taking into consideration the $O(bm)$ per-iteration cost, we get the same total complexity $O(mn/(\tau\varepsilon))$. We note that when $b = n$, the Sinkhorn algorithm is recovered.

\subsection{Local convergence analysis of SSS} \label{subsec:main:local_convergence}
Having established the global convergence properties of SSS, we now examine its local behavior near the optimal dual potential by linearizing its dynamics. This would enable us to characterize its asymptotic contraction rate and facilitate local comparisons with Sinkhorn.
\begin{lemma}[Local linearization of SSS] \label{lemma:main:local_linearization_sss}For the optimal dual potential $g^*$, we define $z^k \coloneqq D_\nu^{1/2}(g^k - g^*)$, where $D_\nu = \mathrm{diag}(\nu)$. Let $P \in \bR^{n\times n}$ be the transition matrix stemming from $\pi^*$, with entries
\begin{equation} \label{eq:main:local_P_definition}
    P(y_j, y_\ell) = \sum^m_{i=1}\frac{\pi^*(x_i, y_j) \pi^*(x_i, y_\ell)}{\mu(x_i) \nu(y_j)}, \quad j, \ell \in [n].
\end{equation}
Then for $A\coloneqq I -S$, where $S \coloneqq D_\nu^{1/2} P D_\nu^{-1/2}$, we get $A \succeq 0$ and $\mathrm{ker}(A) = \mathrm{span}\{\sqrt{\nu}\}$. If we select coordinate $j_k \in[n]$ at iteration $k$, in the neighbourhood of $g^*$,
\begin{equation} \label{eq:main:single_coord_z_local}
    z^{k+1} = (I - e_{j_k}e_{j_k}^\top A)z^k + O ( \Vert z^k \Vert^2).
\end{equation}
\end{lemma}
\begin{proof}[Proof sketch]Direct differentiation of the semi-dual at $g^*$ gives the $\nu$-weighted local curvature matrix $A$. We can then linearize one SSS coordinate update around $g^*$, and apply $z=D_\nu^{1/2}(g-g^*)$ to obtain Eq. \eqref{eq:main:single_coord_z_local}.
\end{proof}

When sufficiently close to $g^*$, Lemma \ref{lemma:main:local_linearization_sss} states that the nonlinear SSS dynamics can be reduced to a coordinate linear iteration governed by $A$. We emphasize that the null direction $\sqrt{\nu}$ corresponds to the additive invariance of the dual potentials (see Appendix \ref{subsec:apx:local_convergence_prelim} for details), while all remaining directions remain contractive. Next, we derive an explicit local convergence rate for SSS.

\begin{theorem}[Local linear convergence of SSS]
\label{theorem:main:linear_local_convergence}
Under Lemma \ref{lemma:main:local_linearization_sss}'s settings, $\gamma=1/n$ and $j_1,\ldots,j_k$ i.i.d.\ $\mathrm{Unif}(n)$, there exists $r>0$ such that if $\inf_{c\in\mathbb R} \Vert g^1-g^*-c\mathbf1\Vert_\infty\le r$, the actual SSS iterates satisfy
\begin{equation*}
    \bE[V^{k+1}\mid z^1]\le \left(1-\frac{\delta_A}{n}\right)^k V^1,
\end{equation*}
where $V^k\coloneqq(z^k)^\top Az^k$ is the local quadratic error and $\delta_A\coloneqq\lambda_{\min}^+(A)$ is the smallest positive eigenvalue of $A$.
\end{theorem}
\begin{proof}[Proof sketch]
Near the optimum, the positive $S(y_j, y_j)$ term absorbs the $O((V^k)^{3/2})$ error stemming from Eq.~\eqref{eq:main:single_coord_z_local}. Since the iterates remain close by, taking expectation and iterating gives the desired bound.
\end{proof}

Theorem \ref{theorem:main:linear_local_convergence} establishes the linear convergence of the actual SSS iterates. To compare the leading-order behavior with Sinkhorn, we examine the corresponding linearized dynamics as follows: 
\begin{proposition}[Local rate comparison] \label{prop:main:local_rate_comparison} For linearized SSS under Theorem \ref{theorem:main:linear_local_convergence}'s settings, let $\lambda\in(0,1)$ denote the largest eigenvalue of $S$ (excluding the trivial eigenvalue $1$) corresponding to Sinkhorn's local contraction factor. After one epoch of $n$ coordinate updates,
\begin{equation*}
\text{\scalebox{0.9}{$
    \bE[ \Vert Q z^{n+1} \Vert \vert z^1] \le \left[1 - \frac{1}{n}\left(1-\lambda^2 + \nu_{\min}(1- \lambda)^2 \right) \right]^\frac{n}{2} \Vert Q z^1 \Vert,
$}}
\end{equation*}
where $Q = I - \sqrt{\nu} \sqrt{\nu}^\top$,
and we see that the bound is asymptotically $\lambda$, as $\lambda \rightarrow 1$.
\end{proposition}
\begin{proof}[Proof sketch]
    Since the nontrivial eigenvalues of $A$ on $\text{span}\{\sqrt{\nu}\}^\perp$ lie in $[1-\lambda,1]$, we iterate a uniformly sampled coordinate update across $n$ i.i.d.\ updates. 
\end{proof}
Prop. \ref{prop:main:local_rate_comparison} states that in the slow local regime $\lambda \rightarrow1$, the upper bound on the expected norm contraction over one epoch of linearized SSS matches the Sinkhorn's contraction to first order. However, the preceding analysis concerns independent with-replacement sampling, and does not exploit the ordering of coordinate updates. Since the coordinate operators do not commute in general, the choice of update ordering may affect convergence. This motivates investigating cyclic updates (sequential without replacement), which incur no additional computational cost per epoch, while potentially yielding stronger contraction. In the next section, we study SSS through the lens of the GS method.

\subsection{A Gauss-Seidel view of cyclic SSS} \label{subsec:main:SSS_gs}
Sinkhorn is known to be equivalent to the \textit{nonlinear Jacobi method} \citep{galichon2024substitutability}, an iterative algorithm where coordinates are updated in parallel, using only values from the previous iteration \citep{saad2003iterative}. On the contrary, GS updates coordinates sequentially, using the latest available coordinate values \citep{golub2013matrix}. Intuitively, cyclic SSS adopts the GS update style: at each iteration, SSS updates a single coordinate of $g$, then updates the entire $f$ using the new $g$. Meanwhile, Sinkhorn retains the `old information' of $f$ longer, especially when $n$ is large. We formalize this analogous relationship below. 
\begin{lemma}[Local Jacobi--GS comparison] \label{lemma:main:local_jacobi_gs_comparison}We use an ordering $\sigma = (1, \dots, n)$ for simplicity. Let $z^{j+1}_\mathrm{J}(y_j)$ and $z^{j+1}_{\mathrm{GS}}(y_j)$ denote the exact Jacobi and GS coordinate updates for $Az=0$, respectively as 
\begin{align*}
z^{j+1}_\mathrm{J}(y_j) &= \tilde{A}(y_j) \sum_{\ell\neq j}A(y_j,y_\ell)z^1(y_\ell),\\
z^{j+1}_{\mathrm{GS}}(y_j) &= \tilde{A}(y_j)\left( \sum_{\ell<j}A(y_j,y_\ell)z^{j}(y_\ell) + \sum_{\ell>j}A(y_j,y_\ell)z^1(y_\ell)\right),
\end{align*}
where $\tilde{A}(y_j) \coloneqq -1/A(y_j, y_j)$. Then, the local $j$-th coordinate updates for Sinkhorn and SSS are
\begin{align*}
z^{j+1}_{\mathrm{Sk}}(y_j) &= \bigl(1-A(y_j,y_j)\bigr)z^1(y_j) + A(y_j,y_j)z^{j+1}_\mathrm{J}(y_j), \\
z^{j+1}_{\mathrm{SSS}}(y_j) &= \bigl(1-A(y_j,y_j)\bigr)z^1(y_j) + A(y_j,y_j)z^{j+1}_{\mathrm{GS}}(y_j).
\end{align*}
\end{lemma}
\begin{proof}[Proof sketch] Compare the dependence of the local updates on non-updated coordinates. 
\end{proof}

Since $0<A(y_j,y_j)<1$, Lemma \ref{lemma:main:local_jacobi_gs_comparison} shows that locally, both SSS and Sinkhorn can be interpreted as under-relaxed GS and Jacobi iterations respectively, with relaxation parameter $A(y_j, y_j)$. Next, we quantify the difference in SSS progress relative to exact GS updates.
\begin{lemma}[Approximation of SSS to exact GS progress] \label{lemma:main:fraction_exact_GS}
Let $\Delta V^j_{\mathrm{SSS}}$ and $\Delta V^j_{\mathrm{GS}}$ denote the decrease in $V^j$ from the SSS and exact GS update of coordinate $j$ respectively. If $\nu_{\max} \coloneqq \max_j \nu(y_j)\le C_\nu/n$, $\mu_{\min}\coloneqq \min_i \mu(x_i)\ge c_\mu/m$, for constants $C_\nu, c_\mu >0$ we get
\begin{equation*}
\Delta V^j_{\mathrm{SSS}}
\ge
\left(1-\left(\frac{C_\nu m}{c_\mu n}\right)^2\right)\Delta V^j_{\mathrm{GS}}.
\end{equation*} 
\end{lemma}
\begin{proof}[Proof sketch] Comparing the one-coordinate decrease under SSS and exact GS yields $\Delta V^j_{\text{SSS}}=(1-P(y_j,y_j)^2)\Delta V^j_{\text{GS}}$, which is bounded using Eq. \eqref{eq:main:local_P_definition}.
\end{proof}
For $\varepsilon > 0$, Lemma \ref{lemma:main:fraction_exact_GS} states that SSS achieves at least $(1-\varepsilon)$ progress of the corresponding exact GS update if $n \geq (C_\nu m)/(c_\mu \sqrt{\varepsilon})$. If $\mu, \nu$ are uniform, then the condition reduces to $n \ge m/\sqrt{\varepsilon}$, aligning naturally with our imbalanced support regime: $m \ll n$. 

Since SSS and Sinkhorn approach their exact GS and Jacobi counterparts as $n/m$ grows, we investigate sufficient conditions for GS to contract faster than Jacobi. For several classical nonsingular systems, GS is known to converge at least as fast as Jacobi \citep{bradie2006friendly}. However, these results do not directly apply as $A$ is singular, due to the invariant null direction: $\text{ker}(A) = \text{span}\{\sqrt{\nu}\}$. Thus, we compare the spectral radii of the iteration operators restricted to the invariant decaying subspace.

\begin{proposition}[Sufficient condition for GS dominance] \label{lemma:main:sufficient_condition_for_GS}
Let $G$ and $J$ denote the GS and Jacobi iteration matrices for $Az=0$, with $\widehat{G}$ and $\widehat{J}$ denoting their reduced representations after projecting away from the invariant direction $\mathrm{span}\{ \sqrt{\nu} \}$. We also define their convergence factors as $\varrho(G):=\rho(\widehat{G}),\varrho(J):=\rho(\widehat{J}).$ Let $W \succ 0$ denote a metric under which $\widehat{J}$ is self-adjoint. Then, if $\widehat{G}^\top W \widehat{G} \preceq\varrho(J)^2W$, we get $\varrho(G)\leq\varrho(J)$.
\end{proposition}
\begin{proof}[Proof sketch] We remove $\text{span}\{\sqrt{\nu}\}$ via spectral projectors, before expressing $G,J$ in a common reduced coordinate system. Since $J$ is self-adjoint from $J^\top D = DJ$, where $D= \text{diag}(A)$, its convergence can be characterized by the $W$-norm, enabling comparison with GS.
\end{proof}

Prop. \ref{lemma:main:sufficient_condition_for_GS} compares the contraction of GS and Jacobi under the common metric $W$, which is obtained from the natural $D$-inner product of $J$. This GS interpretation provides a local convergence perspective that can explain why SSS may converge faster than Sinkhorn. We conclude with a concrete EOT example satisfying Prop. \ref{lemma:main:sufficient_condition_for_GS}, with full details in Appendix \ref{subsec:apx:justification_example}.

\begin{example} \label{example:main:sufficient_example}
Consider two source points $x_1 = (\alpha, 0)$, $x_2=(-\alpha,0)$, and a target support $y_j = (\beta s_j, \zeta_j)$, where $s_j=(-1)^{j-1}$ and $\zeta_j\in\mathbb R$ is arbitrary. We take uniform marginals i.e. $\mu = (1/2, 1/2)$ and $\nu = n^{-1} \mathbf{1}_n$ ($n\ge 4$ is even), with $c(x,y) = \Vert x - y \Vert^2$. We show that the corresponding EOT solution's form is: $\pi^*(x_1, y_j) = (1+as_j)/(2n)$, $\pi^*(x_2, y_j) = (1-as_j)/(2n)$, where $a = \tanh (2\alpha\beta/\tau)$. Hence, for suitable choices of $\alpha, \beta, \tau$ e.g., $n=10^4, \alpha =1, \beta = 0.5\operatorname{arctanh}(0.7), \tau = 1$, we have $a=0.7$ and obtain $\varrho(G) \approx 0.2752, \varrho(J) \approx 0.4899$.
\end{example}

\section{Experiments} \label{sec:exp}
The full details of our experimental setup, and additional empirical results are deferred to Appendix \ref{sec_apx:exp}.

\subsection{GS interpretation of SSS} \label{subsec:experiments:gs}
We validate the local GS interpretation in Figure \ref{fig:SSS_GS_interpretation} by testing the regime where our theory predicts an advantage over the Jacobi-type Sinkhorn. We construct an EOT problem corresponding to Example \ref{example:main:sufficient_example}, then check if increasing $n/m$ allows SSS to recover exact GS (as predicted by Lemma \ref{lemma:main:fraction_exact_GS}). Afterwards, we run both SSS and Sinkhorn to verify if the faster convergence of GS compared to Jacobi (under the sufficient conditions in  Prop. \ref{lemma:main:sufficient_condition_for_GS}) translates to a similar speed up for SSS.
\begin{figure}[H]
    \centering
    \includegraphics[width=0.99\columnwidth]{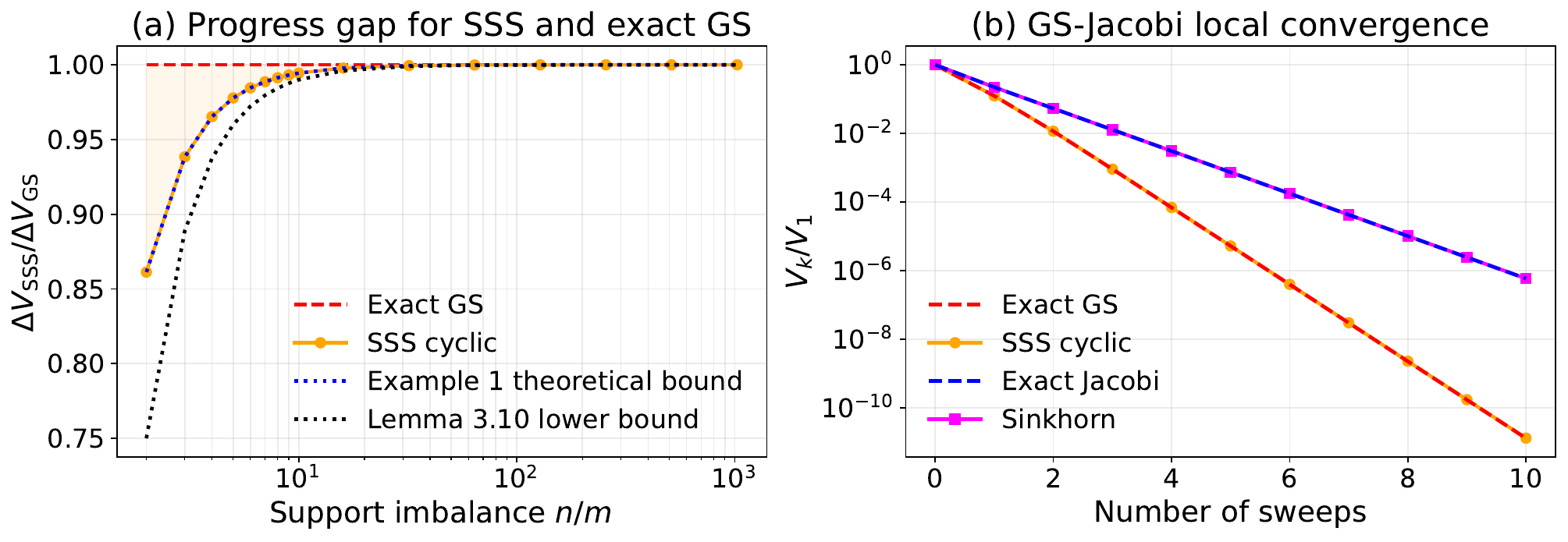}
    \caption{(\textit{Left}) SSS approaches exact GS as $n \gg m$; (\textit{Right}) SSS (GS) converges faster than Sinkhorn (Jacobi) under the setting proposed in Example \ref{example:main:sufficient_example}.} 
    \label{fig:SSS_GS_interpretation}
\end{figure}

\subsection{Comparisons with Sinkhorn variants}\label{subsec:experiments:comparisons}
We benchmark SSS against Sinkhorn, Greenkhorn, and stochastic-Sinkhorn across various domains. We quantify convergence using the $\ell_1$-distance i.e., $2E_k$ in Eq. (\ref{eq:prelim:convergence_metric}). For fair comparisons, we use a fixed computational budget. A row update (one coordinate of $f$) costs $n$ and a column update (one coordinate of $g$) costs $m$.

\paragraph{2D toy datasets} 
Using a fixed computational budget of $10^8$, we compute EOT plans between different source $(m=50)$ and target distributions $(n=10000)$. From Fig. \ref{fig:synthetic_comparisons}, we see that SSS consistently achieves faster empirical convergence than the other Sinkhorn variants. We highlight that Greenkhorn's poor convergence rate w.r.t. the fixed computational budget stems from the nature of its greedy updates. In the worst case, the algorithm updates only rows, repeatedly incurring $O(n)$ cost, causing its budget to deplete more rapidly.
\begin{figure}[H]
    \centering
    \includegraphics[width=0.99\columnwidth]{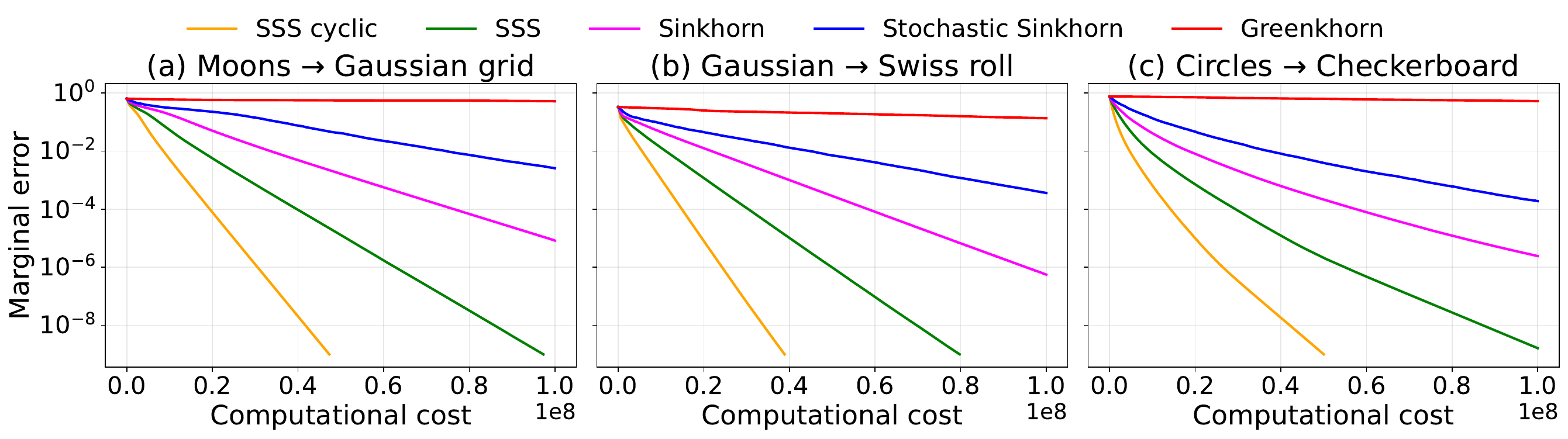}
    \caption{Convergence across 2D EOT problems.} 
    \label{fig:synthetic_comparisons}
\end{figure}
\paragraph{Color transfer}
We use images from the \texttt{STL-10} and \texttt{Oxford Flowers102} datasets as our source (to recolor) and target images (palette to mimic) respectively. We compute the OT plan between the color intensities of sampled pixels, before mapping the source to the barycentric projection of the target colors \citep{ferradans2013regularized}. We use $m=500, n=50000$, and a budget of $10^9$. From the two examples in Fig. \ref{fig:main:color_transfer_comparisons}, we see that although visually similar to Sinkhorn, both variants of SSS attain lower $\ell_1$-errors. For more samples, see Appendix \ref{paragraph:apx:color_transfer}.
\begin{figure}[H]
    \centering
    \includegraphics[width=0.99\columnwidth]{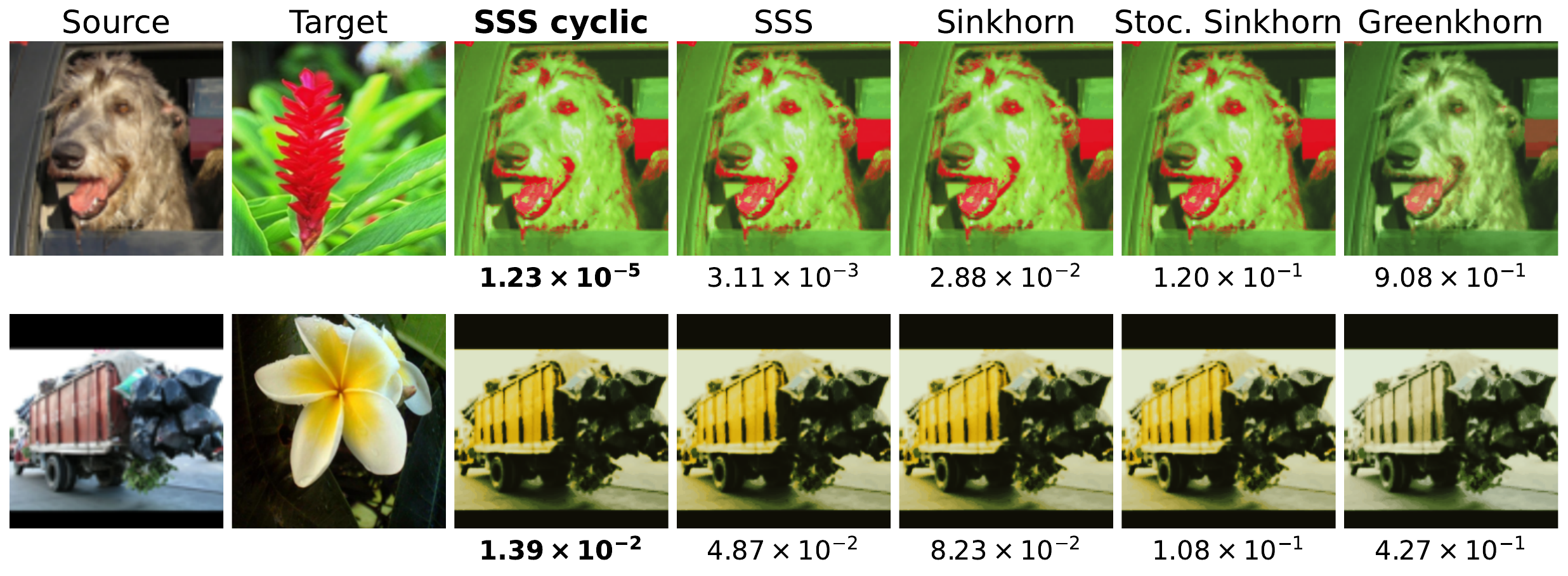}
    \caption{(\textit{Top}) Dog $\rightarrow$ Red Ginger; (\textit{Bottom}) Truck $\rightarrow$ Frangipani, with their associated final $\ell_1$-errors.} 
    \label{fig:main:color_transfer_comparisons}
\end{figure}

\paragraph{Sinkhorn Bridge} \citet{pooladian2025plugin} established that the dual potentials obtained from solving EOT can be modified to yield a plug-in estimator of the SB between measures. We replicate their quantitative experiment: evaluating the ability of Sinkhorn (or SSS) Bridge to learn Gaussian drifts \citep{bunne2023schrodinger} for $m=50$ with varying $n$, and a budget of $10^6$. We then evaluate our estimator using mean-squared error (MSE) by a \textit{Monte-Carlo approximation} with $m_\text{MC} = 10^4$. We report the final MSE (averaged over 10 runs) in Table \ref{table:sb_quantitative}. 
\begin{table}[ht]
\centering
\caption{Average final MSE across different $n$, with the standard deviations in parentheses.}
\label{table:sb_quantitative}
\begin{tabular}{lcccc}
\toprule
& \multicolumn{4}{c}{$n$} \\
\cmidrule(lr){2-5}
Method & 7000 & 8000 & 9000 & 10000 \\
\midrule

SSS cyclic 
& \shortstack{\textbf{0.701} \\ {\scriptsize (0.191)}}
& \shortstack{\textbf{0.587} \\ {\scriptsize (0.130)}}
& \shortstack{\textbf{0.493} \\ {\scriptsize (0.063)}}
& \shortstack{\textbf{0.493} \\ {\scriptsize (0.1120)}} \\

SSS 
& \shortstack{0.837 \\ {\scriptsize (0.229)}}
& \shortstack{0.718 \\ {\scriptsize (0.135)}}
& \shortstack{0.636 \\ {\scriptsize (0.078)}}
& \shortstack{0.691 \\ {\scriptsize (0.162)}} \\

Sinkhorn 
& \shortstack{1.113 \\ {\scriptsize (0.409)}}
& \shortstack{0.947 \\ {\scriptsize (0.231)}}
& \shortstack{1.019 \\ {\scriptsize (0.273)}}
& \shortstack{1.094 \\ {\scriptsize (0.429)}} \\

Greenkhorn 
& \shortstack{12.096 \\ {\scriptsize (0.276)}}
& \shortstack{11.987 \\ {\scriptsize (0.128)}}
& \shortstack{11.839 \\ {\scriptsize (0.132)}}
& \shortstack{11.808 \\ {\scriptsize (0.207)}} \\

\bottomrule
\end{tabular}
\end{table}

\subsection{Minibatch SSS} \label{subsec:exp:sss_minibatch}We demonstrate that similar to Sinkhorn, minibatch SSS can be implemented efficiently on GPUs. We deliberately construct an extremely large-scale EOT problem $m=1024$, $n = 4.5 \times 10^6$ to highlight the practical advantages of SSS in memory-constrained regimes. From Table \ref{table:main:gpu_sink_vs_SSS}, full Sinkhorn is infeasible at this scale, exceeding the GPU memory. Although block Sinkhorn and minibatch SSS (both with $b=8192$) avoid this memory bottleneck, SSS cyclic reaches the target accuracy significantly faster (about $3\times$ reduction in runtime) while having similar memory requirements.

\begin{table}[ht]
\centering
\caption{GPU memory and time required for $\ell_1 \le 10^{-2}$.}
\label{table:main:gpu_sink_vs_SSS}
\small
\begin{tabular}{lccc}
\toprule
Method
& Status
& Peak memory
& Time\\
\midrule
Sinkhorn
& OOM
& $>$ 15 GB
& -- \\

Block Sinkhorn
& $\checkmark$
& 0.1426 GB
& 35.69 s\\

Minibatch SSS
& $\checkmark$
& 0.1427 GB
& 20.32 s\\

Minibatch SSS cyclic
& $\checkmark$
& 0.1427 GB
& \textbf{11.99 s}\\
\bottomrule
\end{tabular}
\end{table}

\section{Discussion and Conclusion} \label{sec:disc}
The primary motivation for SSS is to develop a Sinkhorn variant which alleviates the high $O(mn)$ per-iteration cost. Although Sinkhorn can be implemented such that we consider only an $O(bm)$ submatrix at each iteration, existing convergence guarantees apply only to half-iterations  (full row/ column update) \citep{ghosal2025convergence}, not to intermediate iterations. SSS with minibatching also benefits from parallelization unlike Greenkhorn. 

Although all vanilla Sinkhorn variants ultimately have similar total complexities, SSS variants empirically converge faster w.r.t. computational cost. This phenomenon can be explained when analyzing SSS through the lens of a GS method. This advantage becomes especially apparent at scale, where GPU implementations reveal a substantial gap in practical runtime performance. We emphasize that we do not claim to improve upon state-of-the-art EOT solvers. Rather, our contribution is a hyperparameter-tuning-free Sinkhorn variant which can be easily adopted, and also addresses the imbalanced support regime. Since we are only concerned with Sinkhorn-type algorithms, comparisons with semi-dual methods are deferred to Appendix \ref{sec_apx:algo:comparison}.

\paragraph{Conclusion}
We propose SSS, which operates with a fixed per-iteration cost of $O(\min(m ,n))$, making it amenable to problems with highly imbalanced support sizes. We justify these improvements through our convergence analysis and experiments, demonstrating that SSS performs competitively with well-known vanilla Sinkhorn variants. SSS also admits a minibatch implementation, enabling efficient utilization of GPUs.

\section*{Acknowledgments}
This research is supported by the National Research Foundation, Singapore, the Ministry of Digital Development and Information under the AI Visiting Professorship Programme (award number AIVP-2024-004), the Singapore Ministry of Education Academic Research Fund Tier 1 (award number T1 251RES2509) and the Air Force Office of Scientific Research (award number FA2386-24-1-4011). Anzelle Lee is supported by the A*STAR Computing and Information Science (ACIS) scholarship.

\section*{AI Use Statement}
The proposed SSS algorithm was implemented manually, while generative AI tools assisted with generating visualizations, implementing our problem settings, and preparing the SSS code for public use. The literature review and proofs were developed independently by the authors, with AI tools being used to only assist in checking for correctness and suggesting corrections to certain statements. We note that one exception is Example \ref{example:main:sufficient_example}, which was developed with the help of AI tools. The manuscript was also written by the authors, with AI assistance in writing limited to refining the phrasings, fixing grammatical errors and condensing verbose portions of text. 

We have reviewed all AI-assisted work by checking that all outputs make sense. We take responsibility for the final content of this work, including text, claims, or artifacts produced with the aid of generative AI.
\bibliography{ref}
\bibliographystyle{unsrtnat}

\clearpage

\appendix
\thispagestyle{empty}

\onecolumn
\aistatstitle{Supplementary Materials}

\section{Proofs} \label{sec_apx:proofs}

\paragraph{Roadmap of theoretical results} Before presenting our proofs, we summarize the role of each result in our analysis and briefly explain how they fit together. This roadmap highlights the individual questions addressed by each result as well as their connections to the convergence behavior of SSS.
\begin{enumerate}
    \item Section \ref{subsec:main:update_rules}. We derive the update rules in terms of the primal (Lemma \ref{lemma:main:stochastic_gamma_sinkhorn}) and dual (Prop. \ref{prop:main:dual_stochastic_gamma_sinkhorn}) iterates for Stochastic $\gamma$-Sinkhorn, which forms the basis of our proposed SSS algorithm. 
    \item Section \ref{subsec:main:SSS_convergence}. We first relate the decrease in the KL-divergence of the coupling to the marignal error (Lemma \ref{lemma:ergodic_SSS}), before obtaining a bound on the remaining coupling error (Lemma \ref{lemma:main:last-iterate}). Together, these results enable us to establish the global marginal convergence rate (Theorem \ref{theorem:faster_marginal}). The convergence guarantees for SSS minibatch follows seamlessly from existing results.
    \item Section \ref{subsec:main:local_convergence}. Since Theorem \ref{theorem:faster_marginal} matches the best known rate for Sinkhorn, we examine the local dynamics of SSS to better understand differences in convergence behavior. We linearize SSS near the optimal dual potential (Lemma \ref{lemma:main:local_linearization_sss}) so that we can obtain a local (linear) convergence guarantee for SSS (Theorem \ref{theorem:main:linear_local_convergence}). Note that Theorem \ref{theorem:main:linear_local_convergence} covers the actual SSS iterates, and not merely the linearized SSS iterates. We can then obtain an epoch-wise rate comparison with Sinkhorn (Prop. \ref{prop:main:local_rate_comparison}).
    \item Section \ref{subsec:main:SSS_gs}. If we consider a fixed update ordering for SSS (cyclic SSS), we see that locally, SSS and Sinkhorn are equivalent to underrelaxed GS and Jacobi respectively (Lemma \ref{lemma:main:local_jacobi_gs_comparison}). Moreover, we see that as the support imbalance becomes extreme, then SSS $\rightarrow$ exact GS (Lemma \ref{lemma:main:fraction_exact_GS}), motivating our imbalanced setting beyond per-iteration computational gains. Finally, we establish sufficient conditions for GS dominance (Prop. \ref{lemma:main:sufficient_condition_for_GS}) and demonstrate the existence of such cases through Example \ref{example:main:sufficient_example}. Together, the SSS-GS equivalence as $m\ll n$ provides a concrete theoretical explanation for SSS's improved empirical performance in the imbalanced regime, distinguishing SSS from Sinkhorn more explicitly.
\end{enumerate}

\subsection{Section \ref{subsec:main:update_rules} Proofs}
\subsubsection{Proof of Lemma \ref{lemma:main:stochastic_gamma_sinkhorn}}
\begin{proof}
    We replace the exact first variation in Definition \ref{definition:main:gamma_sinkhorn_iterates} by the stochastic estimator $G^k$, where we consider a fixed $\gamma$. By noticing that the resulting problem is equivalent to minimizing the following functional w.r.t $\pi(\cdot \vert x)$:
    \begin{align*}
&\gamma \int G^k(y) \mu(x)\pi(y|x) \rd x \rd y + \int \mu(x)\pi(y|x) \log \frac{\pi(y|x)}{\pi^k (y|x)} \rd x \rd y,\\
    &= \int \mu(x)\pi(y|x) \log \frac{\pi(y|x)}{p^k_\gamma(y|x)} \rd x \rd y -\int \mu(x) \log Z_\gamma(x) \rd x.
\end{align*}
    The second line follows by rewriting the objective as the relative entropy w.r.t $p^k_\gamma(y \vert x)$ and recalling that $\int \pi(y \vert x) \d y = 1$. Therefore, by recognizing that the equation reduces to a weighted KL-divergence of the form 
\begin{equation*}
    \int \mu(x) \KL(\pi(\cdot \vert x ) \Vert p^k_\gamma ( \cdot \vert x)) \d x,
\end{equation*}
we obtain the desired expressions for the primal iterates. 
\end{proof}

\subsubsection{Proof of Proposition \ref{prop:main:dual_stochastic_gamma_sinkhorn}}
\begin{proof} By Lemma \ref{lemma:main:stochastic_gamma_sinkhorn}, $\pi^{k+1}(y|x)$ can be expanded as
\begingroup
\allowdisplaybreaks
\begin{align*}
    \pi^{k+1}(y|x)
    &\propto \exp\left(-\gamma G^k(y)\right)\pi^k(y|x), \\
    &\propto \exp\left(-\gamma \sum_{s=1}^k G^s(y) \right)\pi^1(y|x), \\
    &\propto \exp\left(-\gamma \sum_{s=1}^k G^s(y) - \frac{c(x,y)}{\tau} \right)\nu(y).
\end{align*}
\endgroup
Hence, the dual update for $g(y)$ is defined as $g^{k+1}(y) = g^k(y) - \gamma G^k(y) = - \gamma \sum_{s=1}^k G^s(y)$. On the other hand, the corresponding update for $f$ is simply the soft-$c$-transform defined in Eq. (\ref{eq:prelim:c-transform_f}).
\end{proof}

\subsection{Section \ref{subsec:main:SSS_convergence} Proofs}
\subsubsection{Proof of Lemma \ref{lemma:ergodic_SSS}} \label{subsec:apx:proof_lemma3.4}
\begin{proof}
We begin by expanding $\KL(\pi^* \| \pi^{k+1})$, using $Z_\gamma(x)$ (as defined in Lemma \ref{lemma:main:stochastic_gamma_sinkhorn}) and $G^k$ as follows:
\begin{align*}
    \KL(\pi^* \| \pi^{k+1})
    &= \KL(\pi^* \| \pi^k )
    + \int \pi^*(x,y) \log \frac{\pi^k(x,y)}{\pi^{k+1}(x,y)}\rd x \rd y,\\
    &= \KL(\pi^* \| \pi^k )
    + \int \pi^*(x,y) \log \frac{Z_\gamma(x)}{\exp(-\gamma G^k(y))}\rd x \rd y, \\
    &= \KL(\pi^* \| \pi^k )
    + \int \mu(x) \log Z_\gamma(x) \rd x + \gamma \int \nu(y) G^k(y) \rd y.
\end{align*}
Let $\cF_k~(k=1,2,\ldots)$ be a filtration. Then,
\begin{align}
    \bE[ \KL(\pi^* \| \pi^{k+1}) | \cF_k ]
    &= \KL(\pi^* \| \pi^k )
    + \int \mu(x) \bE[\log Z_\gamma(x) | \cF_k]\rd x + \gamma \int \nu(y) \log \frac{Y_\sharp \pi^k}{\nu(y)} \rd y, \notag \\
    &= \KL(\pi^* \| \pi^k )
    + \int \mu(x) \bE[\log Z_\gamma(x) | \cF_k]\rd x - \gamma \KL(\nu \| Y_\sharp\pi^k(y)). \label{eq:app:lemma3_1}
\end{align}
Next, we evaluate the middle term in the RHS of Eq. (\ref{eq:app:lemma3_1}) to derive the convergence rate. We define $\pi^{k+\frac{1}{2}}(x,y) = \nu(y)\pi^k(x|y)$. Since $Z_\gamma (x)$ depends on $G^k$, it is also a random variable and can be expanded as 
\begin{align*}
    Z_\gamma(x)
    &=\int \exp(-\gamma G^k(y)) \pi^k(y|x) \rd y, \\
    &=\sum_{j=1}^n \exp(-\gamma G^k(y_j)) \pi^k(y_j|x), \\
    &=\exp\left(-\gamma n \log \frac{Y_\sharp \pi^k}{\nu}(y_{j_k}) \right) \pi^k(y_{j_k}|x)
    + \sum_{j\neq j_k} \pi^k (y_j|x), \\
    &= \frac{\nu(y_{j_k})^{\gamma n}}{Y_\sharp \pi^k(y_{j_k})^{\gamma n}}\pi^k(y_{j_k}|x) + 1 - \pi^{k}(y_{j_k}|x).
\end{align*}

Therefore,
\begin{align*}
    \bE[Z_\gamma(x) | \cF_k]
    &= \frac{1}{n}\sum_{j=1}^n \left\{ \frac{\nu(y_j)^{\gamma n}}{Y_\sharp\pi^k(y_j)^{\gamma n}}\pi^k(y_j|x) + 1 - \pi^{k}(y_j|x) \right\}, \\
    &= 1 - \frac{1}{n}
    + \frac{1}{n}\sum_{j=1}^n \frac{\nu(y_j)^{\gamma n}}{Y_\sharp \pi^k(y_j)^{\gamma n}}\pi^k(y_j|x), \\
    &= 1 - \frac{1}{n}
    + \frac{1}{n\mu(x)}\sum_{j=1}^n \pi^{k+\frac{1}{2}}(x,y_j)^{\gamma n} \pi^k(x,y_j)^{1-\gamma n}, \\
    &\leq 1 - \frac{1}{n}
    + \frac{1}{n\mu(x)}X_\sharp \pi^{k+\frac{1}{2}}(x)^{\gamma n} X_\sharp\pi^k(x)^{1-\gamma n},
    \\
    &= 1 - \frac{1}{n}
    + \frac{1}{n} \left(\frac{X_\sharp\pi^{k+\frac{1}{2}} (x)}{\mu(x)} \right)^{\gamma n}.
\end{align*}
where the first equality is obtained by substituting $\pi^{k+\frac{1}{2}}$ and by rewriting $Y_\sharp \pi^k(y_j)$ in terms of its corresponding joint and conditional distributions. For the first inequality, we applied Hölder's inequality with $p=\frac{1}{\gamma n}$ and $q=\frac{1}{1-\gamma n}$. Note that Hölder's inequality with finite exponents applies for $\gamma \in (0, 1/n)$ i.e., $\beta \in (0,1)$, while at $\gamma=1/n$, the inequality holds trivially with equality.

Then, we have
\begin{align}
    \int \mu(x) \bE[\log Z_\gamma(x) | \cF_k]\rd x
    &\leq \int \mu(x) \log \bE[ Z_\gamma(x) | \cF_k]\rd x \notag, \\
    &\leq \int \mu(x) \log \left(  1 - \frac{1}{n}
    + \frac{1}{n} \left(\frac{X_\sharp\pi^{k+\frac{1}{2}} (x)}{\mu(x)} \right)^{\gamma n} \right) \rd x \notag,\\
    &\leq \int \mu(x) \left( - \frac{1}{n}
    + \frac{1}{n} \left(\frac{X_\sharp\pi^{k+\frac{1}{2}} (x)}{\mu(x)} \right)^{\gamma n} \right) \rd x \notag,\\
    &= - \frac{1}{n} + \frac{1}{n}\sum_{i=1}^m X_\sharp\pi^{k+\frac{1}{2}} (x_i)^{\gamma n} \mu(x_i)^{1-\gamma n} \notag,\\
    &= - \frac{1-\alpha^2}{4n} D_{\alpha}( X_\sharp\pi^{k+\frac{1}{2}} \| \mu ) \notag, \\
    &= - \gamma (1-\gamma n) D_{\alpha}( X_\sharp\pi^{k+\frac{1}{2}} \| \mu ), \label{eq:app:lemma3_2}
\end{align}
where $D_\alpha$ is defined in Lemma \ref{lemma:ergodic_SSS}. Combining Eq. (\ref{eq:app:lemma3_1}) and (\ref{eq:app:lemma3_2}), we get
\begin{equation}\label{eq:app:lemma3_4}
    \bE[ \KL(\pi^* \| \pi^{k+1}) | \cF_k ]
    \leq  \KL(\pi^* \| \pi^k )
    - \gamma (1-\gamma n) D_{\alpha}( X_\sharp\pi^{k+\frac{1}{2}}\| \mu )
    - \gamma \KL(\nu \| Y_\sharp\pi^k).
\end{equation}
For clarity, the inequality can be rearranged as 
\begin{equation}\label{eq:app:lemma3_3}
    (1- \gamma n) D_{\alpha}( X_\sharp\pi^{k+\frac{1}{2}}\| \mu )
    + \KL(\nu \| Y_\sharp\pi^k) \leq \frac{1}{\gamma}\KL(\pi^* \| \pi^k ) - \frac{1}{\gamma}\bE[ \KL(\pi^* \| \pi^{k+1}) | \cF_k ].
\end{equation}
Then, summing up these inequalities over $s \in \{1,2,\ldots,k\}$ and taking expectations w.r.t. all history, we can also conclude that
\begin{align*}
    \frac{1}{k} \sum_{s=1}^k \left\{ (1-\gamma n) \bE[ D_{\alpha}( X_\sharp\pi^{s+\frac{1}{2}} \| \mu ) ]
    + \bE[\KL(\nu \| Y_\sharp\pi^s)] \right\}
    \leq \frac{1}{\gamma k} \KL(\pi^* \| \pi^1 ). 
\end{align*}

\begin{remark}
    Apart from taking the limit $\gamma \rightarrow 1/n$ to show that the inequality still holds in the limit, we can also see from Eq. (\ref{eq:app:lemma3_2}) that when $\gamma = 1/n$, the $\alpha$-divergence term is reduced to 0. Thus, by excluding the $\alpha$-divergence term, the same bound holds. Moreover, since the $\alpha$-divergence term is also not used in subsequent derivations, its absence does not affect the final convergence results.
\end{remark}
\end{proof}

\subsubsection{Proof of Lemma \ref{lemma:main:last-iterate}}
We first derive the following lemma, which ensures the stability of the dual iterates when using SSS. 

\begin{lemma}[Uniform boundedness of $f^k, g^k$] \label{lemma:main:dual_boundedness}Consider SSS initialized with $g^1=0$ and $f^1=f[0]$, with $0<\gamma\le1/n$. For any optimal dual potentials
$(f^*,g^*)$, define $C:=2\max\{\|f^1-f^*\|_\infty,\|g^*\|_\infty\}$. Then, for every $k\ge1$, almost surely,
\begin{equation*}
    \max\{\|f^k-f^*\|_\infty,\|g^k-g^*\|_\infty\} \le C/2.
\end{equation*}
If $\min_jg^*(y_j)=0$, then $C\le4\|c\|_\infty/\tau$.
\end{lemma}
\begin{proof}
We adapt the sup-norm stability argument of \citet[Lemma 3.1]{lin2022efficient} to the SSS updates. By definition of the soft-$c$-transform, we get $\|g[f^k]-g[f^*]\|_\infty
\le \|f^k-f^*\|_\infty.$ Writing $a_k=\|f^k-f^*\|_\infty$, we have
\begin{align*}
    e^{-a_k}
\le
\frac{\sum_i\mu(x_i)e^{f^k(x_i)-c(x_i,y)/\tau}}
     {\sum_i\mu(x_i)e^{f^*(x_i)-c(x_i,y)/\tau}}
\le e^{a_k},
\end{align*}
where taking logarithms proves the nonexpansiveness inequality. At the sampled coordinate $j_k$, the SSS update is
\begin{equation*}
    g^{k+1}(y_{j_k})=(1-\gamma n)g^k(y_{j_k})+\gamma n g[f^k](y_{j_k}).
\end{equation*}
Since $g[f^*]=g^*$, it follows that
\begin{align*}
|g^{k+1}(y_{j_k})-g^*(y_{j_k})|
&\le (1-\gamma n)\|g^k-g^*\|_\infty +\gamma n \|f^k-f^*\|_\infty,\\
&\le \max\{\|g^k-g^*\|_\infty,\|f^k-f^*\|_\infty\},\\
\|g^{k+1}-g^*\|_\infty&\le \max\{\|g^k-g^*\|_\infty,\|f^k-f^*\|_\infty\},
\end{align*}
where the last inequality is obtained by noting that all other coordinates remain unchanged. Applying the same exp-sum argument to the
other soft transform, and using
$f^{k+1}=f[g^{k+1}]$ and $f^*=f[g^*]$, gives
\begin{equation*}
    \|f^{k+1}-f^*\|_\infty
\le \|g^{k+1}-g^*\|_\infty.
\end{equation*}

As a result, we get
\begin{align*}
&\max\{\|f^{k+1}-f^*\|_\infty,\|g^{k+1}-g^*\|_\infty\} \leq\max\{\|f^k-f^*\|_\infty,\|g^k-g^*\|_\infty\}.
\end{align*}

Since we initialize $g^1=0$, by induction, we get that for every $k \ge 1$:
\begin{equation*}
    \max\{\|f^k-f^*\|_\infty,\|g^k-g^*\|_\infty\} \le \max\{\|f^1-f^*\|_\infty,\|g^*\|_\infty\} =\frac{C}{2}.
\end{equation*}

Finally, we choose the optimal potentials such that $\min_j g^*(y_j)=0$. Then for any $j,\ell$, the relation $g^*=g[f^*]$ gives
\begin{equation*}
    |g^*(y_j)-g^*(y_\ell)|
\le \frac{\max_i|c(x_i,y_j)-c(x_i,y_\ell)|}{\tau}
\le \frac{2\|c\|_\infty}{\tau},
\end{equation*}
and thus, $\|g^*\|_\infty\le2\|c\|_\infty/\tau$. On the other hand, since $f^1=f[g^1]=f[0]$, a similar argument can be made to obtain
\begin{equation*}
    \|f^1-f^*\|_\infty=\|f[0]-f[g^*]\|_\infty\le\|g^*\|_\infty,
\end{equation*}
and hence, we can conclude that $C\le4\|c\|_\infty/\tau$. 

\end{proof}

Now, we are ready to prove the last-iterate analysis of the coupling.
\begin{proof}
For brevity, we write $V_k=\bE[\KL(\pi^*\|\pi^k)]$. Since both $\pi^*$ and $\pi^k$ have $X$-marginal $\mu$, we get
    \begin{align}
\KL(\pi^*\|\pi^k)+\KL(\pi^k\|\pi^*) &=\sum_{i,j}(\pi^*_{ij}-\pi^k_{ij})\bigl(f_i^*-f_i^k+g_j^*-g_j^k\bigr),\\
&=\langle g^*-g^k,\nu-Y_\sharp \pi^k\rangle.
\end{align}
Applying H\"older's inequality and Pinsker's inequality to Lemma \ref{lemma:main:dual_boundedness}, we get
\begin{align*}
    \KL(\pi^*\|\pi^k) & \le\frac C2\|\nu-Y_\sharp \pi^k\|_1, \\
& \le\frac C{\sqrt2}\sqrt{\KL(\nu\|Y_\sharp \pi^k)},\\
V_k&\le\frac C{\sqrt2} \sqrt{\bE[\KL(\nu\|Y_\sharp \pi^k)]},
\end{align*}
where the last line is obtained by applying expectations to both sides and Jensen's inequality. For $C>0$, Lemma \ref{lemma:ergodic_SSS} yields
\begin{equation} \label{eq:app:proofs:descent_inequality}
    V_{k+1}\le V_k-\gamma\bE[\KL(\nu\|Y_\sharp \pi^k)]\le V_k-\frac{2\gamma}{C^2}V_k^2. 
\end{equation}
If $V_k=0$ at any iteration, Eq. \ref{eq:app:proofs:descent_inequality} implies that all subsequent errors vanish. Otherwise, using $V_{k+1}\le V_k$, we get
\begin{equation*}
    \frac1{V_{k+1}}-\frac1{V_k} =\frac{V_k-V_{k+1}}{V_kV_{k+1}} \ge\frac{2\gamma}{C^2}.
\end{equation*}
Summing from $s=1$ to $k-1$ for $k \ge2$, then gives:
\begin{equation*}
    V_k\le\left(V_1^{-1}+\frac{2\gamma}{C^2}(k-1)\right)^{-1}\le\frac{C^2}{2\gamma(k-1)}.
\end{equation*}
Meanwhile, if $C = 0$, then the initialization is optimal and all subsequent coupling errors vanish.
\end{proof}

\subsubsection{Proof of Theorem \ref{theorem:faster_marginal}} \label{subsec:app:proof:faster_marignal}
\begin{proof}
    Fix an integer $k \ge 2$ and set $r=\lfloor k/2\rfloor+1$ and $L=k-r+1=\lceil k/2\rceil$. Taking expectations in Lemma \ref{lemma:ergodic_SSS} and summing from $r$ to $k$, we get 
    \begin{equation*}
        \gamma\sum_{s=r}^k \bE[\KL(\nu \Vert Y_\sharp\pi^s)]\le V_r-V_{k+1}\le V_r.
    \end{equation*}
    Since $r \ge 2$, Lemma \ref{lemma:main:last-iterate} gives
    \begin{equation*}
        \frac1L\sum_{s=r}^k \bE[\KL(\nu \Vert Y_\sharp\pi^s)] \le\frac{C^2}
{2\gamma^2\lfloor k/2\rfloor\lceil k/2\rceil}.
    \end{equation*}
    By using Pinsker's inequality and Jensen's inequality, we see also that
    \begin{align*}
        \min_{1\le s\le k}\bE\|\nu-Y_\sharp \pi^s\|_1
&\le\frac1L\sum_{s=r}^k\bE\|\nu-Y_\sharp \pi^s\|_1,\\
&\le\sqrt{\frac2L\sum_{s=r}^k \bE[\KL(\nu \Vert Y_\sharp\pi^s)]},\\
&\le\frac{C}
{\gamma\sqrt{\lfloor k/2\rfloor\lceil k/2\rceil}}.
    \end{align*}

Note that if $k$ is even, then $\lfloor k/2\rfloor\lceil k/2\rceil = k^2/4 \ge 2k^2/9$, and when $k$ is odd, 
\begin{equation*}
\lfloor k/2\rfloor\lceil k/2\rceil  = \frac{k^2-1}{4} = \frac{k^2}{4}\left(1 - \frac{1}{k^2} \right) \ge \frac{k^2}{4}\left(1 - \frac{1}{9} \right) = \frac{2k^2}{9},
\end{equation*}
allowing us to conclude that $\lfloor k/2\rfloor\lceil k/2\rceil \ge 2k^2/9$. Using this fact, coupled with $\gamma=1/n$ and $C\le4\|c\|_\infty/\tau$ (from Lemma \ref{lemma:main:dual_boundedness}), we get 
\begin{equation} \label{eq:app:proofs:almost_theorem}
    \min_{1\le s\le k}\bE\|\nu-Y_\sharp \pi^s\|_1 \le6\sqrt2\,\frac{n\|c\|_\infty}{\tau k},
\end{equation}
where we see that this matches the RHS of theorem with $K=6\sqrt{2}$. Moreover, if $R$ is independent and uniform on $\{r,\ldots,k\}$, then 
\begin{equation*}
    \bE\|\nu-Y_\sharp \pi^R\|_1=\frac1L\sum_{s=r}^k\bE\|\nu-Y_\sharp\pi^s\|_1,
\end{equation*}
and we see that the same bound still holds for the randomly selected tail iterate. We emphasize that the same bound extends to the final iterate (actual output of Algorithm \ref{alg:sgs_summary}) because each single-coordinate SSS update is nonincreasing in the $\ell_1$ marginal error. Suppose that SSS selects coordinate $y_j$ to update. Each iteration of SSS does the following:
    \begin{enumerate}
        \item Update of $g(y_j)$: sets the selected marginal to $\nu_j$ while leaving all other coordinates of $g$ unchanged. This reduces the target marginal error by exactly $d = \vert Y_\sharp \pi^k - \nu(y_j) \vert$.
        \item Update of $f$: this step ensures that $X_\sharp \pi^{k+1} = \mu$ by rescaling each coordinate of $f$. Since this rescaling `reverses the change' in Step 1, the column marginals change by a total of $d$ in $\ell_1$-distance. Hence, we see that the target marginal error therefore increases by at most $d$, which is exactly the decrease achieved in Step 1.
    \end{enumerate}
It then follows that $\Vert Y_\sharp \pi^{k+1} - \nu \Vert_1 \le \Vert Y_\sharp \pi^k - \nu \Vert_1$ at every step. Thus, even if $s$ is uniform over the tail of $\{1, \dots, T+1 \}$, the last iterate has error at most $\pi^s$. This means that the bound can simply be written as
$$\mathbb{E} [ \Vert Y_\sharp \pi^{T+1} - \nu \Vert_1 \le \frac{Kn \Vert c \Vert_\infty}{\tau(T+1)},$$
with the same constant $K$, where $\pi^{T+1}$ is the coupling recovered from the final dual potentials returned by SSS. 
\end{proof}

\subsubsection{Proof of minibatch SSS} 
\begin{proof}
We define $\beta \coloneqq \gamma n/b \in (0, 1]$. Then, we see that the minibatch estimator is 
\begin{equation*}
    G^k(y_j) = \frac{n}{b} \log \frac{Y_\sharp \pi^k(y_j)}{\nu(y_j)} \mathbf{1}_{ \{ j \in S_k \}}.
\end{equation*}
Combined with the fact that $\bP(j \in S_k) = b/n$, we immediately get
\begin{equation*}
    \bE[G^k(y_j) \vert \cF_k] = \log \frac{Y_\sharp \pi^k(y_j)}{\nu(y_j)},
\end{equation*}
where we see that the last term in Eq. \eqref{eq:app:lemma3_1} is identical to that of the single coordinate setting. Thus, the only place requiring additional calculations concerns the middle term involving $Z_\gamma(x)$. Following the proof steps laid out in Section \ref{subsec:apx:proof_lemma3.4}, we have
\begin{align*}
    Z_\gamma(x) & =\sum^n_{j=1} \exp(-\gamma G^k(y_j)) \pi^k(y_j \vert x), \\
    & = 1 + \sum_{j \in S_k} \left[\left( \frac{\nu(y_j)}{Y_\sharp \pi^k(y_j)}\right)^\beta - 1 \right] \pi^k(y_j \vert x), \\
    \bE[Z_\gamma (x) \vert \cF_k] & = 1 - \frac{b}{n} + \frac{b}{n} \sum^n_{j=1} \left( \frac{\nu(y_j)}{Y_\sharp \pi^k(y_j)}\right)^\beta \pi^k(y_j \vert x), \\
    & = 1 - \frac{b}{n} + \frac{b}{n} \frac{1}{\mu(x)} \sum^n_{j=1} \left( \pi^{k+\frac{1}{2}}(x, y_j)\right)^\beta (\pi^k(x, y_j))^{1-\beta},\\
    & \le 1 - \frac{b}{n} + \frac{b}{n}  \left(\frac{X_\sharp \pi^{k+\frac{1}{2}}(x)}{\mu(x)} \right)^\beta,
\end{align*}
where the last line is obtained by applying H\"older's inequality with exponents $1/\beta$ and $1/(1- \beta)$. Thus, our analogue of Eq. \eqref{eq:app:lemma3_2} becomes 
\begin{equation*}
    \int \mu(x) \bE [ \log Z_\gamma(x) \vert \cF_k] \d x \le -\gamma (1-\beta) D_\alpha(X_\sharp \pi^{k+\frac{1}{2}} \Vert \mu),
\end{equation*}
where $\alpha = 2\beta -1 = 2\gamma n/b - 1$. As a result, the exact minibatch counterpart of Lemma \ref{lemma:ergodic_SSS} is 
\begin{equation}
    \bE[\KL(\pi^* \Vert \pi^{k+1}) \vert \cF_k] \le \KL(\pi^* \Vert \pi^k) - \gamma \left( 1 - \frac{\gamma n}{b}\right)D_\alpha (X_\sharp \pi^{k+\frac{1}{2}} \Vert \mu) - \gamma \KL(\nu \Vert Y_\sharp \pi^k). \label{eq:apx:minibatch_changed_line}
\end{equation}

The potential stability argument also extends naturally to minibatches as each selected coordinate satisfies 
\begin{equation*}
    g^{k+1}(y_j) =(1-\beta)g^k(y_j)+\beta g[f^k](y_j),
\end{equation*}
while unselected coordinates remain unchanged. Hence, Lemma \ref{lemma:main:dual_boundedness} and the proof of Lemma \ref{lemma:main:last-iterate} apply. For $k \ge 2$, this gives
\begin{equation*}
    \bE[\KL(\pi^*\|\pi^k)]
\le\frac{C^2}{2\gamma(k-1)} = \frac{nC^2}{2b(k-1)} = O\!\left(\frac{n\|c\|_\infty^2}{b\tau^2k}\right),
\end{equation*}
when we take $\gamma = b/n$. Furthermore, we can repeat the tail argument in Appendix \ref{subsec:app:proof:faster_marignal} for a uniformly selected tail iterate $R$ to then get
\begin{equation*}
    \bE\|\nu-Y_\sharp\pi^R\|_1
\le6\sqrt2\,\frac{n\|c\|_\infty}{b\tau k}.
\end{equation*}
Suppressing the fixed cost scale, expected marginal $\ell_1$-error $\varepsilon$ requires $O(n/(b\tau\varepsilon))$ iterations and $O(mn/(\tau\varepsilon))$ cost, matching the total computational complexity derived for single coordinate sampling SSS. 
\end{proof}



\subsection{Section \ref{subsec:main:local_convergence} Proofs}
\subsubsection{Preliminaries for local analysis} \label{subsec:apx:local_convergence_prelim}
For ease of notation, all unlabeled norms are Euclidean, and we begin by defining several auxiliary quantities that will be useful in our subsequent analysis. Additionally, since we focus on finitely supported measures, corresponding integrals are written as finite sums. Note that some of these are simply equivalent representations for quantities already introduced in the main text. 
\begin{enumerate}
    \item The Gibbs kernel induced by the transport cost:
    \begin{equation}
    K(x_i, y_j) \coloneqq \exp \left(-\frac{c(x_i, y_j)}{\tau} \right).
\end{equation}
\item The normalizing factor associated with $g$:
\begin{equation}
    S_g(x_i) \coloneqq \sum_j \nu(y_j) K(x_i, y_j) \exp[g(y_j)] \Longleftrightarrow f[g](x_i) = - \log S_g(x_i), \label{eq:apx:sum}
\end{equation}
where its log value directly determines the soft-$c$-transform $f[g]$.
\item The log-marginal mismatch at coordinate $y_j$:
\begin{equation}
    r_g(y_j) \coloneqq\log Y_\sharp \pi_g(y_j) - \log \nu(y_j) ,\label{eq:apx:SSS_update}
\end{equation}
where we highlight that $r_g(y_j) = 0$ only when the current $Y$-marginal matches $\nu(y_j)$ at that coordinate. 
\item The coupling induced by $g$ after substituting $f = f[g]$:
\begin{equation}
    \pi_g(x_i, y_j)\coloneqq \mu(x_i) \nu(y_j) K(x_i, y_j) \exp(f[g](x_i) + g(y_j)) ,\label{eq:apx:recovering_pi}
\end{equation}
where the $X$-marginal constraint is automatically satisfied.
\item The semi-dual objective of the EOT problem:
\begin{equation}
    \Phi(g) \coloneqq -D(f[g], g)\label{eq:apx:semi_dual},
\end{equation}
where we use $D(f[g],g)$ to represent the quantity to be maximized in Eq. \eqref{eq:prelim:EOT_dual}. 
\item The conditional distribution of $y_j$ given $x_i$ under the current $\pi$:
\begin{equation}
    p_g(x_i, y_j) \coloneqq \frac{\nu(y_j) K(x_i, y_j) \exp(g(y_j))}{S_g(x_i)}= \frac{\pi_g(x_i, y_j)}{\mu(x_i)}.\label{eq:apx_overall:conditional_prob}
\end{equation}
\end{enumerate}

Before we proceed with the local convergence analysis, we first compute the gradient and Hessians of the dual in the lemma below. 
\begin{lemma}[Properties of $\Phi$]
    The semi-dual objective $\Phi$ satisfies
\begin{equation*}
    \nabla \Phi(g)=Y_\sharp\pi_g-\nu,
\end{equation*}
and we also see that at the optimal $g^*$, $H_\nu\coloneqq \nabla^2 \Phi(g^*) = D_\nu(I - P)$, where $D_\nu = \text{diag}(\nu_1, \dots, \nu_n)$.
\end{lemma}
\begin{proof}
    From the dual problem in Eq. \eqref{eq:prelim:EOT_dual}, we have
    \begin{align*}
        D(f[g],g) &= \sum_i \mu(x_i) f[g](x_i) + \sum_j \nu(y_j) g(y_j) - \sum_i \mu(x_i)\exp(f[g](x_i)) \sum_j \nu(y_j) K(x_i,y_j) \exp(g(y_j)), \\
        & = -\sum_i \mu(x_i) \log S_g(x_i)+ \sum_j \nu(y_j) g(y_j) - \sum_i \mu(x_i) \left( \frac{1}{S_g(x_i)}\right) S_g(x_i), \\
        \Phi(g) &= \sum_i \mu(x_i) \log S_g(x_i) - \sum_j \nu(y_j) g(y_j) + 1, \\
        \frac{\partial \Phi(g)}{\partial g(y_j)} &= \sum_i \mu(x_i) \frac{\partial}{\partial g(y_j)} \log S_g(x_i) - \nu(y_j),\\
        &= \sum_i \mu(x_i) \frac{1}{S_g(x_i)}\cdot \left\{ \nu(y_j) K(x_i, y_j) \exp(g(y_j))\right\} - \nu(y_j), \\
        &= \sum_i \mu(x_i) p_g(x_i, y_j) - \nu(y_j), \\
        & = \sum_i \pi_g(x_i, y_j) - \nu(y_j), \\
        &= Y_\sharp\pi_g(y_j) - \nu(y_j).
    \end{align*}
    Thus, we can conclude that $\nabla \Phi(g) = Y_\sharp \pi_g(y) - \nu(y)$, and at $g^*$, $\nabla \Phi(g^*) = 0$. We note that the following expression can also be obtained via explicit computations
    \begin{align*}
        \frac{\partial p_g(x_i, y_j)}{\partial g(y_\ell)} &= \frac{\nu(y_j) K(x_i, y_j) \exp(g(y_j))}{S_g(x_i)} \cdot \left[\delta_{j\ell} - \frac{\nu(y_\ell) K(x_i, y_\ell) \exp(g(y_\ell))}{S_g(x_i)} \right], \\
        &= p_g(x_i, y_j) (\delta_{j\ell} - p_g(x_i, y_\ell)),
    \end{align*}
    where $\delta_{j\ell} = 1$ if $j = \ell$, and $\delta_{j\ell} = 0$ otherwise. Next, we compute the Hessian as follows:

    \begin{align*}
        \frac{\partial \Phi}{\partial g(y_j)} &= \sum_i \mu(x_i) p_g(x_i, y_j) - \nu(y_j), \\
        \frac{\partial ^2 \Phi}{\partial g(y_j) \partial g(y_\ell)}&=\sum_i \mu(x_i) p_g(x_i, y_j) \cdot(\delta_{j\ell} - p_g(x_i, y_\ell)),\\
        & = \delta_{j\ell} \cdot \sum_i \mu(x_i) p_g(x_i, y_j) - \sum_i \mu(x_i) p_g(x_i, y_j) p_g(x_i, y_\ell),\\
       [\nabla^2\Phi(g)](y_j, y_\ell)& = \delta_{j\ell} \cdot Y_\sharp \pi_g(y_j) - \sum_i \frac{\pi_g(x_i, y_j)\cdot \pi_g(x_i, y_\ell)}{\mu(x_i)}. 
    \end{align*}
    At the optimal $g^*$, we get 
    \begin{align*}
        [\nabla^2 \Phi(g^*)](y_j, y_\ell) &= \delta_{j\ell} \cdot \nu(y_j) - \sum_i \frac{\pi^*(x_i, y_j) \cdot \pi^*(x_i, y_\ell)}{\mu(x_i)}, \\
        & = \delta_{j\ell} \cdot \nu(y_j) - \nu(y_j) P(y_j, y_\ell),\\
        &= \nu(y_j) \cdot (\delta_{j\ell} - P(y_j, y_\ell)),\\
        \nabla^2 \Phi(g^*) &= D_\nu(I-P),\\
        &=H_\nu.
    \end{align*}
\end{proof}

We can also deduce several properties of $H_\nu$ in the following result.
\begin{lemma}[Properties of $H_\nu$] For $H_\nu \coloneqq D_\nu(I-P)$, $H_\nu\succeq 0$ and $\text{ker}(H_\nu) = \text{span} \{ \mathbf{1} \}$. \label{lemma:apx:properties_G}
\end{lemma}
\begin{proof}
    Defining the optimal conditional distribution as $p^*(x_i, y_j) \coloneqq \pi^*(x_i, y_j)/ \mu(x_i)$, for any vector $v \in \bR^n$, we have 
    \begin{align*}
        v ^\top H_\nu v &= \sum_j \nu(y_j) v(y_j)^2 - \sum_i \frac{1}{\mu(x_i)} \left(\sum_j \pi^*(x_i, y_j) v(y_j) \right)^2, \\
        & = \sum_j\left(\sum_i  \pi^*(x_i, y_j)  \right) v(y_j)^2  - \sum_i \mu_i \left(\sum_j p^*(x_i, y_j) v(y_j) \right)^2,\\
        & = \left(\sum_i \mu(x_i) \sum_j p^*(x_i, y_j)  v(y_j)^2 \right)- \sum_i \mu_i \left(\sum_j p^*(x_i, y_j) v(y_j)\right)^2,\\
        & = \sum_i \mu(x_i)\left(\sum_j p^*(x_i, y_j)v(y_j)^2 - \left(\sum_j p^*(x_i, y_j) v(y_j) \right)^2\right),\\
        & = \sum_i \mu(x_i) \text{Var}_{p^*_i}(v)  \geq 0,\\
    \end{align*}
    and since this holds for every $v$, $H_\nu \succeq 0$. To characterize the null space, observe that for any $v \in \bR^n$,
    \begin{equation*}
        v^\top H_\nu v = \sum_j \nu(y_j)v(y_j)^2 - \sum_i \frac{1}{\mu(x_i)} \left(\sum_j \pi^*(x_i, y_j) v(y_j) \right)^2 = \sum_ i \mu(x_i) \text{Var}_{Y \sim \pi^*(\cdot \vert x_i)}[v(Y)].
    \end{equation*}
    Since the EOT coupling has full support, the RHS only vanishes if and only if $v$ is constant over $Y$ i.e. $v(y_1) = v(y_2) = \dots =v(y_n)$, or $v = c \mathbf{1}$, for $c \in \bR$. Hence, $\text{ker}(H_\nu) = \text{span} \{ \mathbf{1} \}$.
\end{proof}

\subsubsection{Proof of Lemma \ref{lemma:main:local_linearization_sss}}
\begin{proof}
    From Eq. \eqref{eq:apx:SSS_update}, we get 
    \begin{align*}
\frac{\partial r_g(y_j)}{\partial g(y_\ell)} & = \frac{1}{Y_\sharp \pi_g(y_j)} \cdot \frac{\partial Y_\sharp \pi_g(y_j)}{\partial g(y_\ell)},\\
    & = \frac{1}{Y_\sharp \pi_g(y_j)}\sum_i \frac{\partial \pi_g(x_i, y_j)}{\partial g(y_\ell)}, \\
    & = \frac{1}{Y_\sharp \pi_g(y_j)}\sum_i \frac{\partial p_g(x_i, y_j)}{\partial g(y_\ell)}\mu(x_i),\\
    & = \frac{1}{Y_\sharp \pi_g(y_j)}\sum_i p_g(x_i, y_j)\mu(x_i) \cdot(\delta_{j\ell} - p_g(x_i, y_\ell)),\\
    & = \frac{1}{Y_\sharp \pi_g(y_j)}\sum_i \pi_g(x_i, y_j) \cdot \left(\delta_{j\ell} - \frac{\pi_g(x_i, y_\ell)}{\mu(x_i)} \right),\\
    & = \frac{1}{Y_\sharp \pi_g(y_j)} \left(\delta_{j\ell} \cdot Y_\sharp \pi_g(y_j)- \sum_i \frac{\pi_g(x_i, y_j) \cdot \pi_g(x_i, y_\ell)}{\mu(x_i)} \right),\\
    \frac{\partial r_g(y_j)}{\partial g(y_\ell)}\bigg|_{g= g^*}& = \frac{1}{\nu(y_j)}(\delta_{j\ell} \cdot \nu(y_j) - P(y_j, y_\ell) \cdot  \nu(y_j)), \\
    & = \delta_{j\ell} - P(y_j, y_\ell).\\
\end{align*} 
Thus, we can conclude that $\nabla r_{g^*}(y_j)^\top = e^\top_j (I-P)$, and that for some small $h$, we have $r_{g^*+h} (y_j) \approx e^\top_j(I-P)h$. Considering the Taylor expansion around $g^*$, we get
\begin{align}
    r_{g^*+h} (y_j) &= r_{g^*}(y_j) + \nabla r_{g^*}(y_j)^\top h + \int ^1_0(1- \theta) h^\top \nabla^2 r_{g^* + \theta h} (y_j) h ~d \theta, \label{eq:app:proofs:taylor_expansion} \\
    & = e^T_j (I-P)h + O(\Vert h \Vert^2). \nonumber
\end{align}
We use $j_k$ to denote the coordinate $j$ selected at time step $k$. Define $h^k \coloneqq g^k - g^*$, the local approximation of SSS is given by:
\begin{align*}
    h^{k+1}(y_{j_k}) &= g^{k+1}(y_{j_k}) - g^*(y_{j_k}),\\
    & = g^k(y_{j_k}) - \gamma n r_{g^k}(y_{j_k}) - g^*(y_{j_k}), \\
    & = h^k(y_{j_k}) - \gamma n r_{g^k} (y_{j_k}),\\
    & = h^k(y_{j_k}) - \gamma n \left( h^k(y_{j_k}) - \sum_\ell P(y_j, y_\ell) h^k(y_{\ell}) + O(\Vert h^k \Vert^2)\right), \\
    & = (1- \gamma n) h^k(y_{j_k}) + \gamma n\left( \sum_\ell P(y_j, y_\ell) h^k(y_{\ell}) + O(\Vert h^k\Vert^2) \right),
\end{align*}

where the first equality is obtained by noting that a single SSS update step to $g$ changes its quantity by $\gamma n r_{g}(y_j)$. For $\gamma n = 1$, which corresponds to the maximal step size choice of $\gamma = 1/n$, we get 
\begin{equation} \label{eq:apx:local_linearization:update}
    h^{k+1} = g^{k+1} - g^* = (I- e_{j_k} e_{j_k}^\top(I-P))h^k + O(\Vert h^k \Vert^2)e_{j_k}.
\end{equation}

Note that the dual potential $g^*$ is unique up to an additive constant i.e. $g \mapsto g + c \mathbf{1}$ leaves the induced coupling unchanged since $f[g+ c \mathbf{1}] = f[g] - c$. As such, this means that both $h$ and $h + c \mathbf{1}$ represent the same coupling. This invariance will be accounted for explicitly later.
\end{proof}

\subsubsection{Proof of Theorem \ref{theorem:main:linear_local_convergence}}
\begin{proof}
     We first express $P$ using its natural $\nu$-weighted coordinates so that it becomes symmetric and PSD, which is precisely achieved by defining $S \coloneqq D_\nu^{\frac{1}{2}} P D^{-\frac{1}{2}}_\nu$. Note that this symmetric representation is standard in the local spectral analysis of the Sinkhorn algorithm \citep{knight2008sinkhorn,qu2026sinkhorn}, which we use here to analyze the coordinate updates of SSS. Before we proceed, we can also verify the following properties of $S$:
     \begin{enumerate}
        \item $S$ is symmetric: 
        \begin{align*}
            S^\top &  = \left(D_\nu^{\frac{1}{2}} \left(D_\nu^{-1} (\Pi^*)^\top D^{-1}_\mu \Pi^* \right)D^{-\frac{1}{2}}_\nu  \right)^\top, \\
            & = D_\nu^{-\frac{1}{2}} \left(D^{-1}_\nu(\Pi^*)^\top D^{-1}_\mu \Pi^* \right)^\top D^{\frac{1}{2}}_\nu  , \\
            & = D_\nu^{-\frac{1}{2}} \left((\Pi^*)^\top D^{-1}_\mu \Pi^* \right)D^{-\frac{1}{2}}_\nu, \\
            & = D_\nu^{\frac{1}{2}}D^{-1}_\nu \left((\Pi^*)^\top D^{-1}_\mu \Pi^* \right)D^{-\frac{1}{2}}_\nu,  \\
            & =S.
        \end{align*}
        \item $S$ is PSD:
        \begin{equation*}
            S = \left( D_\nu^{-\frac{1}{2}} (\Pi^*)^\top D^{-\frac{1}{2}}_\mu \right) \left(D_\mu^{-\frac{1}{2}} \Pi^* D^{-\frac{1}{2}}_\nu\right) =\left(D_\mu^{-\frac{1}{2}} \Pi^* D^{-\frac{1}{2}}_\nu\right)^\top \left(D_\mu^{-\frac{1}{2}} \Pi^* D^{-\frac{1}{2}}_\nu\right) \succeq 0.
        \end{equation*}
        \item $\sqrt{\nu}$ is an eigenvector of $S$ with eigenvalue of $1$:
        \begin{equation*}
            S \sqrt{\nu} = D_\nu^{-\frac{1}{2}}(\Pi^*)^\top D^{-1}_\mu \Pi^* D^{-\frac{1}{2}}_\nu \sqrt{\nu} = D_\nu^{-\frac{1}{2}}(\Pi^*) ^\top D^{-1}_\mu ( \Pi^* \mathbf{1}) = D_\nu^{-\frac{1}{2}} \left((\Pi^*)^\top \mathbf{1} \right) = \sqrt{\nu}.
        \end{equation*}
    \end{enumerate}
    With reference to Eq. \eqref{eq:apx:local_linearization:update}, since $I-P$ governs the local SSS update, we define its symmetric counterpart as $A \coloneqq I - S$. As $S\sqrt{\nu}= \sqrt{\nu}$, we have $A \sqrt{\nu} = 0$, where the zero eigenvalue corresponds to the additive invariance of $g$. Moreover, by noting that 
    \begin{equation*}
        H_\nu = D_\nu(I-P) = D_\nu - D_\nu (D_\nu^{-\frac{1}{2}}SD_\nu^{\frac{1}{2}}) = D_\nu^\frac{1}{2} (I - S)D^\frac{1}{2}_\nu = D_\nu^\frac{1}{2}AD_\nu^\frac{1}{2},
    \end{equation*}
    and $H_\nu \succeq0$ from Lemma \ref{lemma:apx:properties_G}, it follows that $A \succeq 0$. Next, for any $v \in \text{ker}(H_\nu)$, we have 
    \begin{align*}
        H_\nu v & = 0,\\
        D_\nu^\frac{1}{2}AD_\nu^\frac{1}{2}v& = 0, \\
        A(D_\nu^\frac{1}{2}v)& = 0, 
    \end{align*}
    and thus, 
    \begin{equation*}
        \text{ker}(A) = D_\nu^\frac{1}{2} \cdot\text{ker}(H_\nu)  = \text{span} \{ \sqrt{\nu} \},
    \end{equation*}
    where we use the fact that $\text{ker}(H_\nu) = \text{span}\{ \mathbf{1}\}$ from Lemma \ref{lemma:apx:properties_G}. Combining the fact that $A\succeq 0$, is symmetric and its kernel is one-dimensional, we can conclude that it has exactly one zero eigenvalue which corresponds to $\sqrt{\nu}$, while its remaining $n-1$ eigenvalues are strictly positive. 

    Next, we derive several key quantities by exploiting the specific structure of $A$. Since $\text{ker}(A) = \text{span}\{ \sqrt{\nu}\}$ and $A$ is symmetric, we can choose orthonormal eigenvectors: $\sqrt{\nu}, u_1, \dots, u_{n-1}$ such that $A\sqrt{\nu} = 0$ and $Au_\ell = a_\ell u_\ell$, for $a_\ell > 0$ and $\ell = 1 , \dots, n-1$. Similar to how we use $S$ to represent $P$ in a symmetric coordinate system, we can do the same thing for the perturbation, by defining $z^k \coloneqq D_\nu^\frac{1}{2} h^k$. Then, $z_k$ can be written as $z^k = c_0 \sqrt{\nu} + \sum^{n-1}_{\ell =1} c_\ell u _\ell $, where $c_0 = \sqrt{\nu}^\top z^k$ and $c_\ell = u^\top_\ell z^k$. Thus, for $\delta_A \coloneqq \min_{\ell = 1, \dots, n-1} ~ a_\ell >0$, we have
    \begin{align}
        Az^k & = c_0 (A \sqrt{\nu}) + \sum^{n-1}_{\ell = 1} c_\ell A u_\ell = \sum^{n-1}_{\ell=1}c_\ell a_\ell u_\ell, \nonumber \\
        \Vert A z^k \Vert^2 &= \left \Vert \sum^{n-1}_{\ell = 1} c_\ell a_\ell u _\ell \right \Vert^2 = \sum^{n-1}_{\ell = 1} a^2_\ell c_\ell^2\geq \delta_A\sum^{n-1}_{\ell=1}a_\ell c_\ell^2,\label{eq:apx:comparison:intermediate_1}
    \end{align}
    and from $V^k = (z^k)^\top A z^k$, we have
    \begin{align}
        V^{k} &= \left(c_0 \sqrt{\nu} + \sum^{n-1}_{q=1} c_q u_q \right)^\top \left( \sum^{n-1}_{\ell = 1} c_\ell a_\ell u_\ell\right), \nonumber \\
        & = c_0 \sum^{n-1}_{\ell = 1}a_\ell c_\ell (\sqrt{\nu})^\top u_\ell + \sum^{n-1}_{q=1} \sum^{n-1}_{\ell =1} c_q a_\ell c_\ell u_q^\top u_\ell, \nonumber \\
        & = \sum^{n-1}_{\ell=1} a _\ell c_\ell ^2.  \label{eq:apx:comparison:intermediate_2}
    \end{align}

     From Eq. \eqref{eq:apx:local_linearization:update}, we have
    \begin{align}
        z^{k+1} = D_\nu^{\frac{1}{2}} h^{k+1} & = D_\nu^{\frac{1}{2}} \left(h^k - e_{j_k}[(I-P)h^k]_{j_k}  + O(\Vert h^k \Vert^2)\right), \nonumber \\
        & = D_\nu^{\frac{1}{2}} \left(h^k - e_{j_k} \left[ \left(I - D_\nu^{-\frac{1}{2}}SD_\nu^{\frac{1}{2}} \right)h^k\right]_{j_k}  + O(\Vert h^k \Vert^2)\right),\nonumber\\
        & = D_\nu^{\frac{1}{2}} \left(h^k - e_{j_k} \left[ D_\nu^{-\frac{1}{2}}D_\nu^{\frac{1}{2}}h^k - D_\nu^{-\frac{1}{2}}SD_\nu^{\frac{1}{2}} h^k\right]_{j_k}  + O(\Vert h^k \Vert^2)\right),\nonumber\\
        & = D_\nu^{\frac{1}{2}} \left(h^k - e_{j_k} \left[ D_\nu^{-\frac{1}{2}}z^k - D_\nu^{-\frac{1}{2}}S z^k\right]_{j_k}  + O(\Vert h^k \Vert^2)\right),\nonumber\\
        & = D_\nu^{\frac{1}{2}} \left(h^k - e_{j_k} \left( D_\nu^{-\frac{1}{2}}Az^k  \right)(y_{j_k})+ O(\Vert h^k \Vert^2)\right), \nonumber\\
        & = z^k - e_{j_k} (Az^k)(y_{j_k}) + O( \Vert z^k \Vert^2). \label{eq:apx:comparison:one_step_z}
    \end{align}

    We now consider the exact linearized dynamics i.e., first order terms in Eq. \eqref{eq:apx:comparison:one_step_z}. Note that the following argument parallels the random coordinate descent analysis of \citet{leventhal2010randomized}, adapted to the SSS update and uniform coordinate sampling. To track the local error under this linearized dynamics, we also define $V^k \coloneqq (z^k)^\top Az^k$, which can be seen as simply the local quadratic error in the symmetric coordinate system, as well. With this definition of $V^k$, we see that 
    \begin{align*}
        V^k = (z^k)^\top A z^k &= \left(D^{\frac{1}{2}}_\nu h^k \right)^\top A \left(D^{\frac{1}{2}}_\nu h^k\right), \\
        & = (h^k)^\top D_\nu^{\frac{1}{2}} AD_\nu^{\frac{1}{2}} h^k, \\
        & = (h^k)^\top \left( D_\nu -D_\nu^\frac{1}{2}SD_\nu^{\frac{1}{2}}\right) h^k, \\
        & = (h^k)^\top \left(D_\nu - D_\nu^\frac{1}{2} \left(D_\nu^{-\frac{1}{2}}(\Pi^*)^\top D^{-1}_\mu (\Pi^*) D_\nu^{-\frac{1}{2}} \right)D_\nu^{\frac{1}{2}} \right)h^k,\\
        & = (h^k) ^\top \left(D_\nu - (\Pi^*)^\top D^{-1}_\mu \Pi^* \right) h^k, \\
        & = (h^k)^\top H_\nu h^k.
    \end{align*}

    Using Eq. \eqref{eq:apx:comparison:one_step_z}, we get 
    \begin{align}
        V^{k+1} = (z^{k+1})^\top A z^{k+1} &= \left(z^k - e_{j_k} (Az^k)(y_{j_k}) \right) ^\top A (z^k - e_{j_k} (A z^k)(y_{j_k})), \nonumber\\
        & = (z^k)^\top A z^k -2(Az^k)(y_{j_k}) e^\top_{j_k} (Az^k) + \left((Az^k)(y_{j_k}) \right)^2 e^\top_{j_k} Ae_{j_k}, \nonumber\\
        & = V^k - 2\left((Az^k)(y_{j_k}) \right)^2  +A(y_{j_k}, y_{j_k})\left((Az^k)(y_{j_k}) \right)^2, \nonumber\\
        & = V^k -(2 - A(y_{j_k}, y_{j_k})) \left((Az^k)(y_{j_k}) \right)^2, \nonumber\\
        & = V^k - (1+ S(y_{j_k}, y_{j_k}))\left((Az^k)(y_{j_k}) \right)^2. \label{eq:apx:comparison:one_step_v}
    \end{align}

 Since we know that $j_k \sim \text{Uniform}\{1, \dots n\}$. Conditioning on $z_k$, we get from Eq. \eqref{eq:apx:comparison:one_step_v} that
\begin{align*}
    \bE_{\text{wr}}[V^{k+1} \vert z^k ] &= V^k - \bE_{\text{wr}} \left[ \left(1 + S(y_{j_k} , y_{j_k}) \right) \left((Az^k)(y_{j_k} \right))^2 \vert z^k\right], \\
    & = V^k - \frac{1}{n} \sum^n_{j =1} \left(1 + S(y_{j} , y_{j} )\right) \left((Az^k)(y_{j} \right))^2, \\
    & \leq V^k -\frac{1}{n} \sum^n_{j=1} \left((Az^k)(y_{j} \right))^2, \\
    & = V^k - \frac{1}{n} \Vert Az^k \Vert^2, \\
    & \leq  V^k  -  \frac{\delta_A}{n}\sum^{k-1}_{\ell=1}a_\ell c_\ell^2, \\
    & = \left(1 - \frac{\delta_A}{n} \right)V^k,
\end{align*}
where the last two lines are obtained by using Eq. \eqref{eq:apx:comparison:intermediate_1} and \eqref{eq:apx:comparison:intermediate_2}. 

Finally, with-replacement SSS for a whole epoch can be obtained by repeatedly using the conditional expectation as follows
\begin{align}
    \bE_{\text{wr}}[V^{n+1} \vert z^1 ] & = \bE_{\text{wr}}[\bE_{\text{wr}}[V^{n+1} \vert z^{n} ] \vert z^1], \nonumber \\
    & \leq \left(1 - \frac{\delta_A}{n} \right) \bE_{\text{wr}}[V^{n} \vert z^1], \nonumber\\
     &\qquad \qquad \qquad \vdots \nonumber \\
    &\leq \left(1 - \frac{\delta_A}{n} \right)^nV^1. \label{eq:app:proofs:linear_linearized_SSS}
\end{align}

\paragraph{Extension to nonlinear SSS iterates} In Eq. \eqref{eq:app:proofs:linear_linearized_SSS}, we only consider the linearized SSS iterates. In what follows, we show that this result can be easily extended to cover the nonlinear SSS iterates, matching the true output of our proposed algorithm. We see that the actual update of the selected coordinate $j_k$ can be expressed as 
\begin{align*}
    g^{k+1}&=g^k-e_{j_k}r_{g^k}(y_{j_k}), \\
    z^{k+1}&=D_\nu^{\frac{1}{2}}\left(g^k-g^*-e_{j_k}r_{g^k}(y_{j_k})\right), \\
    & = D_\nu^{\frac{1}{2}}(g^k - g^*) - D_\nu^{\frac{1}{2}}e_{j_k}r_{g^k}(y_{j_k}),\\
    &=z^k-e_{j_k}\sqrt{\nu(y_{j_k})}r_{g^k}(y_{j_k}),
\end{align*}
where the second equality is obtained by subtracting $g^*$ and multiplying by $D_\nu^{\frac{1}{2}}$, then applying the definition of $z^k$. Next, for any error vector $z$ and coordinate $j$, we define the exact remainder in Eq. \eqref{eq:apx:comparison:one_step_z} as
\begin{equation} \label{eq:app:proofs:remainder}
    R_j(z)\coloneqq -e_j\left[ \sqrt{\nu(y_j)}\,r_{g^*+D_\nu^{-\frac{1}{2}}z}(y_j) -(Az)(y_j) \right].
\end{equation}
Since $g^k=g^*+D_\nu^{-\frac{1}{2}}z^k$, evaluating this definition at $z=z^k$ and $j=j_k$ gives precisely the actual update minus its linearized counterpart:
\begin{equation*}
    R_{j_k}(z^k)=\left[z^k-e_{j_k}\sqrt{\nu(y_{j_k})}\,r_{g^k}(y_{j_k})\right] -\left[z^k-e_{j_k}(Az^k)(y_{j_k})\right].
\end{equation*}
For notational simplicity, we consider an arbitrary coordinate $j$ and perturbation $h$ for the remainder estimates, with $g=g^\ast+h$ and $z=D_\nu^{1/2}h$. From Eq. \eqref{eq:app:proofs:taylor_expansion}, we see that the functions $g\mapsto r_g(y_j)$ have continuous second derivatives in the finite, positive-kernel setting. Thus, on a sufficiently small closed neighborhood of $g^\ast$, we can choose $M>0$ to bound their Hessian operator norms uniformly over finite coordinates $j$. Taylor's Theorem therefore gives
\begin{equation}
     \left|r_{g^*+h}(y_j)-((I-P)h)_j\right|\le \frac{M}{2}\Vert h\Vert^2. \label{eq:app:proofs:M_bound}
\end{equation}

Then, from Eq. \eqref{eq:app:proofs:remainder}, we have
\begin{align*}
    \Vert R_j(z)\Vert&=\sqrt{\nu(y_j)}\left|r_{g^\ast+h}(y_j)-((I-P)h)_j\right|,\\
    &\le \frac{\sqrt{\nu(y_j)}M}{2}\Vert h\Vert^2,\\
    & =\frac{\sqrt{\nu(y_j)}M}{2} \cdot  \sum_{\ell=1}^n\frac{z_\ell^2}{\nu(y_\ell)},\\
    & \le \frac{\sqrt{\nu(y_j)}M}{2} \cdot \left(\frac{1}{\nu_{\min}}\Vert z \Vert^2 \right),
\end{align*}
where the first equality uses $Az = D_\nu^{\frac{1}{2}}(I-P)h$ (by definition), the second equality is obtained by noting that since $z=D_\nu^{\frac{1}{2}}h$, we have $\Vert h\Vert^2=\sum_{\ell=1}^n z_\ell^2/\nu_\ell$, and in the final inequality, we simply define $\nu_{\min}=\min_j\nu(y_j)>0$. Since $\sqrt{\nu(y_j)}\le1$, there exist constants $L,r_0>0$ (independent of $j$) such that
\begin{equation} \label{eq:app:proofs:R_L_bound}
    \Vert R_j(z)\Vert\le L\Vert z\Vert^2,
\end{equation}
whenever $\Vert z\Vert\le r_0$. For example, $L=M/(2\nu_{\min})$ is sufficient after choosing $r_0$ small enough. We highlight that this is the explicit bound represented by the
$O(\Vert z\Vert^2)$ term in Eq. \eqref{eq:apx:comparison:one_step_z}.

However, since $A\sqrt{\nu}=0$, $V(z)$ does not `control' $\Vert z\Vert^2$ directly. As such, we need to first `remove' the component along $\sqrt{\nu}$, which corresponds to an irrelevant additive shift of the potential, before we can bound the remainder in terms of $V(z)$. To do so, we first define the orthogonal projector 
\begin{equation} \label{eq:app:proofs:orthogonal_projector}
    Q \coloneqq I - \sqrt{\nu}\sqrt{\nu}^\top,
\end{equation}
which projects onto the space $\cH_Q \coloneqq \text{span} \{ \sqrt{\nu}\}^\perp$. Note that since $\sum^n_{j=1} \nu(y_j) = 1$, we have $\Vert \sqrt{\nu} \Vert^2 = 1$. Moreover, as $A$ is symmetric and $A \sqrt{\nu}=0$, we can use the definition of $Q$ to show the following:
    \begin{equation*}
        AQ = QA = A, \qquad  V(Qz)=V(z).
    \end{equation*}
Since the potential associated with $Qz^k$ satisfies
\begin{equation*}
    g^\ast+D_\nu^{-\frac{1}{2}}Qz^k=g^k-(\sqrt{\nu}^{\top}z^k)\mathbf1,
\end{equation*}
it is evident that the potential differs from $g^k$ only by an additive constant. By the invariance noted after Eq. \eqref{eq:apx:local_linearization:update}, it induces the same coupling and the same $r_{g^k}(y_j)$. Coupled with the fact that $AQz^k=Az^k$, we observe that both terms in the definition of $R_j$ are unchanged i.e.,
\begin{equation}  \label{eq:app:proofs:R_equivalence}
    R_j(Qz^k)=R_j(z^k),
\end{equation}
for every $j$. Combining Eqs. \eqref{eq:app:proofs:R_L_bound} and \eqref{eq:app:proofs:R_equivalence}, we see that if $\Vert Qz^k\Vert\le r_0$, then 
\begin{align} 
    \Vert R_j(z^k)\Vert&=\Vert R_j(Qz^k)\Vert, \nonumber\\
    &\le L\Vert Qz^k\Vert^2,\nonumber\\
    &= L\left(\frac{1}{\delta_A} \cdot \delta_A  \Vert Qz^k\Vert^2\right),\nonumber\\
    & = \frac{L}{\delta_A}\left( \delta_A  \sum^{n-1}_{\ell=1} c_\ell^2\right),\nonumber\\
    &\le \frac{L}{\delta_A}\left( \sum^{n-1}_{\ell=1} a_\ell c_\ell^2\right),\nonumber\\
    & = \frac{L}{\delta_A} V^k, \label{eq:app:proofs:true_R_bound}
\end{align}
where we use Eq. \ref{eq:apx:comparison:intermediate_2} from the second equality onward to rewrite $\Vert Qz^k\Vert^2$.

Having bounded $\Vert R_{j_k}(z^k)\Vert$ in terms of $V^k$, we next quantify its effect on the quadratic error. More specifically, we compare $V(z^{k+1})$ with the value obtained from the linearized update at the same current iterate. For the current actual state $z^k$, we define one linearized update from that same state as 
\begin{equation*}
     z_{\mathrm{lin}}^{k+1}\coloneqq(I-e_{j_k}e_{j_k}^\top A)z^k.
\end{equation*}
Since the calculations in Eq. \eqref{eq:apx:comparison:one_step_v} applies to any $z$, we get
\begin{equation*}
    V(z_{\mathrm{lin}}^{k+1})=V(z^k)-(1+S(y_{j_k},y_{j_k}))((Az^k)(y_{j_k}))^2\le V(z^k).
\end{equation*}
Moreover, because $A,S\succeq0$ and $A=I-S$, we have $0\preceq A\preceq I$. Thus, expanding the actual updates gives
\begin{align}
    V(z^{k+1})-V(z_{\mathrm{lin}}^{k+1})&=2(z_{\mathrm{lin}}^{k+1})^\top AR_{j_k}(z^k)+R_{j_k}(z^k)^\top AR_{j_k}(z^k), \nonumber\\
    \vert V(z^{k+1})-V(z_{\mathrm{lin}}^{k+1}) \vert& \le 2\sqrt{V(z_{\mathrm{lin}}^{k+1})}\Vert R_{j_k}(z^k)\Vert +\Vert R_{j_k}(z^k)\Vert^2, \nonumber\\
    & \le 2\frac{L}{\delta_A} V(z^k)^{\frac{3}{2}} + \left(\frac{L}{\delta_A} \right)^2 V(z^k)^2, \nonumber\\
    & \le CV(z^k)^\frac{3}{2}, \label{eq:app:proofs:nonlinear_bound}
\end{align}
where 
\begin{equation*}
    C\coloneqq 2\frac{L}{\delta_A} + \left( \frac{L}{\delta_A}\right)^2,
\end{equation*}
provided that $V(z^k) \le 1$ and $\Vert Q z^k \Vert \le r_0$.

Next, we show that near the optimum, any additional decrease from the positive diagonal term is enough to absorb the nonlinear error. Setting
\begin{equation*}
    s_0 \coloneqq \underset{j}{\min} S(y_j, y_j) > 0,
\end{equation*}
we see that by Eq. \eqref{eq:main:local_P_definition} and the full support assumption, $S(y_j, y_j) >0$. Let $\mathcal F_k$ denote the history before sampling $j_k$. Taking the conditional expectation (condition on $\mathcal F_k$) for fixed $z^k$ and uniformly distributed $j_k$ gives
\begin{align*}
    \bE[V(z_{\mathrm{lin}}^{k+1})\mid\mathcal F_k]&=V^k-\frac1n\sum_j(1+S(y_j,y_j))((Az^k)(y_j))^2, \\
    & \le V^k-\frac{1+s_0}{n}\Vert Az^k\Vert^2,\\
    & \le \left(1-\frac{(1+s_0)\delta_A}{n}\right)V^k,
\end{align*}
where the last inequality is obtained by using $\Vert Az^k\Vert^2\ge\delta_AV^k$ which is established above from the eigenbasis expansion of $A$. Combining this estimate with Eq. \eqref{eq:app:proofs:nonlinear_bound}, we get
\begin{equation*}
    \bE[V^{k+1} \vert \mathcal{F}_k]\le \left(1- \frac{(1+s_0)\delta_A}{n} \right)V^k + C(V^k)^\frac{3}{2},
\end{equation*}
where we see that whenever 
\begin{equation*}
    C \sqrt{V^k} \le \frac{s_0 \delta_A}{n},
\end{equation*}
then
\begin{equation} \label{eq:app:proofs:local_one_step_descent}
    \bE[V^{k+1} \vert \mathcal{F}_k] \le \left(1 - \frac{\delta_A}{n} \right)V^k.
\end{equation}

Finally, all that remains is to ensure that all iterates remain sufficiently close, by verifying that the preceding local estimates hold at every iteration. Using the transforms defined in Eq. \eqref{eq:prelim:c-transform}, let $\cT(g)\coloneqq g[f[g]]$ denote the full Sinkhorn map. By Eqs. \eqref{eq:apx:sum} and \eqref{eq:apx:SSS_update}, we get 
\begin{equation*}
    \mathcal T(g)(y_j)=g(y_j)-r_g(y_j)=-\log\left(\sum_i\frac{\mu(x_i)K(x_i, y_j)}{S_g(x_i)}\right),
\end{equation*}
which shows that $\cT$ is monotone coordinate-wise i.e., increasing $g$ increases each $S_g(x_i)$ and hence, also increases each $\cT(g)$. Furthermore, because
\begin{equation*}
    \cT(g+c\mathbf1)=\cT(g)+c\mathbf1,\qquad \cT(g^\ast)=g^\ast.
\end{equation*}
then,
\begin{equation*}
    g^\ast-r\mathbf1\le g\le g^\ast+r\mathbf1 \quad\Longrightarrow\quad g^\ast-r\mathbf1\le \cT(g)\le g^\ast+r\mathbf1.
\end{equation*}
Since an actual SSS update replaces only $g^k(y_{j_k})$ by $\cT(g^k)(y_{j_k})$, the same inequalities hold after every coordinate update. Our Theorem's initialization condition also allows us to choose $g^\ast$ such that $\Vert g^1-g^\ast\Vert_\infty\le r$ (changing this representative does not change $A$ or $V$ due to additive invariance). Therefore, it follows that
\begin{equation*}
    \Vert g^k-g^\ast\Vert_\infty\le r,
\end{equation*}
for every $k$, regardless of the sampled coordinates. Since $\sum_j\nu(y_j)=1$, we see that
\begin{align*}
\Vert Qz^k\Vert&\le\Vert z^k\Vert,\\
V^k & \le\Vert z ^k \Vert^2,\\
& = \sum_j \nu(y_j)(g^k(y_j) - g^*(y_j))^2,\\
& \le r^2,
\end{align*}
where if we choose $r>0$ such that
\begin{equation*}
    r\le\min\{r_0,1\},
    \qquad
    Cr\le\frac{s_0\delta_A}{n},
\end{equation*}
 then all local estimates (including the absorption) hold at every iteration. Hence, we can apply a similar argument as we did in the derivation of Eq. \eqref{eq:app:proofs:linear_linearized_SSS}, to get an identical bound for nonlinear SSS iterates as the linearized updates:
 \begin{equation*}
     \bE[V^{k+1}\mid z^1]\le\left(1-\frac{\delta_A}{n}\right)^kV^1.
 \end{equation*}
\end{proof}

\begin{remark}
We can also quantify how the nonlinear correction compares with the actual expected decrease. Conditioning on $\mathcal F_k$, Eq.
\eqref{eq:app:proofs:nonlinear_bound} gives
\begin{equation*}
    \bE\left[\vert V^{k+1}-V(z_{\mathrm{lin}}^{k+1})\vert\mid\mathcal F_k\right]
    \le C(V^k)^{3/2},
\end{equation*}
while Eq. \eqref{eq:app:proofs:local_one_step_descent} gives
\begin{equation*}
    V^k-\bE[V^{k+1}\mid\mathcal F_k]
    \ge\frac{\delta_A}{n}V^k.
\end{equation*}
Together, we see that for $V^k>0$, we have
\begin{equation*}
    \frac{\bE\left[\vert V^{k+1}-V(z_{\mathrm{lin}}^{k+1})\vert\mid\mathcal F_k\right]}
    {V^k-\bE[V^{k+1}\mid\mathcal F_k]}
    \le\frac{C(V^k)^{3/2}}{(\delta_A/n)V^k}
    =\frac{Cn}{\delta_A}\sqrt{V^k}
    \longrightarrow0
\end{equation*}
as $V^k\to0$ through positive values. Hence, we can conclude that near the optimum, the nonlinear correction becomes negligible relative to the actual expected decrease.
\end{remark}

\subsubsection{Proof of Proposition \ref{prop:main:local_rate_comparison}} \label{subsec:apx:local_rate_comparison}
\begin{proof}
    Recall the definition of the orthogonal projection and its relevant properties as defined in Eq. \eqref{eq:app:proofs:orthogonal_projector}. As stated in the main text, at every iteration, we choose $z^k$ satisfying $z^k \in \cH_Q$, or equivalently, $Qz^k = z^k$. Since the addition of any multiple of $\sqrt{\nu}$ does not alter the underlying equivalence class, we may project the result of each coordinate update back onto $\cH_Q$, resulting in 
    \begin{equation*}z^{k+1}  = Q(I - e_{j_k} e_{j_k}^\top A)z^k.
    \end{equation*}

    Next, we derive the expected contraction of a single coordinate update as follows:
    \begin{align}
        \Vert Q(I - e_j e^\top_jA)z \Vert^2 & = (z - e_j e _j^\top Az)^\top Q (z-e_j e_j^\top Az), \nonumber\\
        & = \Vert z\Vert^2 - 2z^\top e_j e_j^\top Az + (Az)^\top e_je_j^\top Q e_je_j^\top (Az), \nonumber\\
        & = \Vert z\Vert^2 - 2z^\top e_j e_j^\top Az + (Az)^\top e_j(1 - (e^\top_j \sqrt{\nu})^2)e_j^\top (Az), \nonumber\\
        & = \Vert z\Vert^2 - 2z^\top e_j e_j^\top Az + (Az)^\top (1- \nu(y_j))e_je_j^\top (Az), \nonumber\\
        \bE_j \left [ \Vert Q(I - e_j e^\top_jA)z \Vert^2 \right] & = \Vert z \Vert ^2 - \frac{2}{n}z^\top A z +(Az)^\top\left( \frac{1}{n} \sum^n_{j=1} (1 - \nu(y_j))e_j e_j^\top\right) (Az),\nonumber\\
        & = \Vert z \Vert^2 - \frac{2}{n}z^\top A z + \frac{1}{n}(Az)^\top (I- D_\nu)(Az),\nonumber\\
        & = \Vert z \Vert^2 - \frac{1}{n}z^\top (2A -A^2 +AD_\nu A)z. \label{eq:apx:one_coordinate_contraction}
    \end{align}

    Since $D_\nu \succeq \nu_{\min} I$, where $\nu_{\min} = \min_j \nu(y_j) > 0$, and $A$ is symmetric, we get
    \begin{align}
        AD_\nu A &\succeq \nu_{\min} A^2, \nonumber\\
        2A - A^2 + AD_\nu A &\succeq2A - (1- \nu_{\min})A^2.\label{eq:apx:RHS_to_be_bounded}
    \end{align}

    Next, we have to bound the RHS of Eq. \eqref{eq:apx:RHS_to_be_bounded} spectrally. By definition, $\lambda \in (0,1)$ is the largest eigenvalue of $S$, excluding the trivial eigenvalue 1. Note that this eigenvalue corresponds to Sinkhorn's local spectral contraction factor \citep{knight2008sinkhorn,qu2026sinkhorn}. Since $S \succeq 0$, then all nontrivial eigenvalues of $S$ lie in $[0, \lambda]$. Thus, the eigenvalues of $A=I-S$ lie in $[1-\lambda, 1]$. If we define 
    \begin{equation*} 
        \phi(\theta) \coloneqq 2\theta - (1-\nu_{\min}) \theta^2,
    \end{equation*}
    we see that for $\theta \in [0,1]$,
    \begin{equation*}
        \phi'(\theta) = 2-2(1 - \nu_{\min}) \theta \geq 2 \nu_{\min} > 0,
    \end{equation*}
    meaning that $\phi$ is increasing on $[0,1]$. Therefore, from Eq. \eqref{eq:apx:RHS_to_be_bounded}, we have on $\cH_Q$ that
    \begin{align}
        2A - (1- \nu_{\min}) A^2 &\succeq \phi(1 - \lambda)I, \nonumber \\
        & = [2(1-\lambda) - (1-\nu_{\min})(1- \lambda)^2]I, \nonumber\\
        & = [1- \lambda^2 + \nu_{\min}(1- \lambda)^2]I. \label{eq:apx:phi_bound}
    \end{align}

    Combining Eq. \eqref{eq:apx:phi_bound} with Eq. \ref{eq:apx:one_coordinate_contraction}, we obtain
    \begin{align*}
        \bE_j \left[ \Vert Q(I- e_j e_j^\top A)z \Vert^2 \right]  &\le \left[ 1 - \frac{1}{n}(1- \lambda^2 + \nu_{\min} (1- \lambda)^2)\right] \Vert z \Vert^2, \\
        & = c_{\nu, \lambda}^2 \Vert z \Vert^2,
    \end{align*}
    where we define (for brevity)
    \begin{equation*}
        c_{\nu, \lambda} \coloneqq \left[1 - \frac{1}{n}(1- \lambda^2 + \nu_{\min}(1-\lambda)^2)\right]^\frac{1}{2}.
    \end{equation*}
    Consequently, 
    \begin{align*}
        \bE_j[\Vert Q(I- e_j e_j^\top A)z\Vert] &\le \left( \bE_j \left[\Vert Q(I- e_j e_j^\top A)z \Vert^2 \right]\right)^\frac{1}{2},\\
        &\le c_{\nu, \lambda} \Vert z^k \Vert,\\
        \bE[\Vert z^{k+1} \Vert \vert z^k] & \le c_{\nu, \lambda} \Vert z^k \Vert.
    \end{align*}
    Stringing together $n$ i.i.d. iterations, we obtain 
    \begin{align*}
        \bE[\Vert z ^{n+1} \Vert \vert z^1] &= \bE[ \bE[\Vert z ^{n+1} \Vert \vert z^n] \vert z^1],\\
        & \le c_{\nu, \lambda} \bE[\Vert z ^n \Vert \vert z^1], \\
        & \qquad \quad \vdots \\
        & \le c^n_{\nu, \lambda} \Vert z ^1 \Vert,
    \end{align*}
    and thus, we can conclude that 
    \begin{equation*}
        \bE[ \Vert z ^{n+1} \Vert \vert z ^1] \le \left[1 - \frac{1}{n} \left(1 - \lambda^2 + \nu_{\min} (1- \lambda)^2 \right)\right]^\frac{n}{2} \Vert z^1 \Vert.
    \end{equation*}

\begin{remark}
For the special case where the target marginal is uniform i.e. $\nu(y_j) = 1/n, j \in [n]$, we have $\nu_{\min} = 1/n$, and 
    \begin{equation*}
        \bE[ \Vert z ^{n+1} \Vert \vert z ^1] \le \left[1 - \frac{1}{n}\left(1 - \lambda^2 + \frac{1}{n} (1- \lambda)^2 \right)\right]^\frac{n}{2} \Vert z^1 \Vert.
    \end{equation*}
\end{remark}

Now, all that remains is to compare the resulting epoch contraction factor with the local contraction factor $\lambda$ of Sinkhorn in the slow-convergence regime. Considering the coefficient of $I$ in the RHS of Eq. \eqref{eq:apx:phi_bound}, we have
\begin{align*}
    1 - \lambda^2 + \nu_{\min} (1-\lambda)^2 & = 1-(1-\varepsilon)^2 + \nu_{\min} \varepsilon^2, \\
    & = 2 \varepsilon - (1- \nu_{\min})\varepsilon^2 , \\
    c^n_{\nu, \lambda} & = \left[1 - \frac{1}{n}(2 \varepsilon - (1- \nu_{\min}) \varepsilon^2) \right]^\frac{n}{2}, \\
    \log (c^n_{\nu, \lambda})& = \frac{n}{2} \log \left[1 + \left(- \frac{2}{n}\varepsilon + \frac{1-\nu_{\min}}{n}\varepsilon^2 \right) \right], \\
    & = - \varepsilon + O(\varepsilon^2), \\
    c^n_{\nu, \lambda} & = 1 - \varepsilon + O(\varepsilon^2), \\
    & = \lambda + O((1- \lambda)^2),
\end{align*}
where in the derivation above, we use $\varepsilon \coloneqq 1- \lambda$ for brevity. Hence, the epoch contraction bound equals $\lambda+O((1-\lambda)^2)$ as $\lambda\to1$.
\end{proof}


\subsection{Section \ref{subsec:main:SSS_gs} Proofs}
\subsubsection{Proof of Lemma \ref{lemma:main:local_jacobi_gs_comparison}}

\begin{proof}
For this section, we consider updates within a single epoch. Note that we also simply consider the update ordering of $(1, 2, \dots, n)$ for notational convenience i.e. the $j$-th coordinate is updated at iteration $j$, within the current epoch. Thus, at $z^j$, coordinates $1, \dots, j-1$ have already been updated, while coordinates $j, \dots, n$ have not yet been updated. Only after the $j$-th update (iterate $z^{j+1}$), have coordinates $1, \dots, j$ been updated. Note that here, $z^j$ denotes the current state of the linearized SSS sweep, and $z_{\mathrm{GS}}^{j+1}(y_j)$ denotes the exact GS candidate evaluated from the same state.

Since the linearized fixed points satisfy $z= (I-A)z$, or equivalently, $Az=0$, for a local linear system, the expression for the generalized Jacobi update can be obtained by expanding the following
\begin{align*}
    (Az)(y_j) &= 0,\\
    A(y_j, y_j) z(y_j) + \sum_{\ell \neq j} A(y_j, y_\ell) z_\ell & = 0,\\
    A(y_j, y_j)z(y_j) & = -\sum_{\ell \ne j}A(y_j, y_\ell) z(y_\ell),\\
    z(y_j) & = -\frac{1}{A(y_j, y_j)} \sum_{\ell \ne j} A(y_j, y_\ell)z(y_\ell).
\end{align*}
A similar expression for GS can be obtained by simply splitting the terms inside the summation into the parts that have already been updated, and those that have yet to be updated. 

Next, we rewrite Eq. \eqref{eq:apx:local_linearization:update} by introducing $z^j$ as 
\begin{align}
    z^{j+1} &= z^j - e_j e_j^\top Az^j + O ( \Vert z^j \Vert^2). \label{eq:apx:gauss_jacobi:one_step_operator}
\end{align}
Hence, Eq. \eqref{eq:apx:gauss_jacobi:one_step_operator} (for coordinate $j$) can be written more explicitly as 
\begin{align}
    z_{\text{SSS}}^{j+1}(y_j) &= z^1(y_j) - \left(A(y_j, y_j) z^1 (y_j) + \sum_{\ell< j} A(y_\ell, y_j)z^{j}(y_\ell) +\sum_{\ell > j} A(y_j, y_\ell) z^1(y_\ell)\right), \nonumber\\
    & = \left( 1 - A(y_j , y_j) \right) z^1(y_j) - \sum_{\ell< j} A(y_\ell, y_j)z^{j} (y_\ell)- \sum_{\ell > j} A(y_j, y_\ell) z^1(y_\ell), \nonumber\\
    & = \left( 1 - A(y_j , y_j) \right) z^1(y_j) + A(y_j, y_j) z^{j+1}_\text{GS}(y_j).
    \label{eq:apx:gauss_jacobi:sss_intermediate_form}
\end{align}

On the other hand, Sinkhorn can be written as 
\begin{align}
    z_\text{Sk}^{j+1} (y_j)&= \left( 1 - A(y_j , y_j) \right) z^1(y_j) - \sum_{\ell< j} A(y_\ell, y_j)z^1(y_\ell) - \sum_{\ell > j} A(y_j, y_\ell) z^1(y_\ell), \nonumber\\
    & = \left( 1 - A(y_j , y_j) \right) z^1(y_j) + A(y_j, y_j) z^{j+1}_\text{J}(y_j)\label{eq:apx:gauss_jacobi:sinkhorn_intermediate_form},
\end{align}
where the only structural difference between the two update schemes is that at $j$, SSS uses $\sum_\ell A(y_\ell, y_j)z^{j}(y_\ell)$ as opposed to $\sum_\ell A(y_\ell, y_j)z^1(y_\ell)$ in Sinkhorn, for $\ell < j$. Moreover, since $0 < A(y_j, y_j) <1$, it is evident from Eq. \eqref{eq:apx:gauss_jacobi:sss_intermediate_form} and \eqref{eq:apx:gauss_jacobi:sinkhorn_intermediate_form} that both SSS and Sinkhorn can be interpreted (locally) as under-relaxed GS and Jacobi iterations respectively, with relaxation parameter $A(y_j, y_j)$ \citep{bradie2006friendly}.
\end{proof}

\begin{remark}
Even though we do not present these results in the main text, we can obtain a more explicit characterization of the differences between GS and Jacobi by considering the matrix expressions directly. Write $A=D+L+U$, where $D$ is $\text{diag}(A)$, $L$ is strictly lower triangular and $U = L^\top$. We also define $E \coloneqq I -D = \text{diag}(S(y_1, y_1), \dots, S(y_n, y_n))$, where we highlight that if $S(y_j, y_j)= 0, \forall j \in [n]$, then the under-relaxation parameter is 1 and we recover the exact Jacobi/ GS updates. 

Let $z^+$ denote the error after an entire epoch of updates. Then, for SSS, we have
    \begin{align*}
        z^+(y_j) & = z(y_j) - \left[Lz^+ + Dz + Uz \right](y_j), \quad \forall j \in[n],\\
        z^+ & = z - (Lz^+ + Dz +Uz),\\
        (I+L)z^+ & = (I-D-U)z,\\
        z^+ & = (I+L)^{-1} (I-D-U)z,\\
        z^+ & = T_Gz,
    \end{align*}
    where the last line is obtained by writing the local one-epoch operator for cyclic SSS as $T_G =(I+L)^{-1}(I-D-U) $. On the other hand, the Sinkhorn update can be simply written as $S = I-A = I - D - L - U$. Using the explicit forms of $T_G$ and $S$, we can obtain the difference between the two quantities as follows
    \begin{align}
        T_G - S &= (I+L)^{-1}(E - U) - S, \nonumber\\
        (I+L)(T_G - S) & = E - U - (I+L) (E - L - U), \nonumber\\
        & = L - LE + L^2 + LU, \nonumber\\
        & = L(I - E + L + U), \nonumber\\
        T_G - S & = (I+L)^{-1} LA, \nonumber\\
        T_G & = S + (I+L)^{-1}L A. \label{eq:apx:gauss_jacobi:T_S_comparison}
    \end{align}
    We see from Eq. \eqref{eq:apx:gauss_jacobi:T_S_comparison} that Sinkhorn applies $S$ simultaneously, whereas the sequential sweep of SSS adds the correction $(I+L)^{-1}LAz$ by using the newly updated coordinates.
\end{remark}

\subsubsection{Proof of Lemma \ref{lemma:main:fraction_exact_GS}}
\begin{proof}
Let $\Delta V_{\mathrm{SSS}}^j$ and $\Delta V_{\mathrm{GS}}^j$ denote the energy decreases from an SSS update and an exact GS update of coordinate $j$, respectively, both evaluated from the same current state $z^j$. We first recall from Eq. \eqref{eq:apx:comparison:one_step_v} that 
    \begin{align}
        V^{j+1} &= V^j - (2 - A(y_j, y_j))((Az^j)(y_j))^2, \nonumber\\
        \Delta V_\text{SSS}^j&= (1+ P(y_j, y_j))((Az^j)(y_j))^2. \label{eq:apx:comparison:delta_V_SSS}
    \end{align} 

    Meanwhile, for exact GS, we have
    \begin{align}
        V_\text{GS}^{j+1} &= V^j - \frac{1}{A(y_j, y_j)}((Az^j)(y_j))^2, \nonumber\\
        \Delta V_\text{GS}^j & =  \frac{1}{A(y_j, y_j)}((Az^j)(y_j))^2.\label{eq:apx:comparison:delta_V_GS}
    \end{align}
    The progress gap can then be obtained as follows:
    \begin{align*}
        \Delta V_\text{GS}^j  - \Delta V_\text{SSS}^j &= \frac{P(y_j, y_j)^2}{1-P(y_j, y_j)}((Az^j)(y_j))^2,\\
        \frac{\Delta V_\text{GS}^j  - \Delta V_\text{SSS}^j}{\Delta V_\text{GS}^j} & = P(y_j, y_j)^2,
    \end{align*}
     where we see that error progress differs only by exactly $P(y_j, y_j)^2$. Now, we quantify the sample size $n$ needed to achieve $1- \varepsilon$ progress of exact GS. From Eq. \eqref{eq:main:local_P_definition}, we have
     \begin{align}
         P(y_j, y_j) &= \sum_i \frac{\pi^*(x_i,y_j)^2}{\mu(x_i)\nu(y_j)}, \nonumber\\
         & = \nu(y_j)\sum_i \frac{\pi^*(x_i \vert y_j)^2}{\mu(x_i)}, \label{eq:apx:interesting_equation}\\
         & \leq \frac{\nu(y_j)}{\mu_{\min}} \sum_i (\pi^*(x_i \vert y_j))^2,\nonumber\\
         \underset{j}{\max}~P(y_j, y_j) & \le \frac{\nu_{\max}}{\mu_{\min}}.\nonumber
     \end{align}
     Now, suppose that $\nu_{\max} \le C_\nu/n$ and $\mu_{\min} \ge c_\mu/m >0$ for $C_\nu, c_\mu > 0$. From Eq. \eqref{eq:apx:comparison:delta_V_GS} and \eqref{eq:apx:comparison:delta_V_SSS}, we have 
    \begin{align}
        \frac{\Delta V_\text{SSS}^j}{\Delta V_\text{GS}^j} &= 1-P(y_j, y_j)^2\ge 1-\left( \frac{C_\nu}{c_\mu} \frac{m}{n}\right)^2, \label{eq:app:raw_form_ratio}
    \end{align}
    where we see that to get at least $1- \varepsilon$ of GS progress, it suffices that $n\geq C_\nu m/(c_\mu \sqrt{\varepsilon})$. For uniform marginals i.e. $C_\nu = c_\mu = 1$, we get $n \geq m/\sqrt{\varepsilon}$.

    \begin{remark}
        Although not essential to the proof, we highlight that Eq. \eqref{eq:apx:interesting_equation} can equivalently be written as follows:
        \begin{align*}
            P(y_j, y_j) & = \nu(y_j) \sum_i \frac{\pi^*(x_i \vert y_j)^2}{\mu(x_i)}, \\
            & = \nu(y_j) (\chi^2 (\pi^*(\cdot \vert y_j) \Vert \mu) + 1),
        \end{align*}
        since we know that for a probability distribution $q \in \cP(\cX)$, assuming that $\mu(x)>0$ wherever $q(x) > 0$, we have
        \begin{equation*}
         \chi^2(q \Vert \mu) \coloneqq \sum_i \frac{(q(x_i) - \mu(x_i))^2}{\mu(x_i)} = \sum_i \frac{q^2(x_i)}{\mu(x_i)} -2 \sum_i q(x_i) + \sum_i \mu(x_i) = \sum_i \frac{q^2(x_i)}{\mu(x_i)} - 1,
     \end{equation*}
     and then taking $q(x) = \pi^*(x \vert y_j)$.
    \end{remark}
\end{proof}

\subsubsection{Prelims for Proof of Proposition \ref{lemma:main:sufficient_condition_for_GS}}

 Before we present the proof of Prop. \ref{lemma:main:sufficient_condition_for_GS}, we first formalize the exact GS/Jacobi comparison, by considering a splitting
$A=M-N$. The corresponding stationary iteration for $Az=0$ is
\begin{equation*}
    z^{k+1}=T_M z^k,
    \qquad
    T_M\coloneqq M^{-1}N=I-M^{-1}A,
\end{equation*}
where $T_M$ denotes the iteration matrix. Since $A\sqrt{\nu}=0$, the invariant direction $\sqrt{\nu}$ is preserved
by any such stationary iteration:
\begin{equation}
    T_M\sqrt{\nu}=(I-M^{-1}A)\sqrt{\nu}=\sqrt{\nu}, \label{eq:apx:stationarity_M}
\end{equation}
where $\sqrt{\nu}$ is the right eigenvector of $T_M$ corresponding to the eigenvalue of 1. For specific splittings concerning GS/ Jacobi, we use the following:
\begin{enumerate}
    \item GS: $A=(D+L)-(-U)$, where $M_G=D+L$ and $N_G=-U$, resulting in the iteration matrix
    \begin{equation}
        G \coloneqq T_{M_G} = M_G^{-1}N_G = -(D+L)^{-1}U = I - (D+L)^{-1}A. \label{eq:apx:compare:gauss_siedel_equation}
    \end{equation}
    \item Jacobi: $A = D-[-(L+U)]$, where $M_J = D$ and $N_J = -(L+U)$, resulting in the iteration matrix
     \begin{equation}
        J \coloneqq  T_{M_J}= M_J^{-1} N_J = -D^{-1}(L+U) = I - D^{-1}A. \label{eq:apx:compare:jacobi_equation}
    \end{equation}
\end{enumerate}

In order to investigate the `meaningful' portion that converges, we need to get an operator to extract the non-decaying component (which is associated with the eigenvalue 1) using the following result.

\begin{lemma}[Identifying the relevant subspace] The spectral projectors onto the invariant eigenspace $\text{span}\{\sqrt{\nu} \}$ are
\begin{equation}
    \cP_J = \frac{\sqrt{\nu} \sqrt{\nu}^\top D}{\sqrt{\nu}^\top D \sqrt{\nu}}, \qquad \text{and} \qquad \cP_G =  \frac{\sqrt{\nu} \sqrt{\nu}^\top (D+L)}{\sqrt{\nu}^\top (D+L)\sqrt{\nu}}, \label{eq:apx:comparison:Pj_and_Pg}
\end{equation}
for Jacobi and GS respectively. Consequently, the relevant subspace containing the shrinking component of the iteration for Jacobi and GS are \begin{equation}
    \cH_J = \{p : \sqrt{\nu} ^\top D p = 0\}, \qquad \text{and} \qquad \cH_G = \{ p : \sqrt{\nu}^\top (D+L) p = 0 \},\label{eq:apx:comparison:Hj_and_Hg}
\end{equation}
respectively.
\end{lemma}
\begin{proof}
 The idea of identifying the relevant subspace is inspired by \citep{marek2000comparison}. However, since their method requires that the two iteration matrices must have identical projections for comparison (which does not hold for our setting as will be shown later), their results do not directly apply. Hence, we still have to consider the Jacobi and GS iteration matrices separately, before we can identify a suitable means to compare them. 
 
 First, we determine the corresponding left eigenvector for $T_M$. Recall that since 1 is the eigenvalue of $T_M$ corresponding to the eigenvector $\sqrt{\nu}$, there exists a nonzero row vector $w^\top_M$ such that 
    \begin{align}
        w^\top_MT_M & = w^\top_M, \label{eq:apx:left_eigenvector_rs}\\
        w^\top_M(I - M^{-1}A)  & = w^\top_M,\nonumber\\
        w^\top_M M^{-1}A & = 0,\nonumber\\
        w^\top_M M^{-1} & = c \sqrt{\nu}^\top, \nonumber\\
        w^\top_M & = c\sqrt{\nu}^\top M,\nonumber
    \end{align}
    where the fourth equality is obtained by noting that $w^\top_M M ^{-1}$ belongs to the left nullspace of $A$, which is $\text{span}\{\sqrt{\nu}^\top \}$ for some $c \in \bR$. We now normalize the left eigenvector so that $w^\top_M \sqrt{\nu}=1$. Indeed, this normalization is well-defined since $\sqrt{\nu}^\top M \sqrt{\nu}>0$ for both Jacobi and GS. For Jacobi, $\sqrt{\nu}^\top D \sqrt{\nu} > 0$, whereas for GS, using $A = D+L + L^\top$ and $A\sqrt{\nu}=0$, we have 
    \begin{align*}
        \sqrt{\nu}^\top A \sqrt{\nu} &= 0, \\
        \sqrt{\nu}^\top D \sqrt{\nu} + 2 \sqrt{\nu}^\top L \sqrt{\nu} & = 0,\\
        (\sqrt{\nu}^\top D \sqrt{\nu} +  \sqrt{\nu}^\top L \sqrt{\nu}) +  \sqrt{\nu}^\top L \sqrt{\nu}& = 0,\\
        \sqrt{\nu}^\top(D+L) \sqrt{\nu} & > 0,
    \end{align*}
where the inequality is obtained by noting that from the second equality, we see that $\sqrt{\nu}^\top L \sqrt{\nu} = -\frac{1}{2} \sqrt{\nu}^\top D\sqrt{\nu}<0$. Consequently, $1 = w^\top_M \sqrt{\nu} = c \sqrt{\nu}^\top M \sqrt{\nu}$, and thus, 
\begin{equation}
    c = \frac{1}{\sqrt{\nu}^\top M \sqrt{\nu}}, \qquad w^\top_M = \frac{\sqrt{\nu}^\top M}{\sqrt{\nu}^\top M \sqrt{\nu}}.
\end{equation}
We can now define the projector as 
\begin{equation} \label{eq:apx:P_definition}
    \cP_M \coloneqq \sqrt{\nu}w^\top_M = \frac{\sqrt{\nu}\sqrt{\nu}^\top M}{\sqrt{\nu}^\top M \sqrt{\nu}}.
\end{equation}
Here, we write down several properties of $\cP_M$ which will be useful in our subsequent analysis. Since $w^\top_M \sqrt{\nu} = 1$, we have
    \begin{equation}
    \cP^2_M = \sqrt{\nu} w^\top_M \sqrt{\nu} w^\top_M = \sqrt{\nu} w^\top_M = \cP_M. \label{eq:apx:idempotent_P}
\end{equation}
Moreover, since 
\begin{equation*}
    T_M\cP_M = T_M\sqrt{\nu}w_M^\top = \sqrt{\nu} w^\top_M = \cP_M, \qquad \text{and} \qquad \cP_MT_M = \sqrt{\nu} w^\top_M T_M = \cP_M,
\end{equation*}
where we use Eq. \eqref{eq:apx:stationarity_M}, this is simply equivalent to
\begin{equation}
    \cP_MT_M = T_M \cP_M = \cP_M. \label{eq:apx:cPcT_cTcP_cP}
\end{equation}
Also, we highlight that by the normalization $w_M^\top\sqrt{\nu}=1$, we get that
\begin{equation*}
\cP_M\sqrt{\nu}=\sqrt{\nu}(w_M^\top\sqrt{\nu})= \sqrt{\nu}.
\end{equation*}
Intuitively, this tells us that the projection on $\text{span}\{ \sqrt{\nu} \}$ leaves $\sqrt{\nu}$ unchanged. Furthermore, for any $p\in\bR^n$,
\begin{equation*}
    \cP_Mp=\sqrt{\nu}(w_M^\top p) \in \text{span}\{\sqrt{\nu}\},
\end{equation*}
so $\cR(\cP_M)\subseteq\operatorname{span}\{\sqrt{\nu}\}$.
Since $\cP_M\sqrt{\nu}=\sqrt{\nu}$, the reverse inclusion also
holds. Therefore, we can conclude that $\cR(\cP_M)=\text{span}\{\sqrt{\nu}\}$. 

Next, we identify the complementary invariant subspace. For any $p \in \bR^n$, the projector $\cP_M$ results in the following decomposition:
\begin{equation*}
    p = \cP_M p + (I - \cP_M)p,
\end{equation*}
where the first term lies in the non-decaying eigenspace $\text{span} \{\sqrt{\nu} \}$, and the latter contains the shrinking (relevant) component of the iteration. Since 
\begin{equation*}
    w^\top_M(I - \cP_M) = w^\top_M - (w^\top_M \sqrt{\nu}) w^\top_M = 0,
\end{equation*}
we have $\cR(I-\cP_M) \subseteq \text{ker}(w^\top_M)$. Conversely, for $p \in \text{ker}(w^\top_M)$, $w^\top_M p = 0$, and we get
\begin{equation*}
    (I- \cP_M)p  = p - (\sqrt{\nu} w^\top_M) p = p \in \cR(I - \cP_M).
\end{equation*}
As such, we can define the relevant subspace as 
\begin{equation} \label{eq:apx:general_transient_subspace}
    \cH_M \coloneqq \cR(I - \cP_M) = \{p : w^\top_M p = 0 \}.
\end{equation}
Note that the subspace $\cH_M$ is invariant under $T_M$. To see this, consider $p\in\cH_M$, then using Eq. \eqref{eq:apx:left_eigenvector_rs}, we have
\begin{equation*}
    w_M^\top(T_Mp)=w_M^\top p=0,
\end{equation*}
meaning that $T_M(\cH_M)\subseteq\cH_M$. Now, it remains to verify that $\cP_M$ is precisely the spectral projector associated with eigenvalue 1. From the normalization $w_M^\top \sqrt{\nu}=1$, we have $\bR^n=\text{span}\{\sqrt{\nu}\}\oplus\cH_M$. Suppose $p\in\cH_M$ satisfies $T_Mp=p$. Then
\begin{equation*}
     (I-M^{-1}A)p=p \Longrightarrow Ap = 0.
\end{equation*}
Hence $p\in\ker(A)=\text{span}\{\sqrt{\nu}\}$. However, $p\in\cH_M=\ker(w_M^\top)$ and $w_M^\top \sqrt{\nu}=1$, so necessarily
$p=0$. Therefore, 1 is not an eigenvalue of
$T_M\vert_{\cH_M}$. Since both
$\text{span}\{\sqrt{\nu}\}$ and $\cH_M$ are invariant under $T_M$, we can deduce that $\cP_M $ is the spectral projector onto the eigenspace $\text{span}\{\sqrt{\nu}\}$ associated with eigenvalue 1.

Finally, substituting Eq. \eqref{eq:apx:compare:gauss_siedel_equation} and \eqref{eq:apx:compare:jacobi_equation} into Eq. \eqref{eq:apx:P_definition} gives Eq. \eqref{eq:apx:comparison:Pj_and_Pg}. Similarly, substituting the aforementioned equations into Eq. \eqref{eq:apx:general_transient_subspace} yields Eq. \eqref{eq:apx:comparison:Hj_and_Hg}.
\end{proof}

\begin{remark}
    If we use a standard orthogonal projector $Q = I - \sqrt{\nu} \sqrt{\nu}^\top$, where the corresponding subspace is $\cH_Q= (\text{span} \{ \sqrt{\nu} \})^\perp= \{p: \sqrt{\nu}^\top p = 0 \}$ (this is the same orthogonal projector used in Section \ref{subsec:apx:local_rate_comparison}). Although $Q$ does remove the invariant direction, $\cH_Q$ is not necessarily invariant under the generally non-symmetric $T_M$. Indeed, $T_M\sqrt{\nu}=\sqrt{\nu}$ only identifies
    $\sqrt{\nu}$ as a right eigenvector of $T_M$. It does not, in general, imply that $\sqrt{\nu}^{\top}T_M=\sqrt{\nu}^{\top}$ (in fact, $\cH_Q$ and $\cH_M$ coincide only when $w_M = \sqrt{\nu}$). Instead, if $w_M^\top T_M=w_M^\top$ denotes the corresponding left
    eigenvector, then we see that for $p\in \cH_M$,
    \begin{equation*}
        w^\top_M (T_Mp) = w^\top_M p = 0 \Longrightarrow T_M p \in \text{ker} (w^\top_M) = \cH_M \Longrightarrow T_M(\cH_M) \subseteq \cH_M,
    \end{equation*}
    which means that $\cH_M$ is invariant under $T_M$.
\end{remark}

\subsubsection{Proof of Proposition \ref{lemma:main:sufficient_condition_for_GS}}
\begin{proof}
    First, we have to represent the GS iteration on its decaying subspace using reduced coordinates. This would enable us to isolate the relevant convergence factor for comparison. Since $\text{ker}(A) = \text{span}\{ \sqrt{\nu}\}$ and $\cH_G = \cR(I - \cP_G)$ s.t. $\text{dim}(\cH_G) = n-1$, then we can choose $n-1$ linearly independent vectors $b_1, \dots, b_{n-1} \in \cH_G$ that span $\cH_G$ i.e. $B = [b_1 ~b_2 ~ \dots~b_{n-1}] \in \bR^{n \times (n-1)}$. Using the relationship $\cP_G G = \cP_G$ from Eq. \eqref{eq:apx:cPcT_cTcP_cP}, then for $p \in \cH_G$, we have
\begin{equation*}
    \cP_G(Gp) = \cP_G p = 0 \Longrightarrow Gp \in \text{ker}(\cP_G) = \cH_G \Longrightarrow  G(\cH_G) \subseteq \cH_G,
\end{equation*}
which means that each $Gb_j$ can be uniquely expressed as a linear combination of the columns of $B$. Hence, there exists a unique matrix $\widehat{G} \in \bR^{(n-1) \times (n-1)}$ such that
\begin{equation}
    GB = B \widehat{G}. \label{eq:apx:GB=BG}
\end{equation}
Intuitively, $\widehat{G}$ is the coordinate representation of $G \vert_{\cH_G}$ in the basis $B$. Since $\bR^n = \text{span} \{ \sqrt{\nu} \} \oplus \cH_G$, we can define an invertible matrix $R \coloneqq [\sqrt{\nu} ~~B]$. Then, we have 
\begin{align*}
    GR &= [G \sqrt{\nu}~~ GB],\\
    & = [G \sqrt{\nu}~~ B \widehat{G}], \\
    & = R \begin{pmatrix} 1 & 0 \\ 0 & \widehat{G}\end{pmatrix}, \\
    R^{-1}GR& = \begin{pmatrix} 1 & 0 \\ 0 & \widehat{G}\end{pmatrix},
\end{align*}
and thus, we see that $\text{spec}(G) = \{1\} \cup \text{spec} (\widehat{G})$, where the spectral radius of $\widehat{G}$ captures the contracting portion of $G$. In particular, we define the nontrivial convergence factor as
\begin{equation*}
    \varrho(G) \coloneqq \underset{\lambda \in \text{spec} (G) , \lambda \ne 1}{\max} \vert \lambda \vert = \rho(\widehat{G}).
\end{equation*}

Next, we represent the Jacobi iteration on the same transient coordinates for fair comparison with the convergence factor of GS. As $\cH_G$ is defined using the left eigenvector of $G$, we highlight that $J$ does not necessarily leave $\cH_G$ invariant. Thus, it is necessary to project back onto $\cH_G$ using $\tilde{J} \coloneqq (I- \cP_G)J \vert_{\cH_G}$. Similar to Eq. \eqref{eq:apx:GB=BG}, there exists a unique matrix $\hat{J} \in \bR^{(n-1) \times (n-1)}$ such that 
\begin{equation}
    \tilde{J}B = (I- \cP_G) JB = B \hat{J}, \label{eq:apx:comparison:JB=BJ}
\end{equation}
where $\hat{J}$ represents the coordinate representation in $B$ of the Jacobi iteration when the invariant component is removed. We also have to  show that $\hat{J}$ also still preserves the transient spectrum of the original Jacobi iteration. Defining the map
\begin{equation*}
    \cT \coloneqq (I - \cP_G) \vert_{\cH_J} : \cH_J\rightarrow \cH_G,
\end{equation*}
where we emphasize that since $\cH_J, \cH_G$ are $(n-1)$-dimensional complements of $\text{span}\{\sqrt{\nu}\}$, $\cT$ is invertible. Then, for any $p \in \cH_J$, we have
\begin{align}
    \tilde{J}\cT p &= (I-\cP_G) J (I - \cP_G)p, \nonumber\\
    &= (I - \cP_G) J p - (I-\cP_G ) J \cP_Gp, \nonumber\\
    & = (I - \cP_G)Jp, \nonumber\\
    & = \cT(Jp), \nonumber\\
    \tilde{J}\cT &= \cT(J \vert_{\cH_J}),\nonumber\\
    \tilde{J} & = \cT(J \vert _{\cH_J})\cT^{-1}, \label{eq:apx:comparison:J_tilde=cTJ}
\end{align}
where the third equality is obtained by noting that $(I - \cP_G)J \cP_Gp = 0$ as a result of $\cP_Gp \in \text{span} \{ \sqrt{\nu}\}$ and $J \sqrt{\nu} = \sqrt{\nu}$. Therefore, $\tilde{J}$ is similar to the restriction of $J$ to its transient subspace, and since $\hat{J}$ is simply the matrix representation of $\tilde{J}$ in the basis $B$, it follows that $\rho(\hat{J}) = \varrho(J)$. Together with the relationship established earlier: $\rho(\widehat{G}) = \varrho(G)$, comparison between the relevant convergence factors of GS and Jacobi boils down to comparing the spectral radii of $\widehat{G}$ and $\hat{J}$.

For subsequent use later in the proof, we also define $C \coloneqq \cT^{-1}B$, so that $B = \cT C$, where the columns of $C$ form a basis of $\cH_J$. Using Eq. \eqref{eq:apx:comparison:JB=BJ} and \eqref{eq:apx:comparison:J_tilde=cTJ}, we get
\begin{equation}
    \cT J C = \tilde{J} \cT C = \tilde{J} B = B \hat{J} = \cT C \hat{J}  \Longrightarrow JC = C\hat{J}, \label{eq:apx:comparsion:JC=CtildeJ}
\end{equation}
where the result $JC = C \hat{J}$ is obtained by noting that $\cT$ is invertible on $\cH_J$. Moreover, since $B$ has full column rank, applying $\cT^{-1}$ preserves linear independence and hence, $\text{rank}(C) = n-1$.

Finally, we give a sufficient condition for the desired comparison. Using $A = A^\top$, we see that
\begin{equation}
    J^\top D =(I - D^{-1}A)^\top D =(I - AD^{-1})D = D-A = D(I - D^{-1}A) = DJ, \label{eq:apx:comparison:JtopD=DJ}
\end{equation}
meaning that the Jacobi iteration is self-adjoint with respect to the $D$-inner product. Let $W \coloneqq (\cT^{-1}B)^\top D \cT^{-1}B = C^\top D C$, where we see that $W \succ 0$, since $D \succ0$ and $C$ has full column rank. Hence, using Eq. \eqref{eq:apx:comparsion:JC=CtildeJ} and \eqref{eq:apx:comparison:JtopD=DJ}, we get
\begin{align}
    W\hat{J} & = C^\top D C \hat{J}, \nonumber\\
    & = C^\top D J C, \label{eq:apx:WJ=CJDC}\\
    & = C^\top J^\top D C, \nonumber\\
    & = \hat{J}^\top C^\top DC, \nonumber\\
    & = \hat{J}^\top W, \nonumber
\end{align}
where we see that $\hat{J}$ is also self-adjoint with respect to the $W$-inner product, and that $\Vert \hat{J}\Vert_W = \rho(\hat{J}) = \varrho(J)$. Now, suppose that $\widehat{G}^\top W \widehat{G} \preceq \varrho(J)^2W$, then for every $a \in \bR^{n-1}$, we have
\begin{align*}
    \Vert \widehat{G} a \Vert^2_W = a^\top \widehat{G}^\top W \widehat{G} a \le \varrho(J)^2a^\top Wa = \varrho(J)^2 \Vert a \Vert^2_W,
\end{align*}
where taking the supremum over all $a \ne 0$ yields $\Vert \widehat{G} \Vert_W \le \varrho(J)$. Consequently, since the spectral radius is upper bounded by any induced matrix norm, we can conclude that 
\begin{equation*}
    \varrho(G) = \rho(\widehat{G}) \le \Vert \widehat{G} \Vert_W \le \varrho(J).
\end{equation*}
\end{proof}

\paragraph{Conditions to verify}\label{para:apx:conditions} To conclude, we characterize and summarize the sufficient conditions for GS to contract at least as fast as Jacobi, as follows:
\begin{enumerate}
    \item We have to choose a basis $C \in \bR^{n \times (n-1)}$ of $\cH_J$, such that it is $D$-orthonormal i.e. $C^\top D C = I$. 
    \item Set $B =\cT C = (I - \cP_G) C$, verify that $\text{rank}(B) = n-1$, then $B$ is a basis of $\cH_G$. Theoretically, this result is expected since $\text{ker}(I-\cP_G) = \text{span} \{ \sqrt{\nu}\}$ and $\cH_J \cap \text{span} \{ \sqrt{\nu}\} = \{ 0 \}$, $\cT\vert_{\cH_J} : \cH_J \rightarrow \cH_G$ is injective. Moreover, since both spaces have dimension $n-1$, $\cT$ maps $\cH_J$ one-to-one onto $\cH_G$.
    \item Compute the reduced GS matrix $\widehat{G} = B^\dagger G B$, where $B^\dagger = (B^\top B)^{-1}B^\top$, and verify that Eq. \eqref{eq:apx:GB=BG} holds. Then, we can get $\varrho(G) = \rho(\widehat{G})$.
    \item Compute $\hat{J} = C^\top D JC$ (obtained from Eq. \eqref{eq:apx:WJ=CJDC}, and using the fact that $W=C^\top D C=I$ is invertible), and verify that Eq. \eqref{eq:apx:comparison:JB=BJ}, or equivalently, $\hat{J} = B^\dagger (I - \cP_G) JB$ holds.
    \item Since $C^\top D C = I$ and Eq. \eqref{eq:apx:comparison:JB=BJ} holds, verify the symmetry of $\hat{J}$ i.e. $\hat{J}^\top = \hat{J}$. Then, we can get $\varrho(J) = \rho(\hat{J}) = \Vert \hat{J} \Vert_2$.
    \item Find an example such that $\varrho(J)^2 I - \widehat{G}^\top \widehat{G} \succeq 0$, or equivalently, verify that $\lambda_{\min} ( \varrho(J)^2I - \widehat{G}^\top \widehat{G}) \ge 0$. This implies that $\Vert \widehat{G} \Vert_2 \le \varrho (J)$, and hence, $\varrho(G) = \rho(\widehat{G}) \le \Vert \widehat{G} \Vert_2 \le \varrho(J).$
\end{enumerate}

\subsubsection{Justification of Example \ref{example:main:sufficient_example}} \label{subsec:apx:justification_example}

First, we derive the expression for the corresponding EOT solution. By construction, we see that exactly half of $s_j$'s are $+1$, while the other half are $-1$. Intuitively, the target points lie in two vertical groups:
\begin{equation*}
    Y_+ = \{(\beta, \zeta_j): s_j = 1\}, \qquad \text{and} \qquad Y_- = \{(-\beta, \zeta_j): s_j =- 1\}.
\end{equation*}
Note that for $s$, we consider a coordinate ordering with alternating signs. Then, for $y_j = (\beta s_j, \zeta_j)$, we get the following:
\begin{align*}
    &c(x_1, y_j) = (\alpha - \beta s_j)^2 + \zeta_j^2 = \alpha^2 +\beta^2+ \zeta_j^2 -2 \alpha \beta s_j,\\
    &c(x_2, y_j) = (\alpha + \beta s_j)^2 + \zeta_j^2 = \alpha^2 +\beta^2+ \zeta_j^2 +2 \alpha \beta s_j,
\end{align*}
where we see that the `gap' between the two sources is $\Delta = 4\alpha \beta$. For target in the $+$ group, let $p \coloneqq \pi^*(x_1, y_j)/ \nu_j$ denote the fraction of mass coming from $x_1$ (consequently, $1-p$ is the fraction coming from $x_2$). Thus, the relevant one-column EOT objective, up to constants, is 
\begin{equation}
    -2\alpha \beta p + 2\alpha \beta(1-p) + \tau [p \log(2p) + (1-p) \log(2(1-p))]. \label{eq:apx:one_col_EOT}
\end{equation}
Differentiating Eq. \eqref{eq:apx:one_col_EOT} with respect to $p$ gives
\begin{align*}
    -4\alpha \beta + \tau \log \frac{p}{1-p}&=0, \\
    \log \frac{p}{1-p}& = \frac{4\alpha \beta}{\tau},\\
    p & = \frac{1}{1+\exp\left(-\frac{4 \alpha \beta}{\tau} \right)},\\
    & = \frac{1}{1+\exp\left(-2 \left(\frac{2 \alpha \beta}{\tau} \right) \right)}, \\
    & = \frac{1}{2} \left(1 + \tanh \frac{2\alpha \beta}{\tau}\right),\\
    & = \frac{1+a}{2},
\end{align*}
where the fifth equality is obtained by using the identity $1/(1+\exp(-2z)) = (1+\tanh z)/2$. For points in the $-$ group, we get $p = (1-a)/2$ by symmetry. Hence, we can conclude that 
\begin{equation}
    \pi^*(x_1, y_j) = \frac{1+ as_j}{2n}, \qquad \pi^*(x_2, y_j) = \frac{1-as_j}{2n}. \label{eq:apx:optimal_coupling}
\end{equation}

Next, we deduce the form of the operator $A$. Starting from the definition of $S$ in Lemma \ref{lemma:main:local_linearization_sss}, we have
\begin{align}
    S & = D_\nu^\frac{1}{2} P D_\nu^{-\frac{1}{2}}, \nonumber \\
    & = \left(\frac{1}{\sqrt{n} } I_n\right) (D^{-1}_\nu (\Pi^*)^\top D_\mu^{-1} \Pi^*) (\sqrt{n}I_n), \nonumber\\
    & = (nI_n) (\Pi^*)^\top (2I_2) \Pi^*, \nonumber\\
    & = 2n(\Pi^*)^\top \Pi^*,\nonumber\\
    & = 2n\left(\frac{1}{4n^2}[(\mathbf{1}+as)(\mathbf{1} + as)^\top + (\mathbf{1}-as)(\mathbf{1}-as)^\top] \right), \nonumber\\
    & = \frac{1}{n}(\mathbf{1}\mathbf{1}^\top +a^2 ss^\top),\nonumber\\
    A(a) & = I - \frac{1}{n}(\mathbf{1}\mathbf{1}^\top +a^2 ss^\top),  \label{eq:apx:A_form}
\end{align}
where in the fifth equality, we expand $(\Pi^*)^\top \Pi^*$ using Eq. \eqref{eq:apx:optimal_coupling}.

Next, we perform the Jacobi calculation by obtaining an analytic expression for its contraction factor. Using Eq. \eqref{eq:apx:A_form}, it is easy to see that 
\begin{equation*}
    A(y_j, y_j) = 1 - \frac{1+a^2}{n},
\end{equation*}
and thus, $D=dI$ where $d\coloneqq 1 - (1+a^2)/n$. Then, from Eq. \eqref{eq:apx:compare:jacobi_equation},  we get
\begin{align*}
    J& = I - \frac{1}{d}A, \\
    J \mathbf{1}& = \mathbf{1} - \frac{1}{d} A \mathbf{1}, \\
    & = \mathbf{1} - \frac{1}{d} \left( \mathbf{1} - \frac{1}{n}(\mathbf{1}\mathbf{1}^\top \mathbf{1} + a^2 ss^\top \mathbf{1})\right), \\
    & = \mathbf{1} - \frac{1}{d} \left( \mathbf{1} - \frac{1}{n}(\mathbf{1}n + a^2 s(0))\right), \\
    & = \mathbf{1},
\end{align*}
implying that 1 is the invariant eigenvalue of $J$ corresponding to the null direction of $A$. Since $\bR^n = \text{span}\{\mathbf{1}\} \oplus \text{span} \{s \} \oplus \{\mathbf{1}, s\}^\perp$, we also consider $As$ as follows:
\begin{align*}
    As &= s- \frac{1}{n} \left(\mathbf{1} \mathbf{1}^\top s + a^2 s s^\top s \right), \\
    & = s - \frac{1}{n} (a^2sn),\\
    & = (1-a^2)s,\\
    Js & = \left( 1 - \frac{1-a^2}{d} \right) s,
\end{align*}
where we see that one nontrivial eigenvalue is $\lambda_s = 1-(1-a^2)/d$. Finally, let $v$ satisfy: $v \perp \mathbf{1}$ and $v \perp s$ i.e. $\mathbf{1}^\top v =0$ and $s^\top v = 0$. Then, 
\begin{align*}
    Av & = v - \frac{1}{n} \left( \mathbf{1} \mathbf{1}^\top v + a^2 s s^\top v \right),\\
    & = v,\\
    Jv & = \left(1 - \frac{1}{d} \right)v,
\end{align*}
and hence, the remaining nontrivial eigenvalue is $\lambda_\perp = 1- 1/d$, with multiplicity $n-2$, and get that 
\begin{align}
    \text{spec}(J) & =  \left \{1, 1- \frac{1-a^2}{d}, 1 - \frac{1}{d} \right\}, \nonumber \\
     \rho(\hat{J})& = \max \left \{ \left \vert1- \frac{1-a^2}{d} \right \vert , \left \vert1 - \frac{1}{d} \right \vert \right\}, \nonumber\\
     & = \frac{1}{n-1-a^2}\max \left \{ \vert a^2(n-1) - 1 \vert , 1+a^2 \right\}. \label{eq:apx:example_spec_J}
\end{align}

\paragraph{Satisfaction of sufficient conditions} Now, we consider the scenario presented in Example \ref{example:main:sufficient_example} i.e. $m=2, n = 10^4, \alpha=1, \beta =0.5 \operatorname{arctanh}(0.7), \tau = 1$. Remarkably, Conditions 1-5 in Section \ref{para:apx:conditions} follow directly from the construction of the reduced coordinate systems, and structure of the problem formulation. In particular, $D=dI \succ 0$ allows us to choose a $D$-orthonormal basis of $\cH_J$; the map $\cT = (I-\cP_G) \vert_{\cH_J}$ is a one-to-one map between $\cH_J$ and $\cH_G$; and the invariance of $\cH_G$ under $G$, together with the $D$-self adjointness of $J$, yields the required reduced representations and symmetry of $\hat{J}$.

For this example, $D=dI$ and $H_J=\mathbf{1}^{\perp}$. Let $U$ have orthonormal columns spanning $\mathbf{1}^{\perp}$ and choose $C=U/\sqrt d$ in the reduced coordinate construction. Then, since $\cR(\cP_G) = \mathrm{span}\{\mathbf{1} \} \perp \cR(U)$ and $G\mathbf{1} = \mathbf{1}$, $B=(I- \cP_G)C$ satisfies $(\sqrt{d}U^\top)B + I_{n-1}$ and the corresponding reduced GS matrix also satisfies $\widehat{G} = (\sqrt{d}U^\top)GB = U^\top GU$. Hence, $\Vert \widehat G\|_2=\|QGQ\|_2$, where $Q=I-\mathbf{1}\mathbf{1}^\top/n$ and the sufficient condition reduces to $\|QGQ\|_2\le\varrho(J)$.

For the parameters in Example \ref{example:main:sufficient_example} i.e. $m=2, n = 10^4, \alpha=1, \beta =0.5 \operatorname{arctanh}(0.7), \tau = 1$, we can input the values directly into Eq. \eqref{eq:apx:example_spec_J} to obtain $\varrho(J)$. On the other hand, $\varrho(G)$ can only be computed empirically. Matrix-free numerical computations also give $\|QGQ\|_2\approx0.395304<\varrho(J)$, numerically verifying the sufficient condition. The implementation can be found in our code (does not construct the full $n\times n$ iteration matrix), which we have included a link to in Appendix \ref{sec_apx:exp}.

\newpage
\section{Additional details on SSS} \label{sec_apx:algo}

\subsection{Detailed pseudocode for SSS}
\subsubsection{Dual implementation}
We first display the pseudocode for the implementation of SSS in terms of the dual potentials in Algorithm \ref{alg:sss_original}. The computation of $G^k$ and dual updates (corresponding to Eq (\ref{eq:main:stochastic_gamma_sinkhorn_update})) are performed in lines 6-10. For simplicity, we set the terminating condition for the `for loop' in the pseudocode as a fixed number $T$. In our experiments comparing SSS and Sinkhorn baselines, we set the terminating condition to be the depletion of a stipulated computational budget instead (see Appendix \ref{sec_apx:exp} for more details). 

\begin{figure}[H]
\vspace{-0.5em}
\begin{algorithm}[H]
\caption{Semi-stochastic Sinkhorn: dual implementation}
\label{alg:sss_original}
\begin{algorithmic}[1]
\REQUIRE $\mu,\nu,c,\tau,\gamma,T$
\STATE $g^1 = 0\in\mathbb{R}^n$, \quad $K=\exp(-c/\tau)$
\STATE $s^1 = K(\nu\odot\exp(g^1))$
\STATE $f^1 = -\log(s^1)$
\FOR{$k=1,\ldots,T$}
    \STATE Sample $j\sim\mathrm{Unif}\{1,\ldots,n\}$
    \STATE $Y_\sharp \pi^k(y_j) = \nu(y_j)\exp(g^k(y_j))K(\cdot, y_j)^{\top}
    (\mu\odot\exp(f^k))$
    \STATE $g^{k+1}(y_j) =  g^k (y_j)-\gamma n
    \log(Y_\sharp \pi^k(y_j)/\nu(y_j))$
    \STATE $g^{k+1}= g^k+(g^{k+1}(y_j)-g^k(y_j))e_j$
    \STATE $s^{k+1}= s^k+\nu(y_j)K(\cdot, y_j)
    \left(\exp(g^{k+1}(y_j))-\exp(g^k(y_j))\right)$
    \STATE $f^{k+1}=-\log(s^{k+1})$
\ENDFOR
\STATE \textbf{return} $f^{T+1},g^{T+1}$
\end{algorithmic}
\end{algorithm}
\vspace{-0.5em}
\end{figure}

We explain the important lines in Algorithm \ref{alg:sss_original} as follows:
\begin{itemize}
    \item Line 6: $Y_\sharp \pi^k(y_j)$ is the current $y$-marginal mass at coordinate $y_j$ induced by the coupling $\pi^k$. Starting from the dual expression in Eq. \eqref{eq:prelim:recovering_from_duals}, we get
    \begin{align*}
        \pi^k(x_i, y_j) & = \mu(x_i) \nu (y_j) K(x_i, y_j) \exp(f^k(x_i) + g^k(y_j)), \\
        Y_\sharp \pi^k(y_j)& = \sum_i \mu(x_i) \nu(y_j) K(x_i, y_j) \exp(f^k(x_i) + g^k(y_j)), \\
        & = \nu(y_j) \exp(g^k(y_j)) \sum_i K(x_i, y_j) \mu(x_i) \exp(f^k(x_i)),
    \end{align*}
    which is equal to the expression in line 6. 
    \item Line 7: Update $g$ according to the update rule derived in Eq. \eqref{eq:main:stochastic_gamma_sinkhorn_update}. To obtain the fastest convergence permitted by our theory, we can simply set $\gamma = 1/n$.
    \item Line 8: Since only one coordinate of $g$ changes between subsequent iterations, this step is essentially $O(1)$.
    \item Line 9: Since only $g(y_j)$ changes, $s^k$ can be updated by correcting only the $j$-th contribution, rather than computing $K(\nu \odot \exp(g^{k+1}))$ from scratch. 
\end{itemize}

\subsubsection{Scaling vectors implementation}
Although our theory is developed using $f, g$, in our actual implementation (in the attached code), we use the scaling vectors directly. We define $u^k \coloneqq \mu \odot \exp(f^k)$ and $v^k \coloneqq \nu \odot \exp(g^k)$. Then, 
\begin{equation*}
    u^k = \mu \odot \exp(f^k) = \frac{\mu}{s^k} = \frac{\mu}{K(\nu \odot \exp(g^k))} = \frac{\mu}{Kv^k}.
\end{equation*}
The original $g(y_j)$ update becomes
\begin{align*}
    g^{k+1}(y_j) &= g^k(y_j) - \gamma n \log \frac{Y_\sharp \pi^k(y_j)}{\nu(y_j)}, \\
    \exp(g^{k+1}(y_j))& = \exp(g^k(y_j)) \left(\frac{\nu(y_j)}{Y_\sharp \pi^k(y_j)} \right)^{\gamma n}, \\
    v^{k+1}(y_j) & = v^k(y_j) \left(\frac{\nu(y_j)}{Y_\sharp \pi^k(y_j)} \right)^{\gamma n}.
\end{align*}
We detail these changes in Algorithm \ref{alg:sss_implemented} below, where we use $v(S_k)$ to denote the coordinates of $v$ indexed by $S_k$, and $v(-S_k)$ indexed by its complement. We emphasize again that this is merely a simple reparameterization, as the exact same iterates are being generated. We also incorporate $b$ into the pseudocode, which reflects our SSS minibatch implementation (for GPU). Note that for SSS minibatch, the optimal learning rate is $\gamma = b/n$, which causes the exponent in line 8 of Algorithm \ref{alg:sss_implemented} to simplify exactly to 1.

\begin{figure}[H]
\vspace{-0.5em}
\begin{algorithm}[H]
\caption{Semi-stochastic Sinkhorn: scaling vectors implementation (actual)}
\label{alg:sss_implemented}
\begin{algorithmic}[1]
\REQUIRE $\mu,\nu,c,\tau,\gamma,b, T$
\STATE Partition $\{1,\ldots,n\}$ into blocks of size $b$ (not required for SSS with replacement sampling)
\STATE $v^1=\nu$
\STATE $q^1= Kv^1$, where $K=\exp(-c/\tau)$
\STATE $u^1=\mu\oslash q^1$
\FOR{$k=1,\ldots,T$}
    \STATE Select a block $S_k$ according to the pre-determined sampling rule 
    \STATE $Y_\sharp \pi^k(S_k)
    = v^k(S_k)\odot(K(\cdot, S_k)^{\top}u^k)$
    \STATE $v^{k+1}(S_k)= v^k(S_k)\odot
    \left(\nu({S_k})\oslash Y_\sharp \pi^k(S_k)\right)^{\gamma n/b}$
    \STATE $q^{k+1}= q^k+
    K(\cdot, S_k)(v^{k+1}(S_k)-v^k(S_k))$
    \STATE $v^{k+1}(-S_k)= v^k(-S_k)$
    \STATE $u^{k+1}=\mu\oslash q^{k+1}$
\ENDFOR
\STATE \textbf{return} $u^{T+1},v^{T+1}$
\end{algorithmic}
\end{algorithm}
\vspace{-0.5em}
\end{figure}

In the event that $n$ is not divisible by $b$ when we consider SSS cyclic, the final minibatch is taken to have size equal to the remaining number of coordinates. More precisely, each epoch consists of $\lceil n/b \rceil$ minibatch updates, with the first $\lfloor n/b \rfloor$ minibatches having size $b$, while the final minibatch has size $n - b \lfloor n/b \rfloor$. As a result, each epoch will still correspond to a total of $n$ coordinate updates. 
\begin{remark}
    On a final partial block of $\vert S_k\vert < b$ when $b \nmid n$, the exponent in line 8 of Algorithm \ref{alg:sss_implemented} is $\gamma n / \vert S_k \vert = 1$.
\end{remark}


\subsection{Discussion on efficient implementation}
\subsubsection{Per-iteration cost justification}
In this section, we discuss rigorously one of the key advantages of using SSS: the $O(m)$ per-iteration cost. For our algorithm, we only track the variables $f^k, g^k$ as the corresponding joint probability can be easily recovered via $\pi^k = \pi[f^k, g^k]$. At each iteration, we sample an index $j \sim \text{Uniform} \{ 1, \dots ,n\}$ to update using Eq. (\ref{eq:main:random_coordinate}). For the update of $g^k$, we see that the only quantity that requires significant computation for the update is $Y_\sharp \pi^k(y_j)$. Since only a single component of $g^k$ is changed at each iteration, this means that we can explicitly compute the sum $\int \exp \left(f^{k}  - \frac{c(x,y_j)}{\tau} \right) \mu(\d x)$, corresponding to $Y_\sharp \pi^k(y_j)$, in $O(m)$ time. With reference to line 6 of Algorithm \ref{alg:sss_original}, computing $Y_\sharp \pi^k(y_j)$ involves a few scalar operations and a single $O(m)$ inner product, resulting in $O(m)$ computational cost.

For the update of $f^k$, the `trick' is to track and update $s^k$, which we use to denote the integral term of $f^{k+1}$ in Eq. (\ref{eq:main:stochastic_gamma_sinkhorn_update}), iteratively. Then, for $f^{k+1}(x_i)$, we have
\begin{align}
    f^{k+1}(x_i) & = -\log \int \exp \left(g ^{k+1}(y) - \frac{c(x_i,y)}{\tau} \right)  \nu (\d y), \nonumber\\
    \exp(-f^{k+1}(x_i)) & = \int \exp \left(g ^{k+1}(y) - \frac{c(x_i,y)}{\tau} \right)  \nu (\d y), \nonumber\\
    & = \int \exp \left(g^k(y) - \frac{c(x_i,y)}{\tau} \right) \nu (\d y) + \nu(y_j) \left(\exp\left(g^{k+1}(y_j) - \frac{c(x_i,y_j)}{\tau}\right) -\exp \left(g^k(y_j) - \frac{c(x_i,y_j)}{\tau}\right) \right), \nonumber \\
    & = s^k(x_i)+ \nu(y_j)\exp\left( - \frac{c(x_i, y_j)}{\tau}\right)\left(\exp(g^{k+1}(y_j)) - \exp(g^k(y_j)) \right),\label{eq:app:efficient_implementation_f}
\end{align}
where the third equality arises from the fact that only coordinate $y_j$ is updated. From Eq.(\ref{eq:app:efficient_implementation_f}), we see that $\forall x_i \in \text{supp}(\mu)$, each $f^k(x_i)$ can be updated in $O(1)$. Thus, updating the entire $f^k$ also requires $O(m)$ operations, justifying our earlier claim of an overall $O(m)$ per-iteration cost. 

For SSS minibatch, we simply update $b$ coordinates, as opposed to a single coordinate. The corresponding correction for $s^k(x_i)$ in Eq. \eqref{eq:app:efficient_implementation_f} becomes a sum over $b$ coordinates, requiring $O(b)$ operations for each $x_i$. As result, updating the entire $f^k$ results in $O(mb)$ cost. We highlight that since these $b$ coordinates are updated simultaneously, these computations can be done in parallel on a GPU. 

\subsubsection{Varying the choice of index to update} In line 6 of Algorithm \ref{alg:sss_implemented}, we highlight that the manner in which the coordinates to update is flexible and may be chosen by the user. In this work, we focus on (1) random sampling with replacement (standard SSS) and (2) cyclic updates (SSS cyclic). For (1), we randomly select a coordinate to update at each iteration. For (2), we consider a fixed permutation of coordinates and perform a sequential sweep (covering all coordinates) each epoch. 

However, we emphasize that assigning update probabilities based on constraint violations is unfeasible as the algorithm would no longer admit an $O(\min(m,n))$ per-iteration complexity. Consider a greedy variant of selecting $j$ (similar to Greenkhorn) such as  
\begin{equation*} \label{eq:app_B:greedy}
    j = \underset{1 \leq j \leq n}{\arg \max}~ \rho (\nu(y_j), Y_\sharp \pi^k (y_j)),
\end{equation*}
where $\rho(a , b) = a \log \frac{a}{b} - a + b$. Greedy selection costs $O(mn)$ since updating all entries of $u^k$ modifies all $n$ marginal entries $Y_\sharp \pi^k(y_j)=v^k(y_j) (K(\cdot, y_j)^\top u^k)$ simultaneously, requiring an $O(mn)$ product $K^\top u^k$.

\subsection{Numerically stable log-domain extension}
Algorithms \ref{alg:sss_original} and \ref{alg:sss_implemented} are written in the linear exponential domain with $K = \exp(-c/\tau)$, $q^k = Kv^k$ and $u^k = \mu \oslash q^k$. For extremely small $\tau$, direct computations of the aforementioned quantities may suffer from numerical underflow or overflow. Although we did not encounter any such numerical breakdown in our experiments, we present a log-domain extension of SSS in Algorithm \ref{alg:sss_log_stabilized} below, with empirical evaluations in Appendix \ref{subsubsec:app:varying_tau}.

With reference to Algorithm \ref{alg:sss_log_stabilized}, let $\bar u=\log u$, $\bar v=\log v$ and $\bar K=\log K=-c/\tau$, with the logarithms acting elementwise. We also write $\operatorname{LSE}_{r\in I}(a_r)=\log\sum_{r\in I}\exp(a_r)$ (log-sum-exp), where $I$ is a finite index set. The (balanced) binary tree stores an $m$-vector at each node, with each internal node comprising of the elementwise $\operatorname{logaddexp}$ of its two children. Since the tree root maintains $\bar q=\log(Kv)$ without subtracting the previous contributions of the sampled coordinates, we see that the algorithm implements the same SSS updates (in exact arithmetic) while avoiding the cancellation that may occur in the update of $q$ in Algorithm \ref{alg:sss_implemented}. To be more specific, we highlight that each leaf satisfies
\begin{equation*}
    \exp(L_r(x_i))=\sum_{j\in J_r}K(x_i,y_j)v(y_j),
\end{equation*}
while the tree root satisfies
\begin{equation*}
    \exp(\mathcal T_{\mathrm{root}}(x_i))=\sum_{r=1}^{B}\exp(L_r(x_i))=(Kv)(x_i).
\end{equation*}
After updating the selected coordinates of $\bar{v}$, only the leaves whose blocks intersect $S_k$ are changed. As a result, recomputing these leaves and their ancestors recovers $\log(Kv^{k+1})$, replacing the incremental update of $q$ in Algorithm \ref{alg:sss_implemented}. Furthermore, the subsequent update $\bar u^{k+1}=\log\mu-\bar q^{k+1}$ is exactly the logarithmic form of $u^{k+1}=\mu\oslash q^{k+1}$. Hence, both implementations are arithmetically identical, and since the leaves depend only on $v$, refreshing $u$ requires no additional tree updates. 

\begin{figure}[t]
\vspace{-0.5em}
\begin{algorithm}[H]
\caption{Semi-stochastic Sinkhorn: log-stabilized implementation}
\label{alg:sss_log_stabilized}
\begin{algorithmic}[1]
\REQUIRE $\mu,\nu,c,\tau,\gamma,b,T$
\STATE Partition $\{1,\ldots,n\}$ into fixed blocks $J_r=\{(r-1)b+1,\ldots,\min(rb,n)\}$, where $B=\lceil n/b\rceil$
\STATE $\bar v^1=\log\nu$
\STATE Build a LSE tree $\mathcal T$ with leaves $L_r(x_i)=\operatorname{LSE}_{j\in J_r}
(\bar K(x_i,y_j)+\bar v^1(y_j))$
\STATE $\bar q^1=\mathcal T_{\mathrm{root}}$,
\quad $\bar u^1=\log\mu-\bar q^1$
\FOR{$k=1,\ldots,T$}
    \STATE Select $S_k\subseteq\{1,\ldots,n\}$ of size $b$ according to the pre-determined sampling rule: (i) fixed block for SSS cyclic; or (ii) a random subset of $b$ coordinates 
    \STATE $\log Y_\sharp\pi^k(y_j)=\bar v^k(y_j) +\operatorname{LSE}_{i}(\bar K(x_i,y_j)+\bar u^k(x_i))$, \quad $j\in S_k$
    \STATE $\bar v^{k+1}(S_k)=\bar v^k(S_k) +\frac{\gamma n}{b} \bigl(\log\nu(S_k)-\log Y_\sharp\pi^k(S_k)\bigr)$
    \STATE $\bar v^{k+1}(-S_k)=\bar v^k(-S_k)$
    \STATE $\mathcal A_k=\{r:J_r\cap S_k\neq\varnothing\}$
    \STATE Replace each affected leaf by $L_r(x_i)=\operatorname{LSE}_{j\in J_r} (\bar K(x_i,y_j)+\bar v^{k+1}(y_j))$, \quad $r\in\mathcal A_k$
    \STATE Recompute the affected ancestors from bottom to top using elementwise $\operatorname{logaddexp}$
    \STATE $\bar q^{k+1}=\mathcal T_{\mathrm{root}}$, \quad $\bar u^{k+1}=\log\mu-\bar q^{k+1}$
\ENDFOR
\STATE \textbf{return} $\bar u^{T+1},\bar v^{T+1}$
\end{algorithmic}
\end{algorithm}
\vspace{-0.5em}
\end{figure}

\begin{remark}
    The log-domain implementation of SSS requires additional $O(mB)$ tree storage, where $B=\lceil n/b\rceil$.
\end{remark}

\paragraph{Per-iteration cost} We establish the per-iteration costs for our log-domain implementation for each coordinate sampling rule: (1) SSS cyclic; and (2) arbitrary subset of $b$ coordinates, as follows:
\begin{enumerate}
    \item SSS cyclic: Since only one fixed block is selected at each iteration, only one leaf changes. Thus, computing the selected coordinate updates and rebuilding this leaf costs $O(mb)$, while updating its ancestor path costs $O(m \log B)$. Hence, the per-iteration update cost is 
    \begin{equation*}
        O(mb+m\log B).
    \end{equation*}Note that this bound also applies when a fixed block is selected randomly at each iterate.
    \item Arbitrary subsets of coordinates: For a randomly sampled subset of $b$ coordinates, let $d_k=|\mathcal A_k|$ denote the number of fixed blocks intersected by $S_k$. Similar to SSS cyclic, computing the selected coordinate updates cost $O(mb)$. However, rebuilding the $d_k$ affected leaves may require processing at most $bd_k$ coordinates, costing $O(mbd_k)$, while updating their ancestor paths costs at most $O(md_k \log B)$. Since $d_k\leq\min\{b,B\}$, the worst-case per-iteration bound (all different leaves and no shared ancestors) is
    \begin{equation} \label{eq:app:details:horrible}
        O\!\left(mb+m\min\{b,B\}(b+\log B)\right).
    \end{equation}
    Alternatively, we can consider using a tree with $n$ leaves (one leave per coordinate in $\nu$), resulting in the $j$ leaf storing the $m$-vector:
    \begin{equation*}
        L_j(x_i) = \bar{K}(x_i, y_j) + \bar{v}(y_j).
    \end{equation*}
    Then, we see that (i) computing $b$ selected vectors using $\bar{u}^k$: $O(mb)$, (ii) replacing $b$ leaf vectors: $O(mb)$, (iii) recomputing ancestor paths: $O(mb \log n)$ and (iv) refreshing $\bar u^{k+1}$ from the root: $O(m)$, resulting in a per-iteration cost upper bound of 
    \begin{equation*}
        O(mb(1 + \log n)),
    \end{equation*}
    which is significantly lower than Eq. \ref{eq:app:details:horrible}. However, this comes with an additional $O(mn)$ memory cost just to store the tree alone, which may not be feasible for large-scale settings. 
\end{enumerate}

We summarize our per-iteration cost discussion in Table \ref{tab:sss_log_cost} below. For SSS cyclic, since $\log B \ll n$, we see that the per-iteration cost is not significantly higher (when $\log B = O(b)$, this even simplifies to $O(mb)$). However, selecting arbitrary subsets of coordinates to update will either result in a notable increase in per-iteration cost, or memory cost. Reducing the computational and memory requirements for the log-stablizied implementation for arbitrary minibatches remains as an open direction for future work. We emphasize that our claim of $O(mb)$ per-iteration cost applies to the standard scaling-vector implementation in Algorithm \ref{alg:sss_implemented}, and do not claim the same bound for the log-stabilized extension in general.

\begin{table*}[h]
\centering
\caption{Upper bounds for the log-stabilized SSS implementations, where $B=\lceil n/b\rceil$, $d_k$ is the number of fixed blocks intersected by the selected minibatch, $D=\min\{b,B\}$, and memory refers to the additional tree storage.}
\label{tab:sss_log_cost}
\begin{tabular}{lccc}
\toprule
Implementation
& Worst-case update cost
& Cost for iteration $k$
& Memory \\
\midrule
SSS cyclic ($B$ leaves)
& $O(mb+m\log B)$
& $O(mb+m\log B)$
& $O(mB)$ \\
SSS arbitrary ($B$ leaves)
& $O\!\left(\min\{mn,mD(b+\log B)\}\right)$
& $O\!\left(\min\{mn,md_k(b+\log B)\}\right)$
& $O(mB)$ \\
SSS arbitrary ($n$ leaves)
& $O\!\left(\min\{mn,mb(1+\log n)\}\right)$
& $O\!\left(\min\{mn,mb(1+\log n)\}\right)$
& $O(mn)$ \\
\bottomrule
\end{tabular}
\end{table*}

\subsection{Comparison with semi-dual methods} \label{sec_apx:algo:comparison}

The Sinkhorn algorithm and its variants, including SSS, follow a fundamentally different optimization paradigm than semi-dual-based algorithms, such as SGD on the semi-dual as proposed by \citet{genevay2016stochastic}. The Sinkhorn algorithm is based on alternating optimization, where we alternatingly fix one variable and perform exact minimization on the other. In particular, there is no step-size or any other hyperparameter to tune. The same holds for Sinkhorn variants, including SSS; while we include the freedom to choose a step-size $\gamma \leq 1/n$ in our presentation, there is a canonical choice $\gamma=1/n$ (this is the choice which minimizes our complexity bound). 

On the other hand, for approaches that apply gradient algorithms to the semi-dual formulation of EOT, there is a variety of hyperparameters to choose, e.g.\ the step-size, the metric (Euclidean or Bregman updates), whether to introduce momentum or variance reduction mechanisms. This freedom can be seen both as a strength, as it allows to derive fast accelerated algorithms \citep{luo2023improved}, and a weakness, as hyperparameters such as the step-size must be chosen carefully. Nonetheless, to provide further context, in the following points, we make a more detailed comparison between SSS and SGD on the entropic semi-dual \citep{genevay2016stochastic}, giving some perspectives on their relative strengths and weaknesses - besides the fact that the former is hyperparameter-free, as mentioned above.

\paragraph{Difference in update rules} Although the core idea is similar between SSS and SGD on the entropic semi-dual (hereafter called simply SGD): both can be viewed as alternating between updating the smaller-support variable, say $f \in \mathbb{R}^m$, and the larger-support variable, say $g \in \mathbb{R}^n$ with $m \ll n$, using minibatching to reduce the per-iteration cost from $mn$ to $mb$. However the details of the updates, and particularly the way that the minibatching idea is used, differ. 
\begin{enumerate}
    \item In SSS, minibatching is only used for the update of $g$: only a minibatch of $g$'s components are updated - by exact minimization of the dual objective $\Phi(f, g)$ (defined in Eq. \ref{eq:apx:semi_dual}), i.e., by soft-$c$-transform at each iteration (if $\gamma=1/n$). The update of $f$ simply consists in exact minimization of $\Phi(\cdot, g)$ for fixed $g$. 
    \item In SGD, by considering the semi-dual formulation of EOT, we effectively consider $g$ to be fixed to $\mathrm{argmin}_g \Phi(f, g) = g[f]$ at the beginning of each iteration. Minibatching is used when computing the update of $f$: due to the specific structure of $\Phi$, it is possible to approximate $\nabla_f \left[ \min_g \Phi(f, g) \right] = \nabla_f \Phi(f, g[f])$ by using only a subset of the components of $g[f]$. In turn, this means we do not need to actually compute all of $g[f]$ at the beginning of each iteration, only a minibatch of its components.
\end{enumerate}

\paragraph{Hyperparameter-free implementation}
Algorithms such as PSGD \citep{genans2025stochastic} appear to admit an `optimal hyperparameter choice' i.e. the optimal step-size $\gamma$ for a given projection set $\mathcal{C}$ (in their notation). However, the choice of $\mathcal{C}$ also constitutes a hyperparameter of the algorithm, since its definition depends explicitly on $\Vert c \Vert_\infty = \max_{i,j} c(x_i, y_j)$ (in the case of semi-dual OT with finitely-supported marginals for simplicity). Thus, running PSGD requires having an estimate of $\Vert c \Vert_\infty$ which may not be readily available in applications, and pre-computing it explicitly takes time $O(mn)$ which can exceed the runtime of PSGD proper if $\max(m,n)$ is large. So the upper estimate on $\Vert c \Vert_\infty$ used by PSGD may rather be viewed as a hyperparameter to be tuned. We emphasize that the performance of SGD methods are also sensitive to the choice of step-size (see \citet[Fig. 1]{genevay2016stochastic}), whereas SSS does not involve any tunable hyperparameters, making implementation easier in practice. 

\textbf{Comparing TV-marginal error complexity} The computational complexity bound of $O(\Vert c \Vert_{\infty}^2 n^2/\varepsilon^2)$ when using SGD on the semi-dual \citep{li2025fast} ensures a solution $g$ such that $\Phi(g) - \inf \Phi \leq \varepsilon$. This optimality criterion is a different metric from the TV-marginal error used in our work. Although this is indeed the state-of-the-art convergence guarantee for this algorithm, it only implies a complexity bound of $O(1/\varepsilon^4)$ when using TV-marginal error as the optimality metric (suppressing the dependency on other constants). This can be seen, e.g., by applying Pinsker's inequality to \citet{mousavi2025flow}.

For concrete empirical evidence distinguishing SSS from semi-dual methods, refer to Appendix \ref{subsec:apx:comparison_other_solvers} where we perform experiments comparing these two regimes.
\newpage
\section{Experiments} \label{sec_apx:exp}


The code used to produce all figures and tables can be found in the supplementary materials. For ease of reference, we have also included all the necessary tools and code to replicate our experiments here: \url{https://github.com/AnzelleL23/SSS.git}. All experiments were conducted on Google Colab. GPU experiments used a single NVIDIA T4 GPU with 16 GB of memory.

\subsection{Experimental settings, additional results and miscellaneous discussion}

\subsubsection{GS interpretation of SSS}
Our experiments in Section \ref{subsec:experiments:gs} are based upon a simple construction of Example \ref{example:main:sufficient_example}. To verify Lemma \ref{lemma:main:fraction_exact_GS}, we increase $n$ while keeping $m$ constant, and measure the one-step progress gap between SSS cyclic and exact GS. The theoretical lines are obtained by noting from Eq. \eqref{eq:apx:A_form} that on the diagonal, $P(y_j, y_j) = (1+a^2 s_j^2)/n$ since $s^2_j = 1$. Then, using Eq. \eqref{eq:app:raw_form_ratio}, we get 
\begin{align*}
    \frac{\Delta V^j_{\text{SSS}}}{\Delta V^j _{\text{GS}}} & = 1- \left( \frac{1+a^2}{n}\right)^2, \\
    & = 1 - \frac{(1+a^2)^2}{4r^2},
\end{align*}
where the last line is obtained by writing the imbalance ratio as $r = n/m$ where $m=2$. For the second part, we demonstrate that in our proposed setting, SSS and Sinkhorn behave approximately identical to exact GS and exact Jacobi (in the local regime) respectively. 

To show that the closing of the progress gap between SSS and exact GS is not merely unique to Example \ref{example:main:sufficient_example}, we run similar experiments (as in (a)) on different settings i.e., different values of $\tau=[0.03, 0.1, 0.3]$. We construct a synthetic EOT problem by placing $m=5$ source points uniformly on a circle and generate target points by adding Gaussian perturbations. 
From Fig. \ref{fig:app:gs_ratio}, we see that our prediction of SSS approaching exact GS is not specific to any problem class, but rather, appears to hold across the different settings considered. 

\begin{figure}[H]
    \centering
    \includegraphics[width=0.4\textwidth]{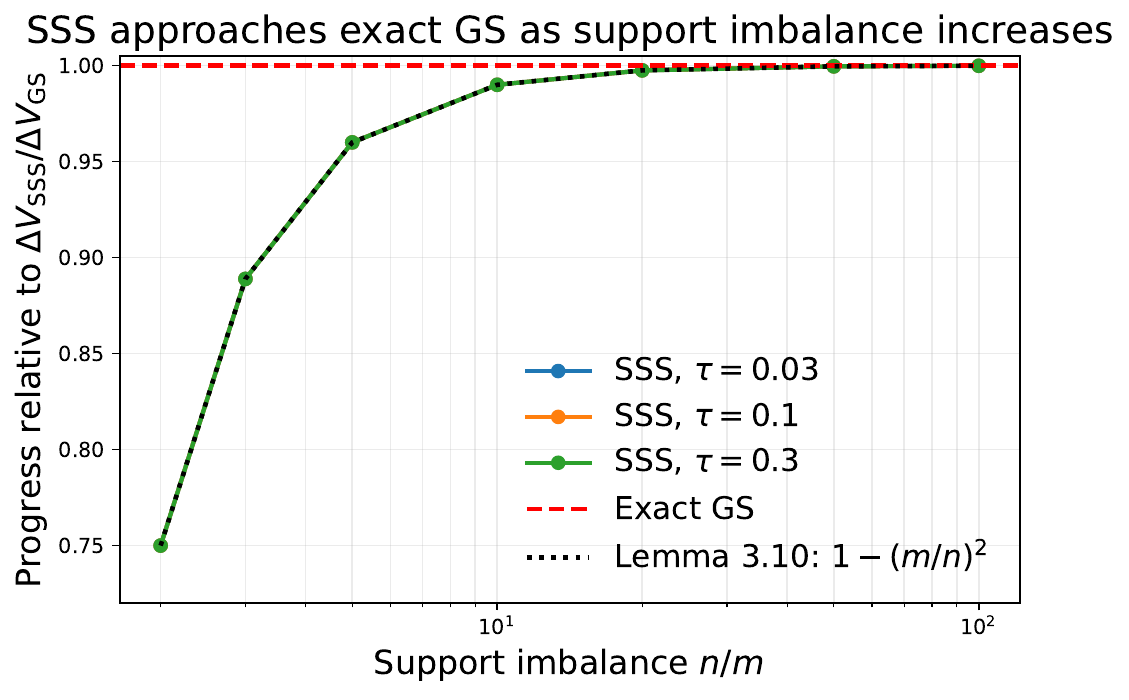}
    \caption{Convergence of SSS progress towards exact GS across different settings} 
    \label{fig:app:gs_ratio}
\end{figure}

Although our preceding analysis and experiment (Fig. \ref{fig:SSS_GS_interpretation} (b)) proves a faster local convergence rate for SSS (GS) under some structure, the next section explores this advantage beyond that setting. In particular, we see that cyclic SSS (and SSS) can outperform Sinkhorn on a broader range of EOT instances. This suggests that the phenomena of SSS exhibiting some convergence advantage is not unique to our constructed example. 

\subsubsection{Comparisons with Sinkhorn variants}

We clarify again that for our experiments concerning the computational budget, we measure the number of kernel entries accessed per-iteration. Since each iteration of SSS uses the same $m$-entry kernel for both the selected coordinate and row normalizer update i.e., $K(\cdot, y_j)$ is reused within each step. Thus, we clarify that this measures the kernel-data access rather than the number of arithmetic operations.

\paragraph{2D toy datasets} \label{para:apx:toy_datasets}Fig. \ref{fig:app:2d_data_visualization} is a pictorial representation of the data that we generated for our experiments: (1) Moons $\rightarrow$ Gaussian grid; (2) Gaussian $\rightarrow$ Swiss Roll; (3) Circles $\rightarrow$ Checkerboard. Our experimental procedure is as follows: for each dataset, we compute the EOT plan between source and target, by running Sinkhorn, Greenkhorn, Stochastic-Sinkhorn and SSS until the computational budget is depleted. Table \ref{table:app:2d_settings} shows the hyperparameters that we used. 
\begin{figure}[H]
    \centering
    \includegraphics[width=0.75\textwidth]{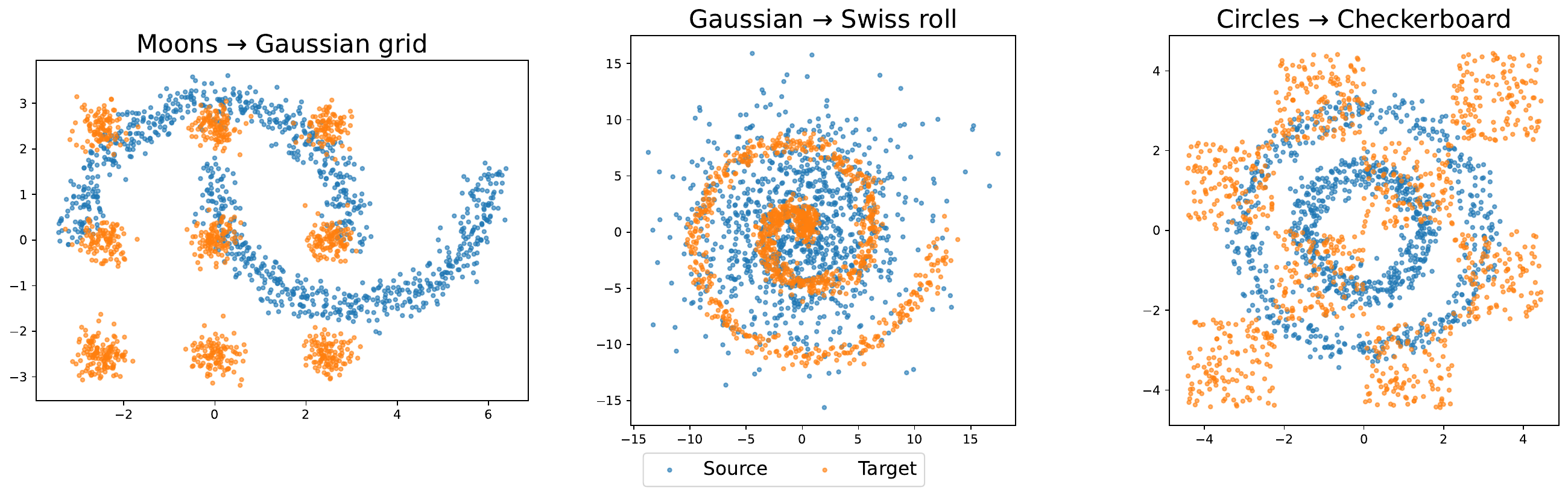}
    \caption{Scatter plots of source/ target distributions. For purposes of visualization, we use $m=n=1000$.} 
    \label{fig:app:2d_data_visualization}
\end{figure}

\begin{table*}[h]
    \centering
    \caption{Hyperparameters used for 2D datasets experiments.}
    \label{table:app:2d_settings}
    \begin{tabular}{cccc}
        \toprule
        $\tau$ & $m$ & $n$ & Computational budget \\
        \midrule
        $10^{-2}$ & $50$&$10000$ &$10^8$ \\
        \bottomrule
    \end{tabular}
\end{table*}

 We repeat each setting several times to ensure consistency of the convergence patterns, and display the graphs across 5 independent runs for each set of data in Fig. \ref{fig:app:2d_graphs_extra}. From Fig. \ref{fig:app:2d_graphs_extra}, we see that SSS variants consistently converge faster. We highlight that although SSS cyclic always converges the fastest, its convergence rate does seem to fluctuate slightly between runs, suggesting that the order of updating coordinates might be something to consider as well (see Appendix \ref{subsubsec:apx:sensitivity_coordinate_ordering}) where we investigate the significance of coordinate orderings).
 

\begin{figure}[H]
    \centering
    \includegraphics[width=0.85\textwidth]{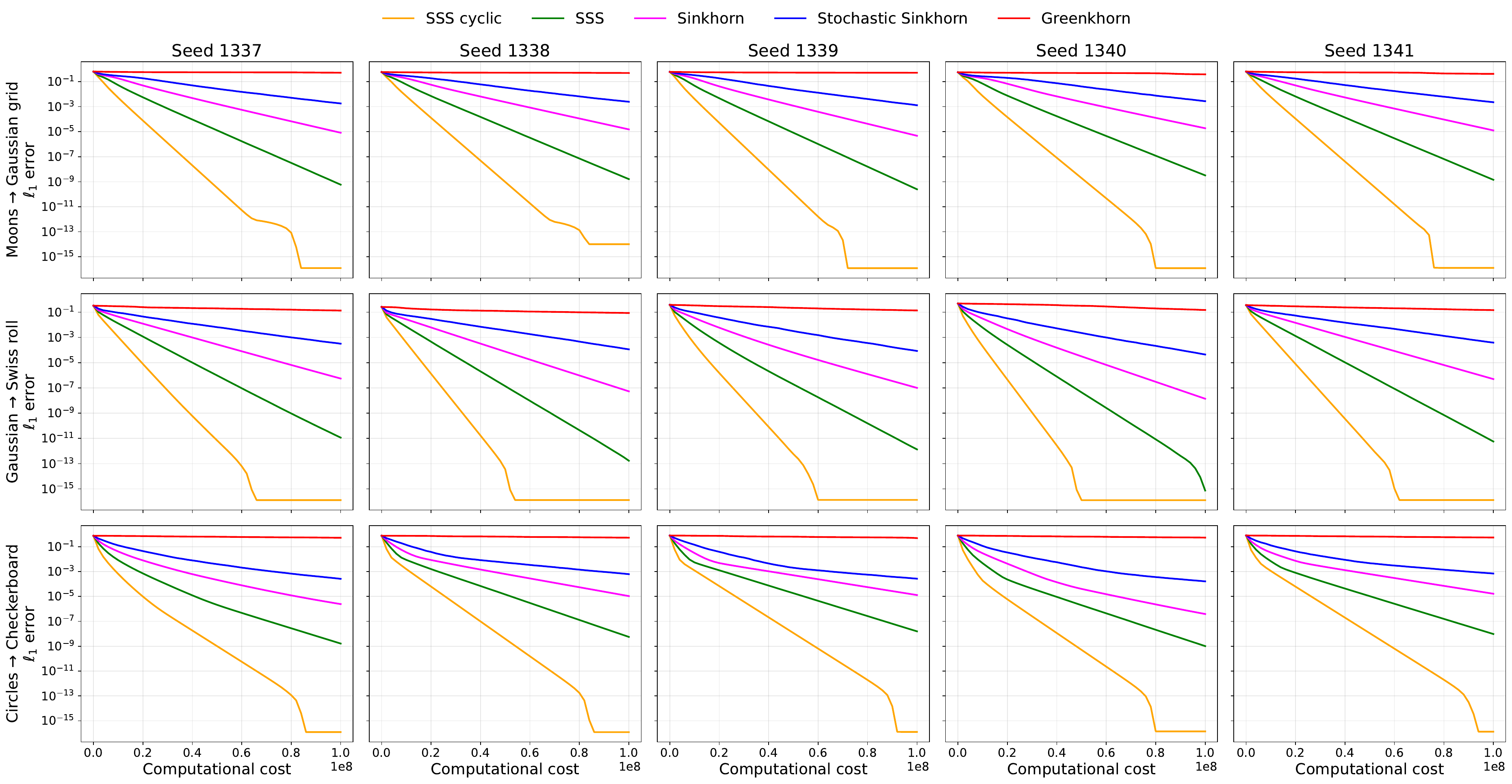}
    \caption{Convergence graphs for the same three datasets across different seeds} 
    \label{fig:app:2d_graphs_extra}
\end{figure}

Since we only display the convergence of the $\ell_1$-distance w.r.t computational cost in Section \ref{sec:exp}, here we present: (i) convergence of $\ell_1$-distance w.r.t number of updates; and (ii) computational budget w.r.t number of updates,in Fig. \ref{fig:app:2d_graphs_extra_b} and Fig. \ref{fig:app:2d_graphs_extra_c} respectively. We now address in greater detail the concern highlighted in Section \ref{sec:exp}: why Greenkhorn has the slowest convergence rate w.r.t the fixed computation budget. Fig. \ref{fig:app:2d_graphs_extra_c} shows that Greenkhorn uses up its budget the fastest, suggesting that by choosing the row/ column greedily, many row updates are performed, causing Greenkhorn to deplete its computational budget at a much faster pace (Fig. \ref{fig:app:2d_graphs_extra_b} shows that if we consider convergence of the marginals w.r.t number of iterations, Greenkhorn is faster, as observed in \citet{altschuler2017near}). SSS and SSS cyclic have the same per-iteration cost which is why their lines completely overlap. We can also see that because Sinkhorn has to consider row updates of size $O(n)$, it consumes its budget faster than SSS as well. 

\begin{figure}[H]
    \centering
    \includegraphics[width=0.9\textwidth]{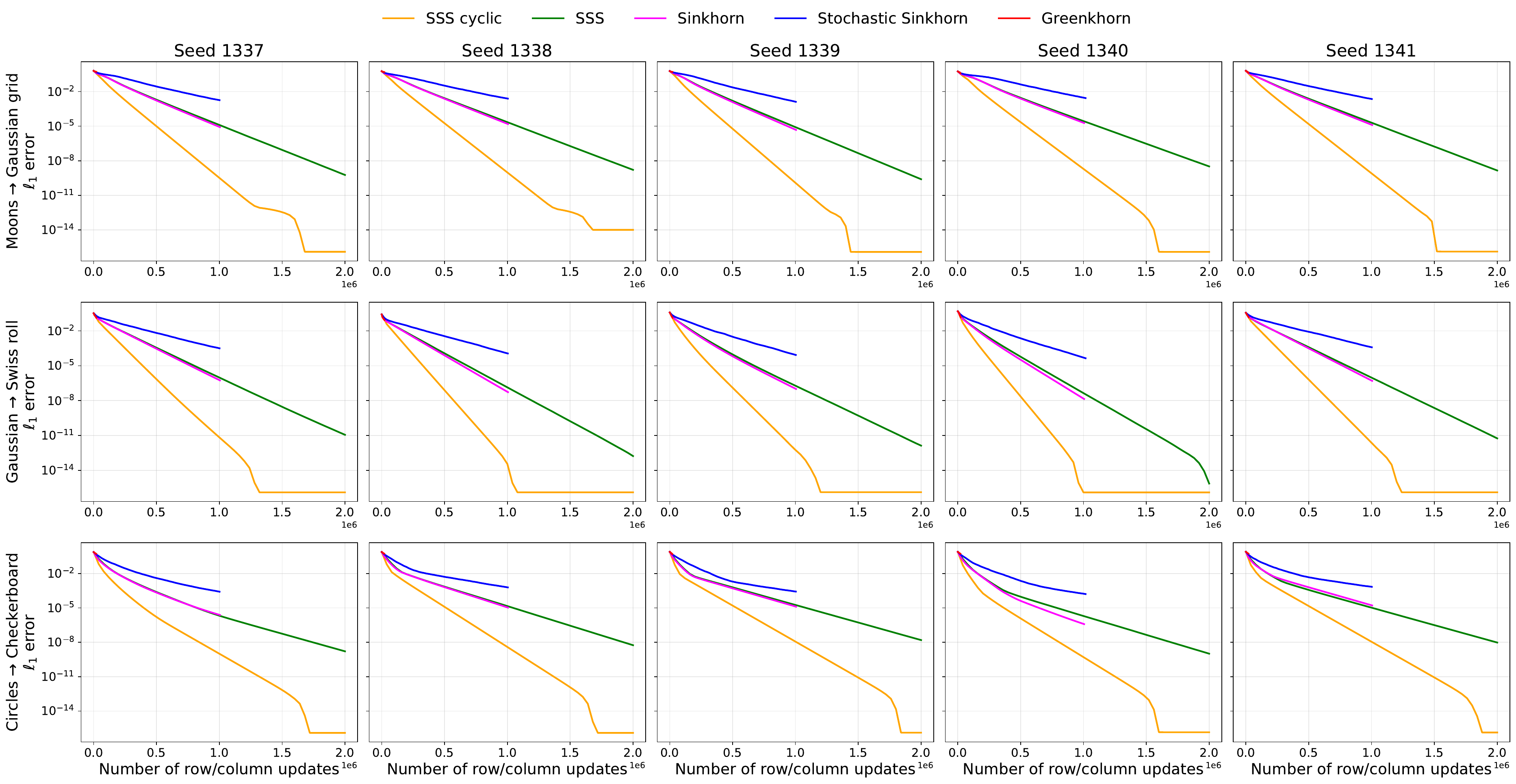}
    \caption{Convergence of $\ell_1$ error w.r.t the total number of row/ column updates} 
    \label{fig:app:2d_graphs_extra_b}
\end{figure}

\begin{figure}[H]
    \centering
    \includegraphics[width=0.9\textwidth]{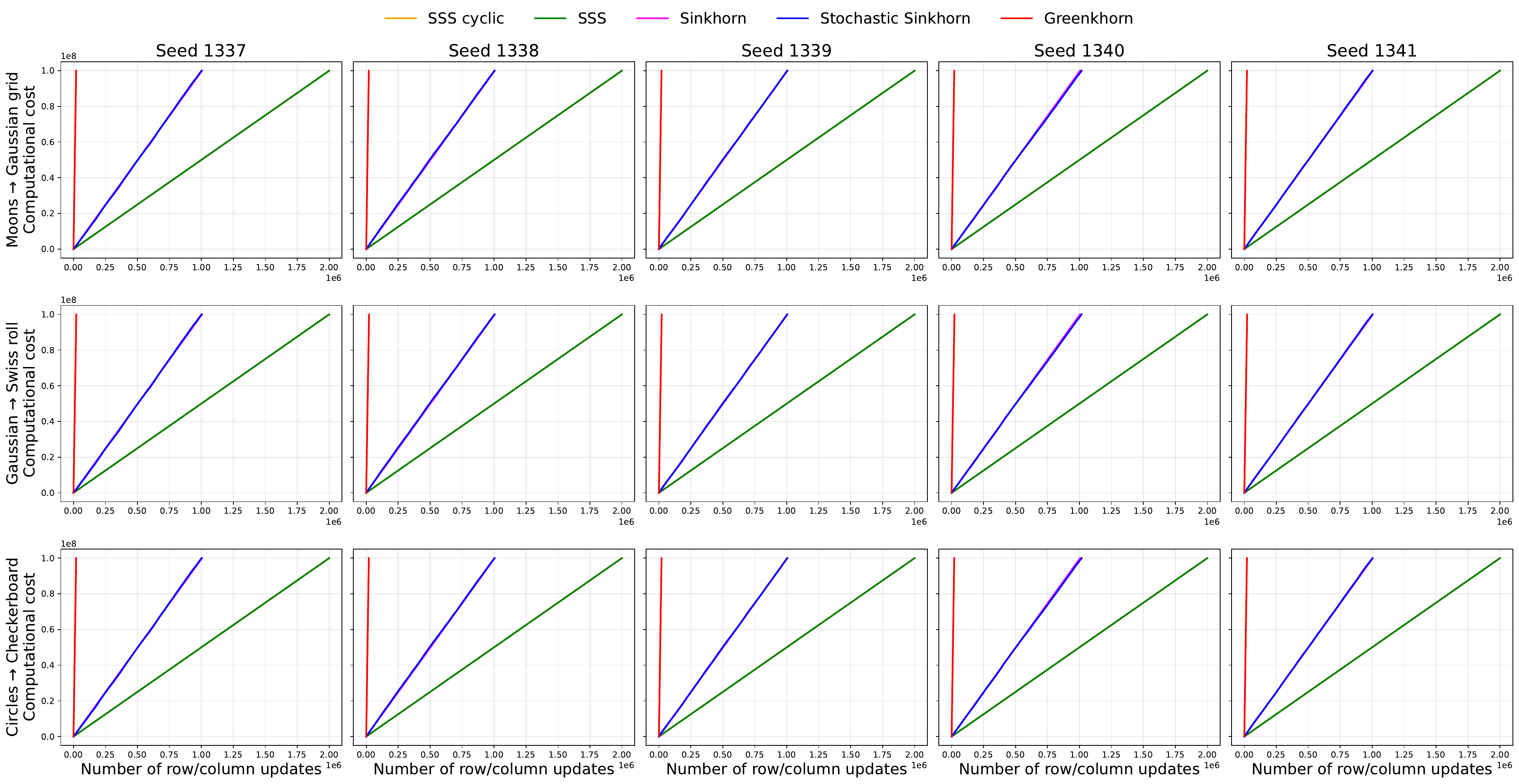}
    \caption{Rate of computational budget consumption w.r.t the total number of row/ column updates} 
    \label{fig:app:2d_graphs_extra_c}
\end{figure}

\paragraph{Color transfer} \label{paragraph:apx:color_transfer}
For our color transfer experiments, we consider \texttt{STL-10} and \texttt{Oxford Flowers102}, both resized to $224 \times 224$ pixels. Since we use $m=500, n=50000$ and the setting is more challenging, we increase the computational budget to $10^9$. Our experimental procedure is similar to that of the 2D toy datasets, with the additional step of sampling $m,n$ pixels from the source and target respectively at the start. Note that we treat the color intensities as the samples, as opposed to their spatial locations. Once the dual potentials are obtained, we can construct the coupling to map the source colors to the barycentric projection of the target colors. Table \ref{table:app:color_transfer_settings} shows the hyperparameters that we used. 
\begin{table*}[ht]
    \centering
    \caption{Hyperparameters used for color transfer experiments.}
    \label{table:app:color_transfer_settings}
    \begin{tabular}{ccccc}
        \toprule
         $\tau$ & $m$ & $n$ & Computational budget \\
        \midrule
        $10^{-2}$ & $500$&$50000$ &$10^9$ \\
        \bottomrule
    \end{tabular}
\end{table*}

We include even more samples from our color transfer experiments, along with their associated final $\ell_1$-errors, in Fig. \ref{fig:app:color_transfer}. We see that across the different pairwise samples, SSS cyclic achieves lowest final $\ell_1$-error, followed by SSS. This trend aligns closely with the observed pattern for the 2D toy data as well. 

\begin{figure}[H]
    \centering
    \includegraphics[width=0.65\textwidth]{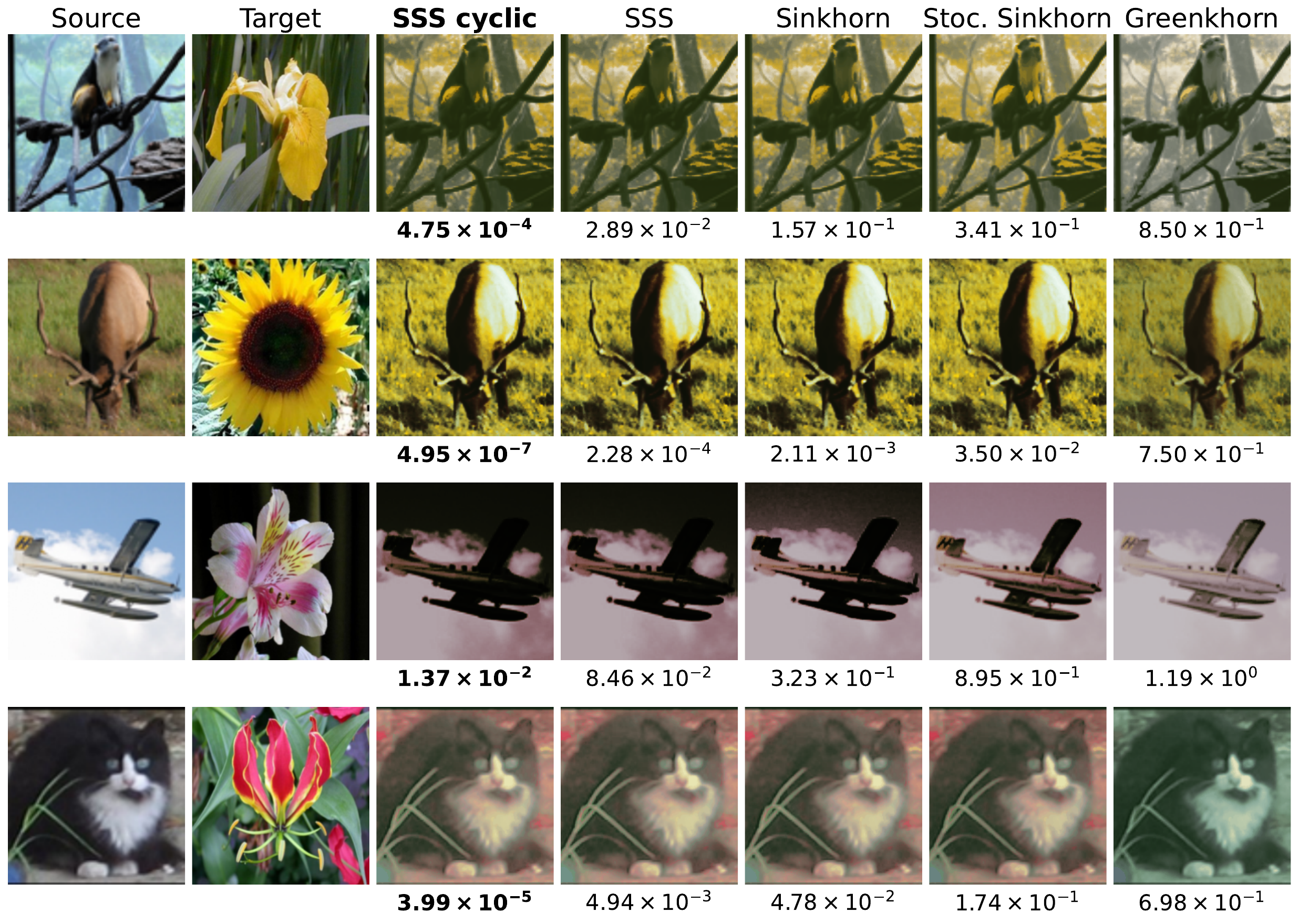}
    \caption{Additional color transfer samples, with final $\ell_1$-errors: (\textit{First row}) Monkey $\rightarrow$ Yellow Iris; (\textit{Second row}) Deer $\rightarrow$ Sunflower; (\textit{Third row}) Airplane $\rightarrow$ Peruvian Lily; and (\textit{Fourth row}) Cat $\rightarrow $ Fire Lily.}
    \label{fig:app:color_transfer}
\end{figure}

\paragraph{Sinkhorn Bridge}
We compute the MSE for the constructed bridge (using a MC approximation with $m_\text{MC}=10000$ samples) against the known closed-form optimal drift established in \citet{bunne2023schrodinger}. For more information on the theoretical foundations pertaining to the plug-in SB experiments, we defer readers to \citet{pooladian2025plugin}. Moreover, since we merely replicate their quantitative experiment directly, the full details of the experimental procedure can be found in the aforementioned paper as well. Note that for this experiment, we deliberately consider the low budget regime to highlight that SSS can achieve faster convergence than Sinkhorn, leading to improved downstream outcomes. The hyperparameters we used are in Table \ref{table:app:sb} below.

\begin{table*}[h]
    \centering
    \caption{Hyperparameters used for SB experiments.}
    \label{table:app:sb}
    \begin{tabular}{cccccc}
        \toprule
        $\tau$ & $m$ & $n$ & $d$ & Computational budget \\
        \midrule
         $1.0$ & $50$ & $7000-10000$ & $3$ & $10^6$ \\
        \bottomrule
    \end{tabular}
\end{table*}

\subsubsection{SSS minibatch}
We design this experiment to evaluate the practical scalability of minibatch SSS when GPU memory becomes a limiting factor. In particular, standard Sinkhorn fails when it is unable to store the full pairwise quantities required for its updates. We compare three implementations: (1) Full Sinkhorn -- performs standard updates using the $m \times n$ problem; (2) Block Sinkhorn -- computes Sinkhorn updates in $O(mb)$ blocks, avoiding the need to materialize the full $m \times n$ kernel; (3) Minibatch SSS -- updates $b$ coordinates of the larger marginal simultaneously i.e., per-iteration cost becomes $O(mb)$. Since these $b$ coordinates are updated simultaneously, minibatch SSS can be used to exploit GPU capabilities as well. We consider both vanilla SSS (with-replacement sampling for batches) and SSS cyclic. We highlight again that the per-iteration cost for the full Sinkhorn update is ultimately $O(mn)$. We also emphasize that we focus on Sinkhorn as the baseline, since like SSS, it does not require problem-specific hyperparameter tuning, allowing for a more direct comparison of their computational performance. This choice further highlights the ease of adopting SSS, which preserves Sinkhorn's tuning-free nature, while providing practical benefits.

To produce Table \ref{table:main:gpu_sink_vs_SSS}, we consider the EOT problem between 8 Gaussians $\rightarrow$ Ring (visualization in Fig. \ref{fig:app:minibatch_data_visualization}). For each method, we record the total wall-clock time required to first reach the desired error tolerance of $\ell_1 \leq 10^{-2}$, after which the algorithm is terminated. If a method exceeds the available GPU memory, we write OOM (out-of-memory). Thus, this setup compares the algorithms in terms of their time needed to achieve a threshold error and the peak memory usage, rather than iteration count alone. Table \ref{table:app:sss_minibatch} below shows the hyperparameters we used.

\begin{table*}[h]
    \centering
    \caption{Hyperparameters used for SSS minibatch experiments.}
    \label{table:app:sss_minibatch}
    \begin{tabular}{ccccccc}
        \toprule
        $\tau$ & $m$ & $n$ & $b$ & Error threshold  & Total GPU memory (GB)\\
        \midrule
         $0.1$ & $1024$ & $4.5\times 10^6$ & 8192 & $\ell_1 \le0.01$ & 15 \\
        \bottomrule
    \end{tabular}
\end{table*}

To better understand the differences between Sinkhorn and SSS minibatch, we present the time/ memory required for the first 10 kernel passes of a single run in Table \ref{table:app:sss_minibatch_more_details}. Note that for the remaining tables presented in this Section, the timings may differ slightly from those reported in Table \ref{table:main:gpu_sink_vs_SSS} since the experimental runs were done independently i.e., not recorded from the same run. Nevertheless, the experimental settings in Table \ref{table:main:gpu_sink_vs_SSS} and subsequent auxiliary tests are identical. We also note that the reported timings concern the update timings only. 

From Table \ref{table:app:sss_minibatch_more_details}, we see that for slightly higher time requirements and memory usage (for the same number of updates), the decrease in error for both SSS variants is greater than that of Sinkhorn. This small overhead can be attributed primarily to implementation details such as minibatch sampling, indexing, and the additional intermediate tensors required to perform stochastic updates on the GPU, rather than any fundamental differences in asymptotic memory requirements. We also observe that cyclic SSS is substantially better than vanilla SSS for the same amount of kernel work. This is likely because cyclic SSS ensures full coverage of all coordinates. 

\begin{table*}[ht]
\centering
\caption{Convergence over the first 10 equivalent kernel passes. Peak working memory is approximately $0.143$ GB for all three methods. Note that this was ran independently of Table \ref{table:main:gpu_sink_vs_SSS}, so the values might differ slightly.}
\label{table:app:sss_minibatch_more_details}
\begin{tabular}{c cc cc cc}
\toprule
& \multicolumn{2}{c}{Block Sinkhorn} & \multicolumn{2}{c}{SSS} & \multicolumn{2}{c}{SSS cyclic} \\
\cmidrule(lr){2-3}\cmidrule(lr){4-5}\cmidrule(lr){6-7}
Equivalent kernel passes & Error & Time (s) & Error & Time (s) & Error & Time (s) \\
\midrule
2  & $4.258\times10^{-2}$ & 2.246  & $6.230\times10^{-2}$ & 2.392  & $2.941\times10^{-2}$ & 2.392 \\
4  & $3.491\times10^{-2}$ & 4.475  & $3.042\times10^{-2}$ & 4.789  & $2.037\times10^{-2}$ & 4.787 \\
6  & $3.112\times10^{-2}$ & 6.713  & $2.424\times10^{-2}$ & 7.177  & $1.443\times10^{-2}$ & 7.175 \\
8  & $2.810\times10^{-2}$ & 8.940  & $2.004\times10^{-2}$ & 9.575  & $1.026\times10^{-2}$ & 9.568 \\
10 & $2.556\times10^{-2}$ & 11.179 & $1.679\times10^{-2}$ & 11.961 & $7.305\times10^{-3}$ & 11.957 \\
\bottomrule
\end{tabular}
\end{table*}

In Table \ref{table:app:sss_minibatch_supplementary}, we report additional details that were omitted from Table \ref{table:main:gpu_sink_vs_SSS} due to space constraints. We see that SSS has a slightly higher average time per block update (due to additional overhead as explained above), but requires a significantly lower number of block updates to attain similar accuracies. 

\begin{table*}[h]
    \centering
    \caption{Additional details relevant to Table \ref{table:main:gpu_sink_vs_SSS}}
    \label{table:app:sss_minibatch_supplementary}
    \begin{tabular}{cccc}
        \toprule
        Method & Average time for block update (ms) & Number of block updates & Final $\ell_1$-error\\
        \midrule
         Block Sinkhorn & 2.028 & 17600 & 0.009757 \\
         SSS & 2.173 & 9350 & 0.009429\\
         SSS cyclic & 2.172 & 4950 & 0.008658\\
        \bottomrule
    \end{tabular}
\end{table*}

Finally, to ensure the validity of the observed behavior, we repeat the experiment (same settings as Table \ref{table:app:sss_minibatch}) on two additional datasets: 4 Gaussians $\rightarrow$ Rotated 4 Gaussians and Uniform disk $\rightarrow$ 2 Rings. Fig. \ref{fig:app:minibatch_data_visualization} is a pictorial representation of the data we consider for our SSS minibatch experiments. For each dataset, we perform each experiment 5 times, and report the average runtime required to achieve the desired threshold error in Table \ref{table:app:sss_minibatch_more_experiments}. Across the board, we see that SSS cyclic consistently requires substantially less time than Sinkhorn to achieve the desired target accuracy, highlighting the practical gains of SSS. Between the two SSS variants, we observe again that SSS cyclic is considerably faster than its vanilla SSS counterpart. Intuitively, this can be explained by the fact that random sampling with replacement could select coordinates that have already been updated. On the contrary, cyclic SSS ensures a systematic coverage of all coordinates, avoiding potentially redundant updates and making more effective use of its computational budget.

\begin{figure}[H]
    \centering
    \includegraphics[width=0.75\textwidth]{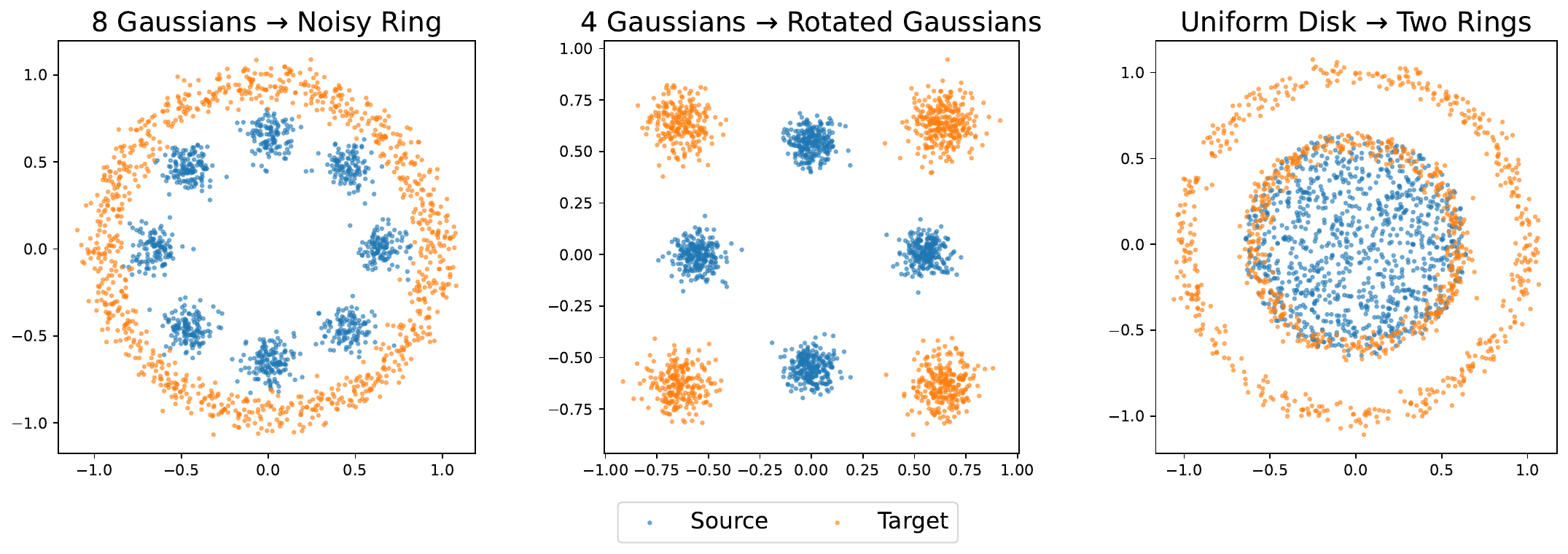}
    \caption{Scatter plots of source/ target distributions. For purposes of visualization, we use $m=n=1000$.} 
    \label{fig:app:minibatch_data_visualization}
\end{figure}

\begin{table*}[h]
    \centering
    \caption{Time (s) needed to achieve $\ell_1 \le 10^{-2}$, averaged over 5 runs of each dataset}
    \label{table:app:sss_minibatch_more_experiments}
    \begin{tabular}{c ccc}
\toprule
& \multicolumn{3}{c}{Dataset}\\
\cmidrule(lr){2-4}
Method
& 8 Gaussians $\rightarrow$ Ring & 4 Gaussians $\rightarrow$ Rotated 4 Gaussians& Uniform disk $\rightarrow$ Two rings \\
\midrule
Block Sinkhorn & $35.7149 \pm 0.0335 $ & $4.4661 \pm 0.0003 $ & $13.3924 \pm 0.0011$ \\
SSS &$20.2865\pm 0.0052 $ & $6.2114 \pm 0.5337 $ &  $8.5976 \pm 0.0530$ \\
SSS cyclic & $\mathbf{10.7420 \pm 0.0007 }$& $\mathbf{2.3897 \pm 0.0003}$ & $\mathbf{3.5836 \pm 0.0002}$  \\
\bottomrule
\end{tabular}
\end{table*}

\subsection{Additional Experiments}
In addition to the experiments performed in Section \ref{sec:exp}, we explore several other settings to gain deeper insight into the empirical performance of SSS. For ease of readability, all Figures and large Tables from these extra experiments are placed under Appendix \ref{subsec:apx:figures_and_tables}. This section is left exclusively for stating the motivations behind each extension, describing the problem setting and discussion of the empirical results.

\subsubsection{Comparing the per-update computational scaling of Sinkhorn and SSS} \label{subsubsec:apx:per-update_computational_scaling} To empirically examine how the time per-update varies between Sinkhorn and SSS as $n$ increases, we fix $m =50$ and vary $n= [30000, 40000,\dots, 70000]$ using the same experimental settings in Appendix \ref{para:apx:toy_datasets} (2D toy datasets). For each value of $n$, each dataset and each of five random seeds, we construct the EOT problem and record the runtime needed for a SSS update and a Sinkhorn row update. To reduce the timing noise, we first perform 100 warm-up updates, before measuring 10 blocks of 5000 consecutive updates. We report the mean time taken per update and standard deviation across 5 independent runs. 

With reference to Fig. \ref{fig:app:2d_graphs_extra_d}, we see that in general, the time taken per SSS update remains fairly constant, whereas Sinkhorn tends to take longer as $n$ increases. This aligns with our claim that SSS achieves a fixed and cheaper per-iteration cost of $O(\min(m,n))$, independent of the size of the larger marginal.

\subsubsection{Sensitivity of SSS to coordinate ordering} \label{subsubsec:apx:sensitivity_coordinate_ordering} From Fig. \ref{fig:app:2d_graphs_extra_b}, we see that coordinate ordering might play a role in affecting convergence of SSS. To investigate this phenomena, we consider the same settings as in our GPU experiments. Instead of terminating the algorithm once the threshold $\ell_1$-error of $10^{-2}$ is attained, we extend past this threshold to investigate if different coordinate (update) orderings exhibit different convergence behaviors. We run each experiment (for each dataset) on 6 different permutations of coordinate orderings.

With reference to Fig. \ref{fig:app:coordinate_ordering}, we see that all SSS trajectories are almost identical to each other, suggesting that coordinate ordering does not actually affect the final $\ell_1$ attained significantly. From Table \ref{tab:coordinate_ordering}, we can see more concretely that the spread in final error is extremely small. 

\subsubsection{Varying \texorpdfstring{$n/m$}{n/m}} \label{subsubsec:apx:varying_n_m}
Previously, we only considered varying $n/m$ in the local regime. We now investigate the effect of the imbalance ratio on the convergence of the respective EOT solvers. We use the same datasets as in Section \ref{subsec:experiments:comparisons}, but use $m=10$ with varying $n= [10^1, 10^2, \dots, 10^5]$ (instead of simply using $n=10000$), and a lower computational budget of $10^7$. For each dataset, we run each experiment 5 times, and report the average final $\ell_1$-error achieved. 

From Table \ref{table:app:additional_experiment:varying_n_CPU}, we see that in the small imbalance ratio regime, no single solver consistently outperforms the other solvers across all datasets. However, for $n/m=1000$ and $n/m=10000$, SSS cyclic achieves the lowest final $\ell_1$-error, indicating a clear advantage in the highly imbalanced regime. Interestingly, at $n/m=100$, standard SSS performs the best across all datasets. One possible explanation is that in this regime, random sampling with replacement provides more flexibility in revisiting more `important' coordinates, which may be beneficial when the imbalance is moderate. Conversely, as the imbalance becomes more extreme, then the systematic coverage provided by cyclic SSS appears to be more advantageous. This aligns with our intuition from the SSS-GS analysis, which is that as $n$ gets large, the `old information' is used for a lot more updates if we are using traditional Sinkhorn methods. SSS can avoid this by continuously updating the small marginal such that the `latest information' is incorporated into the updates, resulting in faster convergence for large $n/m$. 

We also note that since our goal is to study the effect of $n/m$ on the relative behavior of each method, we expect the GPU implementation to exhibit similar trends (differing only in wall-clock time). Thus, we report results using the CPU implementation only.

\subsubsection{Varying \texorpdfstring{$\tau$}{tau}} \label{subsubsec:app:varying_tau}
The goal of this section is to verify the validity of our log-domain extension of SSS cyclic in Algorithm \ref{alg:sss_log_stabilized}, and investigate how its per-iteration costs scales (since it is no longer simply $O(mb$). We evaluate SSS cyclic and log-domain SSS on the three GPU datasets in Section \ref{subsec:exp:sss_minibatch}. For each problem, we set $m=1024$, $n=4.5 \times 10^5$, $b=8192$ and vary $\tau$ over $\{0.1, 0.05, 0.01, 0.005, 0.001\}$. Additionally, we repeat each configuration three times, using the same generated datasets. Due to the large volume of runs, and slow down of Sinkhorn as $\tau$ becomes small, we terminate the algorithm upon reaching 100 passes, or a soft 60-seconds limit. 

With reference to Table \ref{tab:gpu_varying_tau} and Fig. \ref{fig:app:varying_tau}, we see that as $\tau$ becomes tiny, the convergence speeds of SSS and Sinkhorn deteriorates, as expected. Our log implementation of SSS maintains safeguards against numerical errors in the small $\tau$ regime, as it is still able to  compute $\ell_1$-errors even as the standard SSS fails. However, the tradeoff exhibited by using Log SSS as discussed in Table \ref{tab:sss_log_cost}, is that the per-iteration cost is slightly increased, due to the need to maintain the tree after each update. Nevertheless, we observe that across all settings, SSS is still able to retain its superior empirical performance (relative to Sinkhorn) across all values of $\tau$ tested as the final $\ell_1$-error/ update time to target is consistently lower. That said, we highlight that at the smaller $\tau$ regimes, none of the methods reach the prescribed accuracy within the allocated budget. Such regimes may therefore require significantly more computational effort when a less smooth transport plan is desired. When moderate entropic smoothing is acceptable, then values such as $\tau=0.1$ offer a suitable practical alternative for which our standard SSS implementation performs efficiently, without requiring log-domain stabilization.

\subsubsection{Minibatch ablation} \label{subsec:app:minibatch_ablation}
Since the primary advantage of considering minibatch SSS is to exploit GPU capabilities, a natural follow-up is to investigate how much of SSS's sequential GS update advantage is lost when transitioning to larger $b$. Using the same experimental setting to obtain Table \ref{table:app:sss_minibatch_more_experiments}, we run SSS minibatch and Sinkhorn on GPU for varying $b= [2^{10}, 2^{11}, \dots, 2^{16}]$ and report the average total wall clocktime to attain $\ell_1 \le 10^{-2}$ in Table \ref{table:app:minibatch_ablation}. 

With reference to Table \ref{table:app:minibatch_ablation}, we see that increasing $b$ leads to an overall decrease in the time required to reach the desired threshold error across all methods. This is expected since more coordinates can be updated in parallel now. We also highlight for cyclic SSS, increasing $b$ causes the final attained error to become higher, implying that the computational gains from larger minibatches may eventually come at the cost of reduced convergence accuracy. That being said, SSS cyclic still runs significantly faster than Sinkhorn.

Overall, our minibatch experiments suggest that when GPU memory limitations for extremely large scale EOT necessitates a blocked implementation of Sinkhorn, minibatch SSS is likely to retain its wall-clock advantage since it can exploit the GS-style updates, which arises so long as $b < n$. Hence, in practice, we recommend choosing $b$ to maximize GPU utilization while remaining sufficiently below $n$ to balance between GPU parallelism and the GS advantage from sequential updates. 

\subsubsection{Comparisons with semi-dual methods} \label{subsec:apx:comparison_other_solvers}
Our implementation of SSS selects $j_k \sim \text{Unif}(1, \dots, n)$ as the index to update. An alternate coordinate selection policy to consider would be that of random shuffling \citep{safran2020how}, as it does not change the per-iteration cost while still enabling SSS to retain its parallelization capabilities. Unlike SSS cyclic which performs a complete sweep over a fixed permutation of all coordinates, SSS shuffling uses a newly sampled random permutation at each epoch. We refer to this method as SSS shuffling for convenience. Additionally, we also compare SSS against SGD and SAG on the semi-dual \citep{genevay2016stochastic} (see Appendix \ref{sec_apx:algo:comparison} for discussion). Note that we restrict the semi-dual comparison to these two aforementioned methods, as they provide standard stochastic optimization baselines with readily available implementations from the POT library \citep{flamary2021pot}. This allows us to make comparisons beyond Sinkhorn-type methods, without introducing extensive method-specific hyperparameter search.\footnote{We highlight that SGD and SAG are also not entirely tuning-free. Rather, we directly adopt the default step-size in \citet{flamary2021pot} for simplicity in our experiments.}

We conduct our evaluations under two computational regimes: (1) CPU setting to compare their convergence behavior independent from GPU acceleration; and (2) GPU setting to test if any convergence advantage translates into wall-clock gains in the large-scale regime. For SGD implementation in both settings, SGD decays as $1/\sqrt{k}$. 

\paragraph{(1) CPU setting} We use the same datasets as in Section \ref{subsec:experiments:comparisons}, with $\tau=0.01, m =50, n = 10000$ and a computational budget of $10^7$. We use the default base learning rate of $100$, with an additional $1/n$ factor. We report the average final $\ell_1$-error attained by the different solvers, along with the total/ per-iteration update time in Table \ref{tab:app:other_solver_comparison_CPU}. We also plot graphs to show the evolution of $\ell_1$-error against the total number of updates and update time in Fig. \ref{fig:app:other_solvers_CPU}. 

With reference to Fig. \ref{fig:app:other_solvers_CPU}, we see that while SAG attains the lowest average final error, its updates require a lot of time to run. Running a simple diagnostic test on $10^5$ updates for the Moons $\rightarrow$ Gaussian grid setting, we can get the breakdown for the time required for SAG and SGD updates in Table \ref{tab:app:cpu_update_runtime_breakdown}. Note that we only ran the diagnostic test for one seed (the reported timings in Table \ref{tab:app:cpu_update_runtime_breakdown} are still similar to those for SAG and SGD in Table \ref{subsec:apx:comparison_other_solvers}). We observe that despite having similar asymptotic per-iteration costs as SSS, the runtime for semi-dual methods are hampered by the costly gradient computation step. Hence, SSS variants are more efficient in terms of decrease in $\ell_1$-error w.r.t time. 

\begin{table}[ht]
\centering
\caption{Per-update CPU runtime breakdown for SAG and SGD over 100,000 updates.}
\label{tab:app:cpu_update_runtime_breakdown}
\begin{tabular}{lcc}
\toprule
\textbf{Operation} & \textbf{SAG ($\mu$s/update)} & \textbf{SGD ($\mu$s/update)} \\
\midrule
Gradient computation & $299.20$ & $259.81$ \\
Gradient storage     & $7.84$  & -- \\
Beta update          & $5.46$  & $11.61$ \\
Averaging            & --      & $6.46$ \\
\midrule
\textbf{Total}       & $\mathbf{312.50}$ & $\mathbf{277.8}$ \\
\bottomrule
\end{tabular}
\end{table}

\paragraph{(2) GPU setting} We reuse the same datasets and settings to produce Table \ref{table:app:sss_minibatch_more_experiments} (albeit with default learning rates of $0.1$ for SAG and SGD) for our GPU experiments. We report the average time taken for each solver to attain the threshold error $\ell_1 \le 10^{-2}$ across 3 independent runs for each dataset. Note that for SSS minibatch shuffling, we do not shuffle the individual coordinates inside each block. Instead, we merely vary the order for which the blocks are updated between epochs.

From Table \ref{tab:gpu_other_solvers_threshold}, we see that SSS cyclic and shuffling converge to the desired error threshold fastest, and in fewer passes as well. In Table \ref{tab:gpu_fixed_passes}, we can observe that after 10 passes, SAG eventually reaches lower $\ell_1$-error than Sinkhorn. However, SSS variants are still faster than other solvers in this regime. Moreover, the peak memory for semi-dual methods are higher, since they have to maintain additional gradient buffers for each update (SAG also has to store past gradient information for each minibatch block).

\begin{remark}
    Across both CPU and GPU experiments, SSS shuffling does not consistently outperform SSS cyclic in terms of final $\ell_1$ obtained. Since both update schemes guarantee complete coverage within each sweep, the additional benefit from randomization does not appear to contribute significantly to improving convergence.
\end{remark}

\paragraph{Extra: comparison with tuned SAG and SGD (GPU setting)} So far, the comparisons with semi-dual methods only use the default learning rates (from POT library \citep{flamary2021pot}) for SAG and SGD. For completeness, we provide additional comparisons with SAG and SGD with tuned learning rates. We compare the methods on the 8 Gaussians $\rightarrow$ Noisy Ring dataset, under similar experimental settings above. We tune SAG and SGD over base learning rates $\{0.03, 0.1, 0.3, 1.0, 3.0\}$ on a separate validation set, and select the rate with the shortest cumulative update time to reach an $\ell_1$-marginal error of $10^{-2}$. Finally, the selected methods are evaluated on a separate instance over three different seeds. We report the mean cumulative update time and the standard deviation in Table \ref{tab:tuned_baselines}, where we see that tuned SAG performs the best, whereas SGD did not manage to reach the desired $\ell_1$-error within the allocated time. We emphasize that selecting the ideal learning rate for SAG required additional tuning runs which are extremely time consuming (approximately 15 minutes for both SAG and SGD).

In conclusion, while semi-dual methods have the potential to reach lower $\ell_1$-errors w.r.t. number of coordinate updates, they require additional memory overhead, and require a significantly longer end-to-end runtime compared to SSS variants, especially when performing hyperparameter tuning for finding the optimal learning rate. We highlight again that our goal is not to establish SSS as the universally best performing EOT solver, as more sophisticated SOTA methods may achieve comparable, or even better performance. Rather, our goal is to provide a simple, Sinkhorn-like drop-in alternative, that preserves Sinkhorn's ease of implementation while maintaining cheaper per-update costs and avoiding the need to do hyperparameter tuning. Hence, in this sense, SSS offers a practical alternative that can be readily adopted and deployed for a variety of EOT problems. 

\subsubsection{Comparisons with other methods} \label{subsec:apx:accelerated_sinkhorn}
To further demonstrate the robustness and competitiveness of SSS, we compare its empirical performance against three additional baselines: (i) Adaptive Overrelaxed Sinkhorn (Adaptive SK-SOR); (ii) Sinkhorn with Anderson acceleration (Anderson SK); and (iii) L-BFGS with line search (semi-dual L-BFGS). Note that (i) and (ii) are considered to be accelerated Sinkhorn variants. We obtain the implementations of (i) and (ii) from \citet{thibault2021overrelaxed}, while we use the L-BFGS implementation \citep{liu1989limited} for (iii) from the PyTorch library. We consider identical experimental settings as in Table \ref{table:app:sss_minibatch} for our SSS minibatch experiments. For this comparison however, we consider a larger minibatch size of $b=131{,}072$ to utilize the GPU more efficiently. 

With reference to Table \ref{tab:gpu_accelerated_baselines}, we see that surprisingly, SSS has the least total update time compared to the other algorithms. The time per update also highlights our main claim for SSS, which is that it has cheap per-update cost. However, we note that for our implementation of the relevant baselines, we use the hyperparamaters\footnote{The notation (for the hyperparameters) that we adopt here are in line with those present in the reference materials.}: 
\begin{enumerate}[label=(\roman*)]
    \item Adaptive SK-SOR: relaxation cap $\theta_0=1.6$, safety margin $\delta =10^{-3}$.
    \item Anderson SK: history length $r=8$, mixing parameter $\omega=1.5$, ridge parameter $\lambda =10^{-10}$
    \item Semi-dual L-BFGS: history length $h=10$, initial learning rate $=1.0$, Wolfe constants $c_1=10^{-4}, ~c_2=0.9$. 
\end{enumerate}
While the aforementioned methods might achieve faster convergence with hyperparameter tuning, the tuning step may be time consuming That said, this also emphasizes another advantage of SSS, which is its ease of use since there are no hyperparameters to tune, making it suitable as a versatile substitute for Sinkhorn, particularly when the supports are imbalanced. Any acceleration in convergence (empirically) stems solely from SSS's update schedule, which allows each target-block update to incorporate the `latest' information from the refreshed source potential at each iteration. This mechanism is what is precisely captured by our local GS perspective developed in Section \ref{subsec:main:SSS_gs}, distinguishing SSS clearly from Sinkhorn.

\subsubsection{Summary of baselines in our experiments}
We summarize some properties of the baselines that we compare SSS with (in our experiments), in Table \ref{tab:baseline_properties} below. With reference to Table \ref{tab:baseline_properties}, we highlight the rows corresponding to SSS variants in blue. We emphasize that the SSS variants (like Sinkhorn) are the only EOT solvers that are both GPU compatible and do not require hyperparameter tuning. The update mechanisms for the semi-dual methods also follow completely different update paradigms from Sinkhorn-based methods, making the distinction between semi-dual algorithms and SSS clearer. 

\begin{table*}[h]
\centering
\caption{Overview of the algorithms we compare SSS with in our experiments, under $m\leq n$. For each algorithm, we state whether it is (i) GPU compatible; and (ii) a hyperparameter tuning-free method. We report the per-iteration costs, which exclude initialization and residual checks. Here, $b$ is the target minibatch size, $r$ is the Anderson history length, $h$ is the L-BFGS history length, and $q$ is the number of full objective--gradient evaluations required by an L-BFGS step. Note that single-coordinate implementations correspond to $b=1$.}
\label{tab:baseline_properties}
\small
\setlength{\tabcolsep}{4pt}
\renewcommand{\arraystretch}{1.12}

\begin{tabularx}{\textwidth}{
    @{}
    >{\raggedright\arraybackslash}p{3.2cm}
    >{\raggedright\arraybackslash}p{1.55cm}
    >{\raggedright\arraybackslash}p{2.7cm}
    >{\raggedright\arraybackslash}p{5cm}
    >{\raggedright\arraybackslash}X@{}
}
\toprule
\textbf{Algorithm}
& \textbf{Class}
& \makecell[l]{\textbf{Per-iteration}\\\textbf{cost}}
& \textbf{One iteration}
& \textbf{Experiments} \\
\midrule

\rowcolor{blue!7}
SSS\newline
{\scriptsize (GPU: \ding{51}, Tuning-free: \ding{51})}
& Sinkhorn variant
& $O(mb)$
& Update a randomly selected target block, maintain the aggregate,
and refresh the source scaling.
& Section \ref{sec:exp}, Appendix \ref{subsubsec:apx:per-update_computational_scaling}, Appendix \ref{subsubsec:apx:varying_n_m}, Appendix \ref{subsec:app:minibatch_ablation}, Appendix \ref{subsec:apx:comparison_other_solvers}.\\
\midrule
\rowcolor{blue!7}
SSS cyclic\newline
{\scriptsize (GPU: \ding{51}, Tuning-free: \ding{51})}
& Sinkhorn variant
& $O(mb)$
& Apply the SSS block update using a fixed cyclic ordering.
& Section \ref{sec:exp}, Appendix \ref{subsubsec:apx:sensitivity_coordinate_ordering}, Appendix \ref{subsubsec:apx:varying_n_m}, Appendix \ref{subsubsec:app:varying_tau}, Appendix \ref{subsec:app:minibatch_ablation}, Appendix \ref{subsec:apx:comparison_other_solvers}, Appendix \ref{subsec:apx:accelerated_sinkhorn}.\\
\midrule
\rowcolor{blue!7}
SSS shuffling\newline
{\scriptsize (GPU: \ding{51}, Tuning-free: \ding{51})}
& Sinkhorn variant
& $O(mb)$
& Apply the SSS block update, with a new random ordering each epoch.
& Appendix \ref{subsec:apx:comparison_other_solvers}.\\

\midrule
Sinkhorn\newline
{\scriptsize (GPU: \ding{51}, Tuning-free: \ding{51})}
& Sinkhorn scaling
& $O(mn)$
& Perform one full row--column scaling iteration.
& Section \ref{sec:exp}, Appendix \ref{subsubsec:apx:per-update_computational_scaling}, Appendix \ref{subsubsec:apx:varying_n_m}, Appendix \ref{subsubsec:app:varying_tau}, Appendix \ref{subsec:app:minibatch_ablation}, Appendix \ref{subsec:apx:comparison_other_solvers}.\\
\midrule
Greenkhorn\newline
{\scriptsize (GPU: \ding{55}, Tuning-free: \ding{51})}
& Sinkhorn variant
& $O(n)$ worst case
& Select the most violated row or column and update its scaling,
maintaining the marginal sums.
& Section \ref{sec:exp}, Appendix \ref{subsec:apx:comparison_other_solvers}.\\
\midrule
Stochastic-Sinkhorn\newline
{\scriptsize (GPU: \ding{55}, Tuning-free: \ding{51})}
& Sinkhorn variant
& \makecell[l]{$O(n)$ worst case}
& Uniformly sample one of the $m+n$ row or column coordinates
and update its scaling.
& Section \ref{sec:exp}, Appendix \ref{subsec:apx:comparison_other_solvers}.\\
\midrule
SAG\newline
{\scriptsize (GPU: \ding{51}, Tuning-free: \ding{55})}
& Semi-dual
& $O(mb)$
& Compute a minibatch gradient, update the stored gradient
aggregate, and update the $m$-dimensional potential.
& Appendix \ref{subsec:apx:comparison_other_solvers}\\
\midrule
SGD\newline
{\scriptsize (GPU: \ding{51}, Tuning-free: \ding{55})}
& Semi-dual
& $O(mb)$
& Compute a minibatch gradient and update the $m$-dimensional potential.
& Appendix \ref{subsec:apx:comparison_other_solvers}\\
\midrule
Adaptive SK-SOR\newline
{\scriptsize (GPU: \ding{51}, Tuning-free: \ding{55})}
& Accelerated Sinkhorn
& $O(mn)$
& Perform adaptively overrelaxed row and column scaling updates.
& Appendix \ref{subsec:apx:accelerated_sinkhorn}.\\
\midrule
Anderson SK\newline
{\scriptsize (GPU: \ding{51}, Tuning-free: \ding{55})}
& Accelerated Sinkhorn
& $O(mn+mr^2+r^3)$
& Perform a Sinkhorn iteration and mix stored iterates using
a regularized history.
& Appendix \ref{subsec:apx:accelerated_sinkhorn}.\\
\midrule
Semi-dual BFGS\newline
{\scriptsize (GPU: \ding{51}, Tuning-free: \ding{55})}
& Semi-dual
& $O(qmn+hm)$
& Compute a quasi-Newton direction and perform a line search
using full objective--gradient evaluations.
& Appendix \ref{subsec:apx:accelerated_sinkhorn}.\\

\bottomrule
\end{tabularx}
\end{table*}

\clearpage

\subsection{Figures and Tables for Additional Experiments} \label{subsec:apx:figures_and_tables}

\subsubsection{Comparing the per-update computational scaling (Appendix \ref{subsubsec:apx:per-update_computational_scaling})}
\begin{figure}[H]
    \centering
    \includegraphics[width=0.8\textwidth]{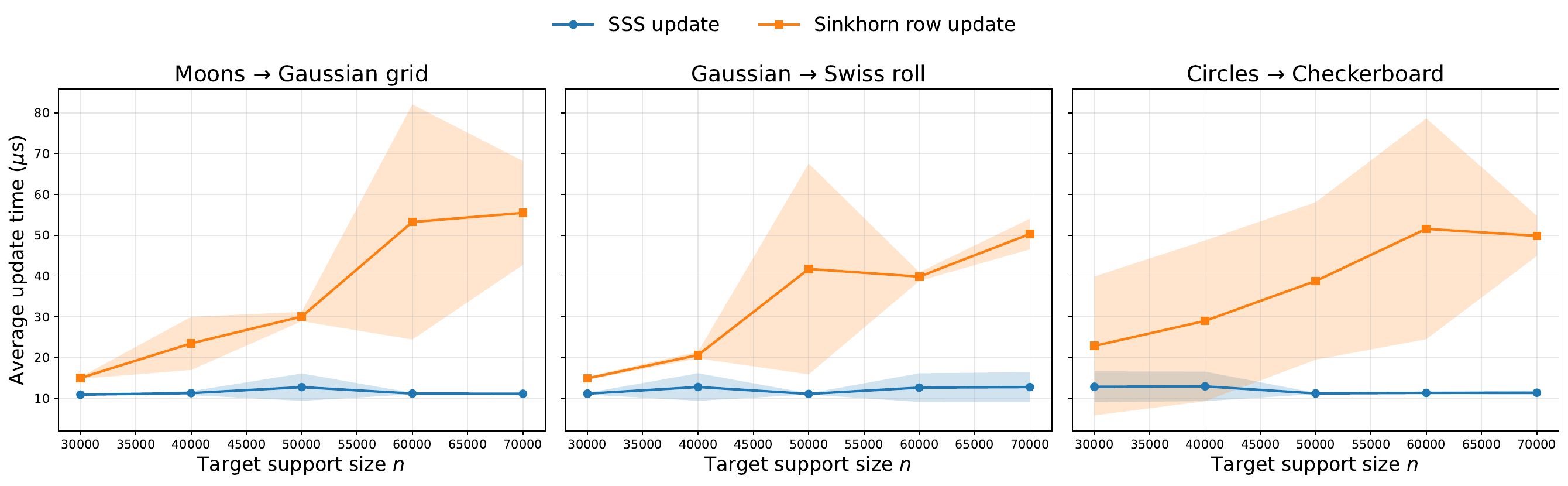}
    \caption{Scaling of update time for SSS and Sinkhorn as $n$ grows, with shaded regions representing s.d.} 
    \label{fig:app:2d_graphs_extra_d}
\end{figure}

\subsubsection{Sensitivity to coordinate ordering (Appendix \ref{subsubsec:apx:sensitivity_coordinate_ordering})}
\begin{figure}[H]
    \centering
    \includegraphics[width=0.9\textwidth]{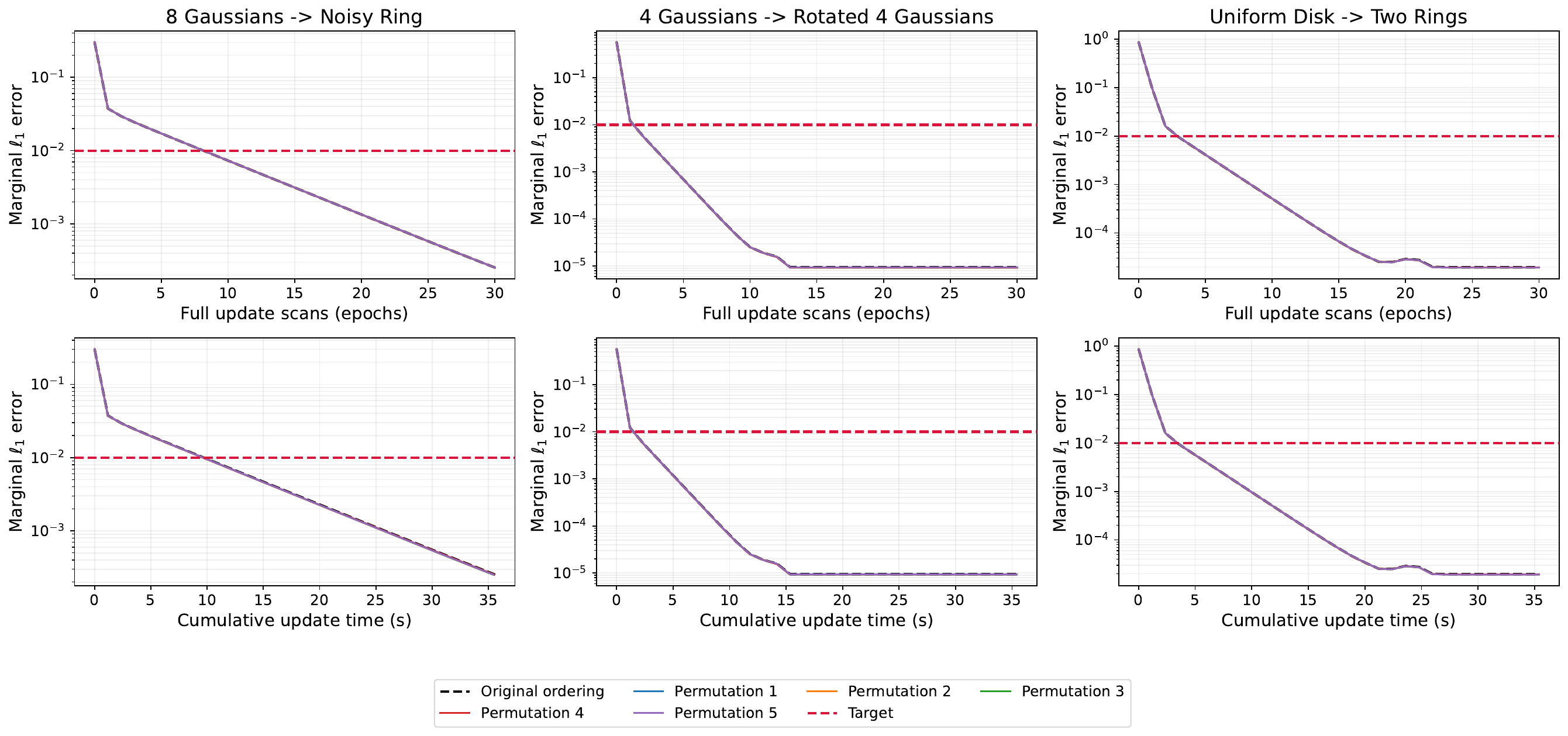}
    \caption{Convergence trajectories of different permutations of SSS cyclic (6 distinct permutations) across different datasets. The horizontal `target' line represents the threshold error $10^{-2}$, which we used as the terminating condition in earlier iterations of our experiment (Section \ref{subsec:exp:sss_minibatch}).} 
    \label{fig:app:coordinate_ordering}
\end{figure}

\begin{table*}[h]
\centering
\caption{Sensitivity of SSS cyclic to different coordinate permutations across the three GPU datasets. We report the mean final $\ell_1$-error with s.d., and the mean epochs for each method to achieve $10^{-2}$ $\ell_1$-error.}
\label{tab:coordinate_ordering}
\begin{tabular}{lccc}
\toprule
Dataset & Final $\ell_1$-error & Mean epochs to target & Update time to target (s) \\
\midrule
8 Gaussians $\to$ Noisy Ring
& $(2.5341 \pm 0.0006)\times 10^{-4}$
& 9
& $10.628 \pm 0.013$ \\
4 Gaussians $\to$ Rotated 4 Gaussians
& $(9.336 \pm 0.049)\times 10^{-6}$
& 2
& $2.3611 \pm 0.0005$ \\
Uniform Disk $\to$ Two Rings
& $(1.9385 \pm 0.0057)\times 10^{-5}$
& 3
& $3.5389 \pm 0.0003$ \\
\bottomrule
\end{tabular}
\end{table*}

\clearpage
\subsubsection{Varying \texorpdfstring{$n/m$}{n/m} (Appendix \ref{subsubsec:apx:varying_n_m})}
\begin{table*}[ht!]
\centering
\caption{The effect of varying $n/m$ on the final error attained by SSS and Sinkhorn baselines. We report the final $\ell_1$-error averaged over 5 runs (with s.d., in parentheses) for varying $n/m$ across different datasets and solvers.}
\label{table:app:additional_experiment:varying_n_CPU}
\begin{tabular}{lccccc}
\toprule
& \multicolumn{5}{c}{Imbalance ratio $n/m$} \\
\cmidrule(lr){2-6}
Method & $10^0$ & $10^1$ & $10^2$ & $10^3$ & $10^4$ \\
\midrule

\multicolumn{6}{c}{\textbf{Moons $\rightarrow$ Gaussian Grid}} \\
\midrule
SSS cyclic & \shortstack{$1.399\times10^{-11}$ \\ {\scriptsize $(2.451\times10^{-11})$}} & \shortstack{$1.034\times10^{-13}$ \\ {\scriptsize $(9.014\times10^{-14})$}} & \shortstack{$1.028\times10^{-16}$ \\ {\scriptsize $(1.132\times10^{-17})$}} & \shortstack{$\mathbf{2.168\times10^{-11}}$ \\ {\scriptsize $(4.065\times10^{-11})$}} & \shortstack{$\mathbf{4.938\times10^{-2}}$ \\ {\scriptsize $(7.157\times10^{-3})$}} \\
SSS & \shortstack{$8.804\times10^{-12}$ \\ {\scriptsize $(1.842\times10^{-11})$}} & \shortstack{$\mathbf{1.121\times10^{-16}}$ \\ {\scriptsize $(3.802\times10^{-17})$}} & \shortstack{$\mathbf{9.550\times10^{-17}}$ \\ {\scriptsize $(1.824\times10^{-17})$}} & \shortstack{$3.156\times10^{-6}$ \\ {\scriptsize $(4.305\times10^{-6})$}} & \shortstack{$1.941\times10^{-1}$ \\ {\scriptsize $(9.428\times10^{-3})$}} \\
Sinkhorn & \shortstack{$2.442\times10^{-16}$ \\ {\scriptsize $(2.207\times10^{-16})$}} & \shortstack{$2.155\times10^{-16}$ \\ {\scriptsize $(4.075\times10^{-17})$}} & \shortstack{$3.315\times10^{-16}$ \\ {\scriptsize $(4.010\times10^{-17})$}} & \shortstack{$8.746\times10^{-4}$ \\ {\scriptsize $(6.684\times10^{-4})$}} & \shortstack{$3.112\times10^{-1}$ \\ {\scriptsize $(1.323\times10^{-2})$}} \\
Stochastic Sinkhorn & \shortstack{$6.068\times10^{-11}$ \\ {\scriptsize $(1.357\times10^{-10})$}} & \shortstack{$2.047\times10^{-16}$ \\ {\scriptsize $(4.120\times10^{-17})$}} & \shortstack{$2.973\times10^{-13}$ \\ {\scriptsize $(4.734\times10^{-13})$}} & \shortstack{$2.627\times10^{-2}$ \\ {\scriptsize $(9.769\times10^{-3})$}} & \shortstack{$3.853\times10^{-1}$ \\ {\scriptsize $(3.126\times10^{-2})$}} \\
Greenkhorn & \shortstack{$\mathbf{2.359\times10^{-16}}$ \\ {\scriptsize $(3.538\times10^{-17})$}} & \shortstack{$8.282\times10^{-16}$ \\ {\scriptsize $(2.958\times10^{-17})$}} & \shortstack{$6.847\times10^{-3}$ \\ {\scriptsize $(3.778\times10^{-3})$}} & \shortstack{$5.850\times10^{-1}$ \\ {\scriptsize $(1.655\times10^{-2})$}} & \shortstack{$6.223\times10^{-1}$ \\ {\scriptsize $(1.717\times10^{-2})$}} \\

\midrule
\multicolumn{6}{c}{\textbf{Gaussian $\rightarrow$ Swiss Roll}} \\
\midrule
SSS cyclic & \shortstack{$2.895\times10^{-7}$ \\ {\scriptsize $(6.473\times10^{-7})$}} & \shortstack{$5.380\times10^{-13}$ \\ {\scriptsize $(7.046\times10^{-13})$}} & \shortstack{$1.175\times10^{-13}$ \\ {\scriptsize $(2.548\times10^{-13})$}} & \shortstack{$\mathbf{1.883\times10^{-6}}$ \\ {\scriptsize $(3.625\times10^{-6})$}} & \shortstack{$\mathbf{4.721\times10^{-2}}$ \\ {\scriptsize $(2.673\times10^{-2})$}} \\
SSS & \shortstack{$2.950\times10^{-7}$ \\ {\scriptsize $(6.596\times10^{-7})$}} & \shortstack{$1.542\times10^{-13}$ \\ {\scriptsize $(3.446\times10^{-13})$}} & \shortstack{$\mathbf{5.853\times10^{-14}}$ \\ {\scriptsize $(1.307\times10^{-13})$}} & \shortstack{$3.869\times10^{-4}$ \\ {\scriptsize $(5.838\times10^{-4})$}} & \shortstack{$1.158\times10^{-1}$ \\ {\scriptsize $(6.772\times10^{-2})$}} \\
Sinkhorn & \shortstack{$6.846\times10^{-7}$ \\ {\scriptsize $(1.531\times10^{-6})$}} & \shortstack{$2.030\times10^{-16}$ \\ {\scriptsize $(3.424\times10^{-17})$}} & \shortstack{$9.146\times10^{-13}$ \\ {\scriptsize $(2.019\times10^{-12})$}} & \shortstack{$5.596\times10^{-3}$ \\ {\scriptsize $(4.688\times10^{-3})$}} & \shortstack{$1.899\times10^{-1}$ \\ {\scriptsize $(1.353\times10^{-1})$}} \\
Stochastic Sinkhorn & \shortstack{$1.428\times10^{-6}$ \\ {\scriptsize $(3.193\times10^{-6})$}} & \shortstack{$\mathbf{1.943\times10^{-16}}$ \\ {\scriptsize $(2.941\times10^{-17})$}} & \shortstack{$2.230\times10^{-7}$ \\ {\scriptsize $(4.619\times10^{-7})$}} & \shortstack{$3.328\times10^{-2}$ \\ {\scriptsize $(1.805\times10^{-2})$}} & \shortstack{$2.769\times10^{-1}$ \\ {\scriptsize $(1.909\times10^{-1})$}} \\
Greenkhorn & \shortstack{$\mathbf{2.909\times10^{-8}}$ \\ {\scriptsize $(6.505\times10^{-8})$}} & \shortstack{$7.824\times10^{-16}$ \\ {\scriptsize $(5.913\times10^{-17})$}} & \shortstack{$1.932\times10^{-2}$ \\ {\scriptsize $(1.755\times10^{-2})$}} & \shortstack{$8.281\times10^{-1}$ \\ {\scriptsize $(1.759\times10^{-1})$}} & \shortstack{$8.900\times10^{-1}$ \\ {\scriptsize $(1.855\times10^{-1})$}} \\

\midrule
\multicolumn{6}{c}{\textbf{Circles $\rightarrow$ Checkerboard}} \\
\midrule
SSS cyclic & \shortstack{$\mathbf{2.643\times10^{-9}}$ \\ {\scriptsize $(5.891\times10^{-9})$}} & \shortstack{$7.019\times10^{-14}$ \\ {\scriptsize $(9.986\times10^{-14})$}} & \shortstack{$1.507\times10^{-15}$ \\ {\scriptsize $(9.459\times10^{-16})$}} & \shortstack{$\mathbf{1.268\times10^{-7}}$ \\ {\scriptsize $(1.822\times10^{-7})$}} & \shortstack{$\mathbf{2.116\times10^{-2}}$ \\ {\scriptsize $(8.750\times10^{-3})$}} \\
SSS & \shortstack{$6.963\times10^{-9}$ \\ {\scriptsize $(1.551\times10^{-8})$}} & \shortstack{$\mathbf{5.777\times10^{-16}}$ \\ {\scriptsize $(1.083\times10^{-15})$}} & \shortstack{$\mathbf{9.892\times10^{-17}}$ \\ {\scriptsize $(1.755\times10^{-17})$}} & \shortstack{$7.427\times10^{-5}$ \\ {\scriptsize $(7.048\times10^{-5})$}} & \shortstack{$6.280\times10^{-2}$ \\ {\scriptsize $(1.620\times10^{-2})$}} \\
Sinkhorn & \shortstack{$2.390\times10^{-7}$ \\ {\scriptsize $(5.345\times10^{-7})$}} & \shortstack{$1.921\times10^{-12}$ \\ {\scriptsize $(4.296\times10^{-12})$}} & \shortstack{$1.557\times10^{-14}$ \\ {\scriptsize $(2.968\times10^{-14})$}} & \shortstack{$2.224\times10^{-3}$ \\ {\scriptsize $(1.628\times10^{-3})$}} & \shortstack{$1.198\times10^{-1}$ \\ {\scriptsize $(1.168\times10^{-2})$}} \\
Stochastic Sinkhorn & \shortstack{$1.664\times10^{-6}$ \\ {\scriptsize $(3.721\times10^{-6})$}} & \shortstack{$1.520\times10^{-8}$ \\ {\scriptsize $(3.400\times10^{-8})$}} & \shortstack{$2.346\times10^{-8}$ \\ {\scriptsize $(3.418\times10^{-8})$}} & \shortstack{$1.596\times10^{-2}$ \\ {\scriptsize $(8.997\times10^{-3})$}} & \shortstack{$2.539\times10^{-1}$ \\ {\scriptsize $(2.973\times10^{-2})$}} \\
Greenkhorn & \shortstack{$1.329\times10^{-7}$ \\ {\scriptsize $(2.972\times10^{-7})$}} & \shortstack{$8.417\times10^{-16}$ \\ {\scriptsize $(4.023\times10^{-17})$}} & \shortstack{$4.517\times10^{-3}$ \\ {\scriptsize $(1.842\times10^{-3})$}} & \shortstack{$8.681\times10^{-1}$ \\ {\scriptsize $(2.442\times10^{-2})$}} & \shortstack{$9.317\times10^{-1}$ \\ {\scriptsize $(2.082\times10^{-2})$}} \\

\bottomrule
\end{tabular}
\end{table*}
\clearpage


\begin{table*}[t!]
\subsubsection{Varying \texorpdfstring{$\tau$}{tau} (Appendix \ref{subsubsec:app:varying_tau})}
\centering
\caption{The effect of varying $\tau$ on the convergence of SSS variants and Sinkhorn. A dash indicates that the threshold error $\ell_1$-error of $10^{-2}$ was not reached within the allocated budget. A dash in target time indicates that not all trials reached the target time while a dash in final error indicates a nonfinite error in at least one trial. Note that one native SSS update involves processing a target block, whereas one native Sinkhorn update is a full row-column iteration.}
\label{tab:gpu_varying_tau}
\footnotesize
\setlength{\tabcolsep}{4pt}
\renewcommand{\arraystretch}{1.05}

\begin{tabular}{lllcccc}
\toprule
\textbf{Dataset}
& $\boldsymbol{\tau}$
& \textbf{Method}
& \textbf{Reached}
& \makecell{\textbf{Final}\\\textbf{$\ell_1$-error}}
& \makecell{\textbf{Update time}\\\textbf{to target (s)}}
& \makecell{\textbf{Time per native}\\\textbf{update (ms)}} \\
\midrule

\multirow{15}{*}{\shortstack[l]{8 Gaussians\\$\rightarrow$ Noisy Ring}}
& \multirow{3}{*}{$0.1$}
& SSS & $3/3$ & $\mathbf{7.504\times10^{-3}}$
& $\boldsymbol{1.195\pm0.0116}$
& $\boldsymbol{2.172\pm0.0211}$ \\
& & Log SSS & $3/3$ & $\mathbf{7.504\times10^{-3}}$
& $2.209\pm0.113$
& $4.016\pm0.205$ \\
& & Log Sinkhorn & $3/3$ & $9.757\times10^{-3}$
& $4.797\pm0.00448$
& $299.79\pm0.280$ \\

\cmidrule(lr){2-7}
& \multirow{3}{*}{$0.05$}
& SSS & $3/3$ & $\mathbf{9.085\times10^{-3}}$
& $\boldsymbol{2.130\pm0.00187}$
& $\boldsymbol{2.152\pm0.00189}$ \\
& & Log SSS & $3/3$ & $\mathbf{9.085\times10^{-3}}$
& $3.857\pm0.000641$
& $3.896\pm0.000647$ \\
& & Log Sinkhorn & $3/3$ & $9.799\times10^{-3}$
& $9.891\pm0.00147$
& $299.72\pm0.0447$ \\

\cmidrule(lr){2-7}
& \multirow{3}{*}{$0.01$}
& SSS & $3/3$ & $9.829\times10^{-3}$
& $\boldsymbol{10.285\pm0.204}$
& $\boldsymbol{2.175\pm0.0432}$ \\
& & Log SSS & $3/3$ & $\mathbf{9.753\times10^{-3}}$
& $18.425\pm0.00122$
& $3.895\pm0.000258$ \\
& & Log Sinkhorn & $0/3$ & $2.701\times10^{-2}$
& ---
& $299.74\pm0.0304$ \\

\cmidrule(lr){2-7}
& \multirow{3}{*}{$0.005$}
& SSS & $0/3$ & ---
& ---
& $\boldsymbol{2.151\pm0.000577}$ \\
& & Log SSS & $0/3$ & $\mathbf{1.763\times10^{-2}}$
& ---
& $3.897\pm0.000283$ \\
& & Log Sinkhorn & $0/3$ & $3.604\times10^{-2}$
& ---
& $299.80\pm0.0106$ \\

\cmidrule(lr){2-7}
& \multirow{3}{*}{$0.001$}
& SSS & $0/3$ & ---
& --- & --- \\
& & Log SSS & $0/3$ & $\mathbf{4.036\times10^{-2}}$
& ---
& $\boldsymbol{3.898\pm0.000448}$ \\
& & Log Sinkhorn & $0/3$ & $6.445\times10^{-2}$
& ---
& $300.01\pm0.254$ \\

\midrule
\multirow{15}{*}{\shortstack[l]{4 Gaussians\\$\rightarrow$ Rotated\\4 Gaussians}}
& \multirow{3}{*}{$0.1$}
& SSS & $3/3$ & $\mathbf{6.189\times10^{-3}}$
& $\boldsymbol{0.237\pm6.47\times10^{-5}}$
& $\boldsymbol{2.150\pm0.000588}$ \\
& & Log SSS & $3/3$ & $\mathbf{6.189\times10^{-3}}$
& $0.428\pm0.000112$
& $3.895\pm0.00102$ \\
& & Log Sinkhorn & $3/3$ & $7.095\times10^{-3}$
& $0.899\pm0.000278$
& $299.71\pm0.0926$ \\

\cmidrule(lr){2-7}
& \multirow{3}{*}{$0.05$}
& SSS & $3/3$ & $\mathbf{6.655\times10^{-3}}$
& $\boldsymbol{0.473\pm6.46\times10^{-5}}$
& $\boldsymbol{2.150\pm0.000294}$ \\
& & Log SSS & $3/3$ & $\mathbf{6.655\times10^{-3}}$
& $0.857\pm0.000231$
& $3.895\pm0.00105$ \\
& & Log Sinkhorn & $3/3$ & $8.678\times10^{-3}$
& $1.798\pm0.000261$
& $299.68\pm0.0435$ \\

\cmidrule(lr){2-7}
& \multirow{3}{*}{$0.01$}
& SSS & $3/3$ & $9.107\times10^{-3}$
& $\boldsymbol{2.366\pm0.00144}$
& $\boldsymbol{2.151\pm0.00131}$ \\
& & Log SSS & $3/3$ & $\mathbf{9.105\times10^{-3}}$
& $4.286\pm0.000306$
& $3.896\pm0.000278$ \\
& & Log Sinkhorn & $3/3$ & $9.663\times10^{-3}$
& $10.792\pm0.000351$
& $299.77\pm0.00974$ \\

\cmidrule(lr){2-7}
& \multirow{3}{*}{$0.005$}
& SSS & $0/3$ & ---
& ---
& $\boldsymbol{2.152\pm0.000407}$ \\
& & Log SSS & $3/3$ & $\mathbf{9.606\times10^{-3}}$
& $\boldsymbol{8.714\pm0.247}$
& $3.896\pm0.000153$ \\
& & Log Sinkhorn & $0/3$ & $1.725\times10^{-2}$
& ---
& $299.72\pm0.00679$ \\

\cmidrule(lr){2-7}
& \multirow{3}{*}{$0.001$}
& SSS & $0/3$ & ---
& --- & --- \\
& & Log SSS & $0/3$ & $\mathbf{2.155\times10^{-2}}$
& ---
& $\boldsymbol{3.896\pm6.72\times10^{-5}}$ \\
& & Log Sinkhorn & $0/3$ & $5.392\times10^{-2}$
& ---
& $299.81\pm0.0251$ \\

\midrule
\multirow{15}{*}{\shortstack[l]{Uniform Disk\\$\rightarrow$ Two Rings}}
& \multirow{3}{*}{$0.1$}
& SSS & $3/3$ & $\mathbf{6.073\times10^{-3}}$
& $\boldsymbol{0.473\pm5.30\times10^{-5}}$
& $\boldsymbol{2.149\pm0.000241}$ \\
& & Log SSS & $3/3$ & $\mathbf{6.073\times10^{-3}}$
& $0.857\pm6.37\times10^{-5}$
& $3.896\pm0.000290$ \\
& & Log Sinkhorn & $3/3$ & $8.307\times10^{-3}$
& $1.799\pm0.000272$
& $299.76\pm0.0453$ \\

\cmidrule(lr){2-7}
& \multirow{3}{*}{$0.05$}
& SSS & $3/3$ & $\mathbf{9.240\times10^{-3}}$
& $\boldsymbol{0.709\pm0.000138}$
& $\boldsymbol{2.149\pm0.000418}$ \\
& & Log SSS & $3/3$ & $\mathbf{9.240\times10^{-3}}$
& $1.286\pm0.000133$
& $3.896\pm0.000402$ \\
& & Log Sinkhorn & $3/3$ & $9.920\times10^{-3}$
& $3.296\pm0.000304$
& $299.67\pm0.0276$ \\

\cmidrule(lr){2-7}
& \multirow{3}{*}{$0.01$}
& SSS & $3/3$ & $9.794\times10^{-3}$
& $\boldsymbol{3.547\pm0.000211}$
& $\boldsymbol{2.150\pm0.000128}$ \\
& & Log SSS & $3/3$ & $\mathbf{9.628\times10^{-3}}$
& $6.428\pm0.000205$
& $3.896\pm0.000124$ \\
& & Log Sinkhorn & $0/3$ & $1.194\times10^{-2}$
& ---
& $299.68\pm0.0355$ \\

\cmidrule(lr){2-7}
& \multirow{3}{*}{$0.005$}
& SSS & $0/3$ & ---
& ---
& $\boldsymbol{2.150\pm0.000272}$ \\
& & Log SSS & $3/3$ & $\mathbf{9.612\times10^{-3}}$
& $\boldsymbol{12.856\pm0.000689}$
& $3.896\pm0.000209$ \\
& & Log Sinkhorn & $0/3$ & $3.118\times10^{-2}$
& ---
& $299.73\pm0.0346$ \\

\cmidrule(lr){2-7}
& \multirow{3}{*}{$0.001$}
& SSS & $0/3$ & ---
& --- & --- \\
& & Log SSS & $0/3$ & $\mathbf{5.687\times10^{-2}}$
& ---
& $\boldsymbol{3.896\pm0.000157}$ \\
& & Log Sinkhorn & $0/3$ & $4.268\times10^{-1}$
& ---
& $299.76\pm0.0197$ \\

\bottomrule
\end{tabular}
\end{table*}

\clearpage
\begin{figure}[H]
    \centering
    \includegraphics[width=0.95\textwidth]{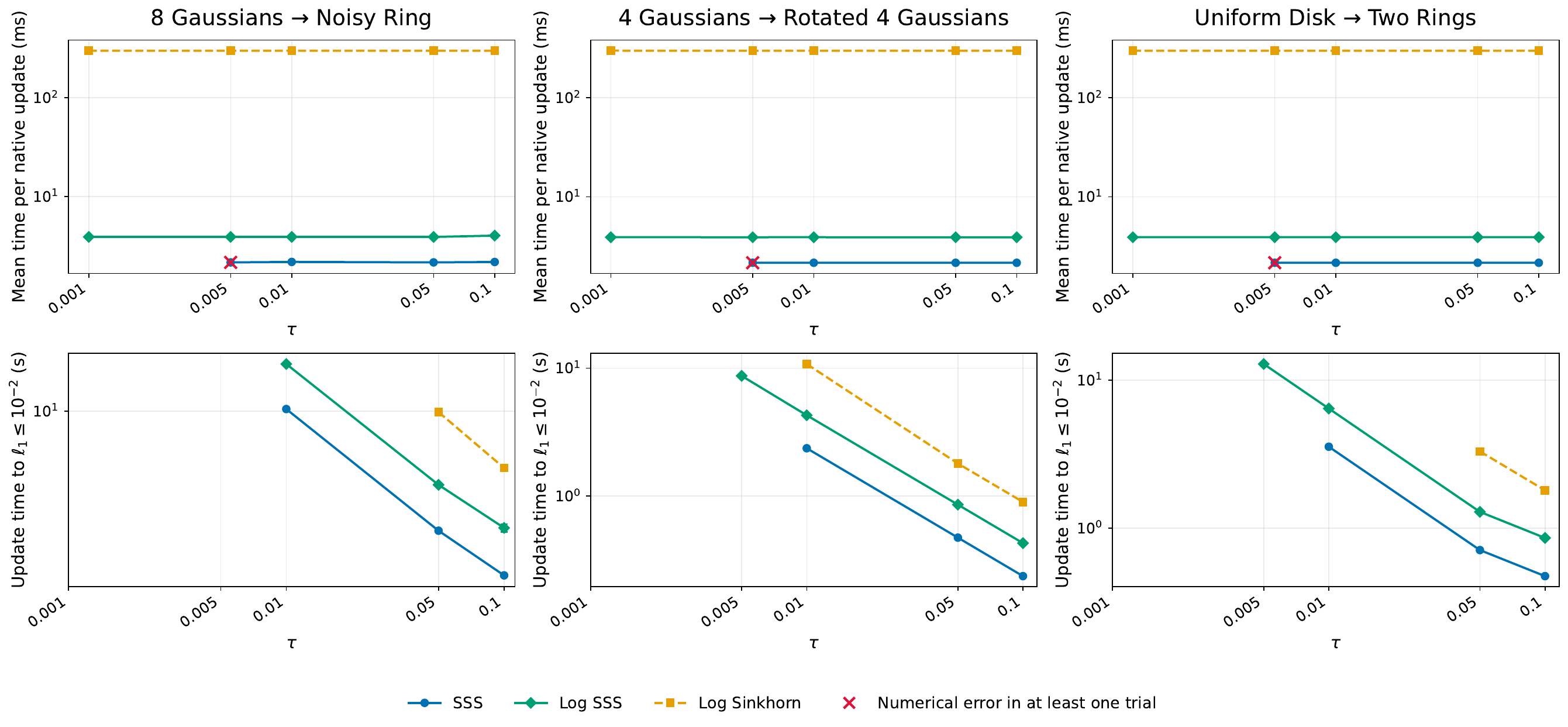}
    \caption{Variation in update time and time taken to reach threshold error as $\tau$ increases.} 
    \label{fig:app:varying_tau}
\end{figure}
\clearpage

\begin{table*}[h]
\subsubsection{Minibatch ablation (Appendix \ref{subsec:app:minibatch_ablation})}
\centering
\caption{Investigating the effect of $b$ on the time to reach $\ell_1\leq10^{-2}$, final $\ell_1$-error, and kernel passes across batch sizes $b$. Results are averaged over 5 runs (s.d. in parentheses), across different datasets and solvers.} 
\label{table:app:minibatch_ablation}
\setlength{\tabcolsep}{2.5pt}
\begin{tabular}{c ccc ccc ccc}
\toprule
& \multicolumn{3}{c}{SSS} & \multicolumn{3}{c}{SSS cyclic} & \multicolumn{3}{c}{Sinkhorn} \\
\cmidrule(lr){2-4}\cmidrule(lr){5-7}\cmidrule(lr){8-10}
$b$ & Time (s) & Final error & Passes & Time (s) & Final error & Passes & Time (s) & Final error & Passes \\
\midrule

\multicolumn{10}{c}{\textbf{4 Gaussians $\rightarrow$ Rotated 4 Gaussians}} \\
\midrule
1024 & \shortstack{$9.056$ \\ {\scriptsize $(0.139)$}} & \shortstack{$7.615\times10^{-3}$ \\ {\scriptsize $(7.478\times10^{-4})$}} & $5.0$ & \shortstack{$3.712$ \\ {\scriptsize $(0.197)$}} & \shortstack{$5.593\times10^{-3}$ \\ {\scriptsize $(1.724\times10^{-5})$}} & $2$ & \shortstack{$4.716$ \\ {\scriptsize $(0.241)$}} & \shortstack{$9.737\times10^{-3}$ \\ {\scriptsize $(0)$}} & $4$ \\
2048 & \shortstack{$6.425$ \\ {\scriptsize $(2.877\times10^{-3})$}} & \shortstack{$7.997\times10^{-3}$ \\ {\scriptsize $(1.125\times10^{-3})$}} & $5.0$ & \shortstack{$2.571$ \\ {\scriptsize $(1.539\times10^{-3})$}} & \shortstack{$5.617\times10^{-3}$ \\ {\scriptsize $(1.697\times10^{-5})$}} & $2$ & \shortstack{$4.623$ \\ {\scriptsize $(3.096\times10^{-4})$}} & \shortstack{$9.737\times10^{-3}$ \\ {\scriptsize $(0)$}} & $4$ \\
4096 & \shortstack{$6.129$ \\ {\scriptsize $(1.212\times10^{-3})$}} & \shortstack{$7.578\times10^{-3}$ \\ {\scriptsize $(1.245\times10^{-3})$}} & $5.0$ & \shortstack{$2.452$ \\ {\scriptsize $(7.491\times10^{-4})$}} & \shortstack{$5.605\times10^{-3}$ \\ {\scriptsize $(2.259\times10^{-5})$}} & $2$ & \shortstack{$4.535$ \\ {\scriptsize $(8.457\times10^{-4})$}} & \shortstack{$9.737\times10^{-3}$ \\ {\scriptsize $(0)$}} & $4$ \\
8192 & \shortstack{$6.203$ \\ {\scriptsize $(0.534)$}} & \shortstack{$7.278\times10^{-3}$ \\ {\scriptsize $(1.395\times10^{-3})$}} & $5.2$ & \shortstack{$2.386$ \\ {\scriptsize $(1.490\times10^{-4})$}} & \shortstack{$5.608\times10^{-3}$ \\ {\scriptsize $(1.883\times10^{-5})$}} & $2$ & \shortstack{$4.467$ \\ {\scriptsize $(1.663\times10^{-4})$}} & \shortstack{$9.737\times10^{-3}$ \\ {\scriptsize $(0)$}} & $4$ \\
16384 & \shortstack{$5.908$ \\ {\scriptsize $(2.734\times10^{-3})$}} & \shortstack{$7.604\times10^{-3}$ \\ {\scriptsize $(1.653\times10^{-3})$}} & $5.0$ & \shortstack{$2.364$ \\ {\scriptsize $(1.828\times10^{-4})$}} & \shortstack{$5.630\times10^{-3}$ \\ {\scriptsize $(1.434\times10^{-5})$}} & $2$ & \shortstack{$4.417$ \\ {\scriptsize $(1.902\times10^{-4})$}} & \shortstack{$9.737\times10^{-3}$ \\ {\scriptsize $(0)$}} & $4$ \\
32768 & \shortstack{$5.338$ \\ {\scriptsize $(1.042)$}} & \shortstack{$6.909\times10^{-3}$ \\ {\scriptsize $(2.455\times10^{-3})$}} & $4.6$ & \shortstack{$2.320$ \\ {\scriptsize $(2.061\times10^{-4})$}} & \shortstack{$5.633\times10^{-3}$ \\ {\scriptsize $(1.131\times10^{-5})$}} & $2$ & \shortstack{$4.366$ \\ {\scriptsize $(1.098\times10^{-4})$}} & \shortstack{$9.737\times10^{-3}$ \\ {\scriptsize $(0)$}} & $4$ \\
65536 & \shortstack{$5.314$ \\ {\scriptsize $(0.631)$}} & \shortstack{$4.752\times10^{-3}$ \\ {\scriptsize $(7.679\times10^{-4})$}} & $4.6$ & \shortstack{$2.310$ \\ {\scriptsize $(3.185\times10^{-4})$}} & \shortstack{$5.682\times10^{-3}$ \\ {\scriptsize $(9.777\times10^{-6})$}} & $2$ & \shortstack{$4.347$ \\ {\scriptsize $(4.673\times10^{-4})$}} & \shortstack{$9.738\times10^{-3}$ \\ {\scriptsize $(0)$}} & $4$ \\

\midrule
\multicolumn{10}{c}{\textbf{8 Gaussians $\rightarrow$ Noisy Ring}} \\
\midrule
1024 & \shortstack{$31.562$ \\ {\scriptsize $(0.822)$}} & \shortstack{$9.498\times10^{-3}$ \\ {\scriptsize $(3.823\times10^{-5})$}} & $17.0$ & \shortstack{$17.212$ \\ {\scriptsize $(0.165)$}} & \shortstack{$8.641\times10^{-3}$ \\ {\scriptsize $(2.039\times10^{-6})$}} & $9$ & \shortstack{$44.081$ \\ {\scriptsize $(10.405)$}} & \shortstack{$9.758\times10^{-3}$ \\ {\scriptsize $(0)$}} & $32$ \\
2048 & \shortstack{$21.813$ \\ {\scriptsize $(0.040)$}} & \shortstack{$9.479\times10^{-3}$ \\ {\scriptsize $(2.942\times10^{-5})$}} & $17.0$ & \shortstack{$11.545$ \\ {\scriptsize $(0.019)$}} & \shortstack{$8.645\times10^{-3}$ \\ {\scriptsize $(3.101\times10^{-6})$}} & $9$ & \shortstack{$37.031$ \\ {\scriptsize $(0.007)$}} & \shortstack{$9.758\times10^{-3}$ \\ {\scriptsize $(0)$}} & $32$ \\
4096 & \shortstack{$20.889$ \\ {\scriptsize $(3.715\times10^{-3})$}} & \shortstack{$9.549\times10^{-3}$ \\ {\scriptsize $(5.071\times10^{-5})$}} & $17.0$ & \shortstack{$11.060$ \\ {\scriptsize $(2.006\times10^{-3})$}} & \shortstack{$8.647\times10^{-3}$ \\ {\scriptsize $(2.052\times10^{-6})$}} & $9$ & \shortstack{$36.317$ \\ {\scriptsize $(0.175)$}} & \shortstack{$9.758\times10^{-3}$ \\ {\scriptsize $(0)$}} & $32$ \\
8192 & \shortstack{$20.290$ \\ {\scriptsize $(6.431\times10^{-3})$}} & \shortstack{$9.571\times10^{-3}$ \\ {\scriptsize $(9.472\times10^{-5})$}} & $17.0$ & \shortstack{$10.742$ \\ {\scriptsize $(2.292\times10^{-4})$}} & \shortstack{$8.658\times10^{-3}$ \\ {\scriptsize $(5.536\times10^{-7})$}} & $9$ & \shortstack{$35.721$ \\ {\scriptsize $(5.313\times10^{-4})$}} & \shortstack{$9.757\times10^{-3}$ \\ {\scriptsize $(0)$}} & $32$ \\
16384 & \shortstack{$20.103$ \\ {\scriptsize $(7.528\times10^{-3})$}} & \shortstack{$9.538\times10^{-3}$ \\ {\scriptsize $(1.356\times10^{-4})$}} & $17.0$ & \shortstack{$10.643$ \\ {\scriptsize $(3.506\times10^{-4})$}} & \shortstack{$8.681\times10^{-3}$ \\ {\scriptsize $(2.375\times10^{-6})$}} & $9$ & \shortstack{$35.332$ \\ {\scriptsize $(4.914\times10^{-3})$}} & \shortstack{$9.758\times10^{-3}$ \\ {\scriptsize $(0)$}} & $32$ \\
32768 & \shortstack{$19.745$ \\ {\scriptsize $(0.028)$}} & \shortstack{$9.443\times10^{-3}$ \\ {\scriptsize $(2.388\times10^{-4})$}} & $17.0$ & \shortstack{$10.440$ \\ {\scriptsize $(4.104\times10^{-4})$}} & \shortstack{$8.726\times10^{-3}$ \\ {\scriptsize $(1.224\times10^{-6})$}} & $9$ & \shortstack{$34.926$ \\ {\scriptsize $(8.779\times10^{-3})$}} & \shortstack{$9.758\times10^{-3}$ \\ {\scriptsize $(0)$}} & $32$ \\
65536 & \shortstack{$19.407$ \\ {\scriptsize $(0.532)$}} & \shortstack{$9.728\times10^{-3}$ \\ {\scriptsize $(1.734\times10^{-4})$}} & $16.8$ & \shortstack{$10.391$ \\ {\scriptsize $(6.642\times10^{-4})$}} & \shortstack{$8.813\times10^{-3}$ \\ {\scriptsize $(2.449\times10^{-6})$}} & $9$ & \shortstack{$34.788$ \\ {\scriptsize $(4.705\times10^{-3})$}} & \shortstack{$9.758\times10^{-3}$ \\ {\scriptsize $(0)$}} & $32$ \\

\midrule
\multicolumn{10}{c}{\textbf{Uniform Disk $\rightarrow$ Two Rings}} \\
\midrule
1024 & \shortstack{$12.933$ \\ {\scriptsize $(0.338)$}} & \shortstack{$8.522\times10^{-3}$ \\ {\scriptsize $(3.005\times10^{-4})$}} & $7.0$ & \shortstack{$5.543$ \\ {\scriptsize $(0.280)$}} & \shortstack{$9.482\times10^{-3}$ \\ {\scriptsize $(8.882\times10^{-6})$}} & $3$ & \shortstack{$14.156$ \\ {\scriptsize $(0.254)$}} & \shortstack{$8.735\times10^{-3}$ \\ {\scriptsize $(0)$}} & $12$ \\
2048 & \shortstack{$8.990$ \\ {\scriptsize $(0.025)$}} & \shortstack{$8.960\times10^{-3}$ \\ {\scriptsize $(4.750\times10^{-4})$}} & $7.0$ & \shortstack{$3.846$ \\ {\scriptsize $(0.011)$}} & \shortstack{$9.486\times10^{-3}$ \\ {\scriptsize $(1.231\times10^{-5})$}} & $3$ & \shortstack{$13.903$ \\ {\scriptsize $(1.869\times10^{-3})$}} & \shortstack{$8.735\times10^{-3}$ \\ {\scriptsize $(0)$}} & $12$ \\
4096 & \shortstack{$8.609$ \\ {\scriptsize $(2.006\times10^{-3})$}} & \shortstack{$8.742\times10^{-3}$ \\ {\scriptsize $(6.149\times10^{-4})$}} & $7.0$ & \shortstack{$3.690$ \\ {\scriptsize $(8.265\times10^{-4})$}} & \shortstack{$9.491\times10^{-3}$ \\ {\scriptsize $(6.958\times10^{-6})$}} & $3$ & \shortstack{$13.599$ \\ {\scriptsize $(2.162\times10^{-3})$}} & \shortstack{$8.735\times10^{-3}$ \\ {\scriptsize $(0)$}} & $12$ \\
8192 & \shortstack{$8.592$ \\ {\scriptsize $(0.529)$}} & \shortstack{$8.304\times10^{-3}$ \\ {\scriptsize $(1.226\times10^{-3})$}} & $7.2$ & \shortstack{$3.581$ \\ {\scriptsize $(2.384\times10^{-4})$}} & \shortstack{$9.501\times10^{-3}$ \\ {\scriptsize $(1.440\times10^{-5})$}} & $3$ & \shortstack{$13.399$ \\ {\scriptsize $(3.353\times10^{-4})$}} & \shortstack{$8.735\times10^{-3}$ \\ {\scriptsize $(0)$}} & $12$ \\
16384 & \shortstack{$8.512$ \\ {\scriptsize $(0.529)$}} & \shortstack{$8.256\times10^{-3}$ \\ {\scriptsize $(7.541\times10^{-4})$}} & $7.2$ & \shortstack{$3.548$ \\ {\scriptsize $(3.961\times10^{-4})$}} & \shortstack{$9.513\times10^{-3}$ \\ {\scriptsize $(1.804\times10^{-5})$}} & $3$ & \shortstack{$13.246$ \\ {\scriptsize $(5.871\times10^{-4})$}} & \shortstack{$8.735\times10^{-3}$ \\ {\scriptsize $(0)$}} & $12$ \\
32768 & \shortstack{$7.659$ \\ {\scriptsize $(1.041)$}} & \shortstack{$8.588\times10^{-3}$ \\ {\scriptsize $(1.280\times10^{-3})$}} & $6.6$ & \shortstack{$3.480$ \\ {\scriptsize $(1.644\times10^{-4})$}} & \shortstack{$9.550\times10^{-3}$ \\ {\scriptsize $(2.706\times10^{-5})$}} & $3$ & \shortstack{$13.096$ \\ {\scriptsize $(4.412\times10^{-4})$}} & \shortstack{$8.735\times10^{-3}$ \\ {\scriptsize $(0)$}} & $12$ \\
65536 & \shortstack{$7.623$ \\ {\scriptsize $(0.637)$}} & \shortstack{$9.007\times10^{-3}$ \\ {\scriptsize $(8.198\times10^{-4})$}} & $6.6$ & \shortstack{$3.464$ \\ {\scriptsize $(2.280\times10^{-4})$}} & \shortstack{$9.629\times10^{-3}$ \\ {\scriptsize $(6.252\times10^{-6})$}} & $3$ & \shortstack{$13.039$ \\ {\scriptsize $(1.130\times10^{-3})$}} & \shortstack{$8.735\times10^{-3}$ \\ {\scriptsize $(0)$}} & $12$ \\
\bottomrule
\end{tabular}
\end{table*}

\clearpage

\subsubsection{Comparison with semi-dual methods (Appendix \ref{subsec:apx:accelerated_sinkhorn})}
\begin{table}[ht!]
\centering
\caption{Comparison with semi-dual methods on CPU. We report the final $\ell_1$ error and time measurements across solvers and datasets, averaged over 3 runs for each dataset.}
\label{tab:app:other_solver_comparison_CPU}
\setlength{\tabcolsep}{4pt}
\begin{tabular}{llccc}
\toprule
\textbf{Dataset} & \textbf{Method}
& \textbf{Final $\ell_1$ error}
& \textbf{Total time (s)}
& \textbf{Time/update ($\mu$s)} \\
\midrule

\multirow{5}{*}{Circles $\rightarrow$ Checkerboard}
& SAG & $\mathbf{6.259\times10^{-4} \pm 1.006\times10^{-4}}$ & $37.548 \pm 0.287$ & $187.738 \pm 1.437$ \\
& SGD & $4.414\times10^{-2} \pm 3.687\times10^{-3}$ & $43.197 \pm 5.599$ & $215.985 \pm 27.995$ \\
& SSS & $7.456\times10^{-3} \pm 1.760\times10^{-3}$ & $4.538 \pm 0.676$ & $22.691 \pm 3.379$ \\
& SSS cyclic & $1.151\times10^{-3} \pm 4.689\times10^{-4}$ & $3.318 \pm 0.882$ & $16.589 \pm 4.410$ \\
& SSS shuffling & $1.828\times10^{-3} \pm 5.943\times10^{-4}$ & $\mathbf{2.908 \pm 0.158}$ & $\mathbf{14.541 \pm 0.791}$ \\
\midrule

\multirow{5}{*}{Gaussian $\rightarrow$ Swiss roll}
& SAG & $\mathbf{4.990\times10^{-4} \pm 8.129\times10^{-5}}$ & $38.873 \pm 1.526$ & $194.366 \pm 7.628$ \\
& SGD & $2.867\times10^{-2} \pm 8.637\times10^{-3}$ & $38.934 \pm 0.934$ & $194.672 \pm 4.668$ \\
& SSS & $9.092\times10^{-3} \pm 3.341\times10^{-3}$ & $4.566 \pm 0.288$ & $22.830 \pm 1.440$ \\
& SSS cyclic & $5.958\times10^{-4} \pm 4.365\times10^{-4}$ & $3.183 \pm 0.610$ & $15.917 \pm 3.050$ \\
& SSS shuffling & $1.226\times10^{-3} \pm 7.976\times10^{-4}$ & $\mathbf{3.083 \pm 0.227}$ & $\mathbf{15.417 \pm 1.137}$ \\
\midrule

\multirow{5}{*}{Moons $\rightarrow$ Gaussian grid}
& SAG & $\mathbf{5.089\times10^{-4} \pm 6.394\times10^{-5}}$ & $66.700 \pm 32.197$ & $333.499 \pm 160.986$ \\
& SGD & $2.177\times10^{-1} \pm 1.228\times10^{-2}$ & $59.215 \pm 34.910$ & $296.076 \pm 174.549$ \\
& SSS & $5.296\times10^{-2} \pm 5.923\times10^{-3}$ & $5.928 \pm 2.901$ & $29.640 \pm 14.506$ \\
& SSS cyclic & $5.416\times10^{-3} \pm 1.342\times10^{-3}$ & $4.695 \pm 0.234$ & $23.474 \pm 1.171$ \\
& SSS shuffling & $9.658\times10^{-3} \pm 2.034\times10^{-3}$ & $\mathbf{4.150 \pm 1.196}$ & $\mathbf{20.751 \pm 5.981}$ \\
\bottomrule
\end{tabular}
\end{table}

\begin{figure}[ht!]
    \centering
    \includegraphics[width=0.95\textwidth]{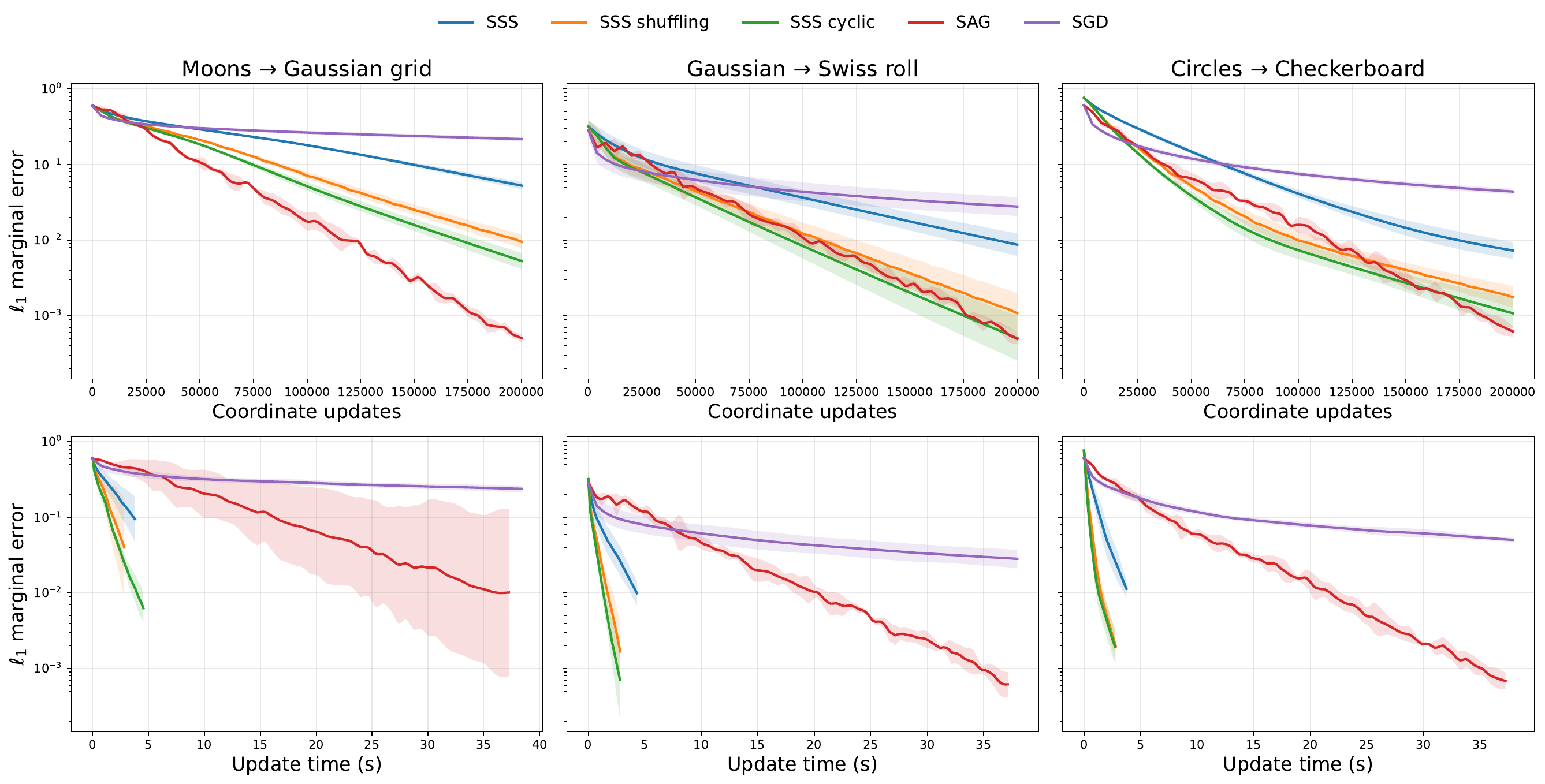}
    \caption{Convergence plots of $\ell_1$-error w.r.t number of updates and time on CPU,averaged over 3 runs.} 
    \label{fig:app:other_solvers_CPU}
\end{figure}

\clearpage
\begin{table*}[t!]
\centering
\caption{Comparison with semi-dual methods on GPU. We report the time to reach $\ell_1\leq10^{-2}$, final $\ell_1$-error, and equivalent kernel passes across various solvers averaged over 3 runs (s.d.in parentheses). Note that for all experiments, SGD did not hit the threshold error within the allocated maximum number of iterations.}
\label{tab:gpu_other_solvers_threshold}
\setlength{\tabcolsep}{5pt}
\begin{tabular}{llccc}
\toprule
\textbf{Dataset} & \textbf{Method} & \textbf{Time (s)} & \textbf{Final $\ell_1$ error} & \textbf{Eq. passes} \\
\midrule
\multirow{6}{*}{4 Gaussians $\rightarrow$ Rotated 4 Gaussians}
& SSS & \shortstack{$6.366$ \\ {\scriptsize $(0.688)$}} & \shortstack{$6.673\times10^{-3}$ \\ {\scriptsize $(1.099\times10^{-3})$}} & \shortstack{$5.33$ \\ {\scriptsize $(0.58)$}} \\
& SSS shuffling & \shortstack{$\mathbf{2.387}$ \\ {\scriptsize $(2.28\times10^{-4})$}} & \shortstack{$6.119\times10^{-3}$ \\ {\scriptsize $(9.520\times10^{-6})$}} & \shortstack{$\mathbf{2.00}$ \\ {\scriptsize $(0)$}} \\
& SSS cyclic & \shortstack{$2.387$ \\ {\scriptsize $(2.15\times10^{-4})$}} & \shortstack{$5.610\times10^{-3}$ \\ {\scriptsize $(2.633\times10^{-5})$}} & \shortstack{$\mathbf{2.00}$ \\ {\scriptsize $(0)$}} \\
& Sinkhorn & \shortstack{$4.461$ \\ {\scriptsize $(4.56\times10^{-4})$}} & \shortstack{$9.737\times10^{-3}$ \\ {\scriptsize $(0)$}} & \shortstack{$4.00$ \\ {\scriptsize $(0)$}} \\
& SAG & \shortstack{$9.471$ \\ {\scriptsize $(0.748)$}} & \shortstack{$8.057\times10^{-3}$ \\ {\scriptsize $(1.365\times10^{-3})$}} & \shortstack{$7.33$ \\ {\scriptsize $(0.58)$}} \\
\midrule
\multirow{6}{*}{8 Gaussians $\rightarrow$ Noisy Ring}
& SSS & \shortstack{$20.308$ \\ {\scriptsize $(3.48\times10^{-3})$}} & \shortstack{$9.529\times10^{-3}$ \\ {\scriptsize $(1.059\times10^{-4})$}} & \shortstack{$17.00$ \\ {\scriptsize $(0)$}} \\
& SSS shuffling & \shortstack{$11.949$ \\ {\scriptsize $(0.015)$}} & \shortstack{$9.053\times10^{-3}$ \\ {\scriptsize $(8.123\times10^{-6})$}} & \shortstack{$10.00$ \\ {\scriptsize $(0)$}} \\
& SSS cyclic & \shortstack{$\mathbf{10.791}$ \\ {\scriptsize $(0.069)$}} & \shortstack{$8.658\times10^{-3}$ \\ {\scriptsize $(5.453\times10^{-7})$}} & \shortstack{$\mathbf{9.00}$ \\ {\scriptsize $(0)$}} \\
& Sinkhorn & \shortstack{$35.708$ \\ {\scriptsize $(5.38\times10^{-3})$}} & \shortstack{$9.757\times10^{-3}$ \\ {\scriptsize $(0)$}} & \shortstack{$32.00$ \\ {\scriptsize $(0)$}} \\
& SAG & \shortstack{$38.803$ \\ {\scriptsize $(0.046)$}} & \shortstack{$9.662\times10^{-3}$ \\ {\scriptsize $(2.020\times10^{-5})$}} & \shortstack{$30.00$ \\ {\scriptsize $(0)$}} \\
\midrule
\multirow{6}{*}{Uniform Disk $\rightarrow$ Two Rings}
& SSS& \shortstack{$8.359$ \\ {\scriptsize $(9.58\times10^{-4})$}} & \shortstack{$8.970\times10^{-3}$ \\ {\scriptsize $(1.027\times10^{-3})$}} & \shortstack{$7.00$ \\ {\scriptsize $(0)$}} \\
& SSS shuffling & \shortstack{$4.775$ \\ {\scriptsize $(5.87\times10^{-4})$}} & \shortstack{$7.462\times10^{-3}$ \\ {\scriptsize $(1.404\times10^{-5})$}} & \shortstack{$4.00$ \\ {\scriptsize $(0)$}} \\
& SSS cyclic & \shortstack{$\mathbf{3.581}$ \\ {\scriptsize $(5.55\times10^{-4})$}} & \shortstack{$9.504\times10^{-3}$ \\ {\scriptsize $(1.861\times10^{-5})$}} & \shortstack{$\mathbf{3.00}$ \\ {\scriptsize $(0)$}} \\
& Sinkhorn & \shortstack{$13.383$ \\ {\scriptsize $(8.18\times10^{-4})$}} & \shortstack{$8.735\times10^{-3}$ \\ {\scriptsize $(0)$}} & \shortstack{$12.00$ \\ {\scriptsize $(0)$}} \\
& SAG & \shortstack{$12.482$ \\ {\scriptsize $(0.746)$}} & \shortstack{$9.653\times10^{-3}$ \\ {\scriptsize $(2.099\times10^{-4})$}} & \shortstack{$9.67$ \\ {\scriptsize $(0.58)$}} \\
\bottomrule
\end{tabular}
\end{table*}

\clearpage
\begin{table}[t!]
\centering
\caption{Under the same setting as in Table \ref{tab:gpu_other_solvers_threshold}, we report the $\ell_1$-error and time taken for 10 equivalent kernel passes from a single run.}
\label{tab:gpu_fixed_passes}
\setlength{\tabcolsep}{6pt}
\begin{tabular}{clccc}
\toprule
\textbf{Passes} & \textbf{Method} & \textbf{$\ell_1$ error} & \textbf{Time (s)} & \textbf{Memory (GB)} \\
\midrule
\multirow{6}{*}{2}
& SSS & $6.230\times10^{-2}$ & $2.401$ & $0.143$ \\
& SSS shuffling & $3.011\times10^{-2}$ & $2.396$ & $0.143$ \\
& SSS cyclic    & $\mathbf{2.941\times10^{-2}}$ & $2.397$ & $0.143$ \\
& Sinkhorn      & $4.258\times10^{-2}$ & $2.283$ & $0.143$ \\
& SAG           & $1.400\times10^{-1}$ & $2.592$ & $0.283$ \\
& SGD           & $2.597\times10^{-1}$ & $2.632$ & $0.281$ \\
\midrule
\multirow{6}{*}{4}
& SSS   & $3.042\times10^{-2}$ & $4.777$ & $0.143$ \\
& SSS shuffling & $2.184\times10^{-2}$ & $4.776$ & $0.143$ \\
& SSS cyclic    & $\mathbf{2.037\times10^{-2}}$ & $4.774$ & $0.143$ \\
& Sinkhorn      & $3.491\times10^{-2}$ & $4.470$ & $0.143$ \\
& SAG           & $4.216\times10^{-2}$ & $5.187$ & $0.283$ \\
& SGD           & $2.555\times10^{-1}$ & $5.155$ & $0.281$ \\
\midrule
\multirow{6}{*}{6}
& SSS   & $2.424\times10^{-2}$ & $7.162$ & $0.143$ \\
& SSS shuffling & $1.621\times10^{-2}$ & $7.163$ & $0.143$ \\
& SSS cyclic    & $\mathbf{1.443\times10^{-2}}$ & $7.163$ & $0.143$ \\
& Sinkhorn      & $3.112\times10^{-2}$ & $6.695$ & $0.143$ \\
& SAG           & $3.357\times10^{-2}$ & $7.761$ & $0.283$ \\
& SGD           & $2.523\times10^{-1}$ & $7.742$ & $0.281$ \\
\midrule
\multirow{6}{*}{8}
& SSS  & $2.004\times10^{-2}$ & $9.551$ & $0.143$ \\
& SSS shuffling & $1.209\times10^{-2}$ & $9.548$ & $0.143$ \\
& SSS cyclic    & $\mathbf{1.026\times10^{-2}}$ & $9.548$ & $0.143$ \\
& Sinkhorn      & $2.810\times10^{-2}$ & $8.927$ & $0.143$ \\
& SAG           & $2.842\times10^{-2}$ & $10.345$ & $0.283$ \\
& SGD           & $2.497\times10^{-1}$ & $10.316$ & $0.281$ \\
\midrule
\multirow{6}{*}{10}
& SSS   & $1.679\times10^{-2}$ & $11.936$ & $0.143$ \\
& SSS shuffling & $9.046\times10^{-3}$ & $11.932$ & $0.143$ \\
& SSS cyclic    & $\mathbf{7.305\times10^{-3}}$ & $11.933$ & $0.143$ \\
& Sinkhorn      & $2.556\times10^{-2}$ & $11.159$ & $0.143$ \\
& SAG           & $2.493\times10^{-2}$ & $12.922$ & $0.283$ \\
& SGD           & $2.474\times10^{-1}$ & $12.903$ & $0.281$ \\
\bottomrule
\end{tabular}
\end{table}

\begin{table}[H]
\centering
\caption{Comparing the empirical performance between SSS and tuned semi-dual methods. We report the total update time to reach $10^{-2}$  $\ell_1$ marginal error (mean $\pm$ sample s.d.) over three runs on 8 Gaussians $\rightarrow$ Noisy Ring.}
\label{tab:tuned_baselines}
\begin{tabular}{lccc}
\toprule
Method & Tuned learning rate & Total update time (s) & Time for hyperparameter tuning (s)\\
\midrule
SSS cyclic    &     -        & $10.766583 \pm 0.000813$ &  -\\
SAG tuned & $\eta=1.0$     & $\mathbf{8.476862 \pm 0.001223}$ &  \\
SGD tuned & $\eta_0=3.0$ & Did not reach threshold error&  \\
SSS & -       & $22.147679 \pm 0.009989$ & -\\
\bottomrule
\end{tabular}
\end{table}

\clearpage
\subsubsection{Comparison with other methods (Appendix \ref{subsec:apx:accelerated_sinkhorn})}
\begin{table*}[h]
\centering
\caption{Comparing SSS cyclic against accelerated Sinkhorn variants and semi-dual L-BFGS. We report the total update time, mean time per update (s.d. in parentheses) as well as the final $\ell_1$-error achieved. Note that the timed unit is one minibatch update for SSS, one full iteration for SK-SOR and Anderson SK, and one objective--gradient evaluation for L-BFGS.}
\label{tab:gpu_accelerated_baselines}
\setlength{\tabcolsep}{4pt}
\renewcommand{\arraystretch}{0.95}
\begin{tabular}{llcccc}
\toprule
\textbf{Dataset} & \textbf{Method}
& \shortstack{\textbf{Total update}\\\textbf{time (s)}}
& \shortstack{\textbf{Time per}\\\textbf{unit (ms)}}
& \shortstack{\textbf{Final}\\\textbf{$\ell_1$-error}}
& \shortstack{\textbf{Full update}\\\textbf{scans}} \\
\midrule
\multirow{4}{*}{\shortstack[l]{4 Gaussians $\rightarrow$\\Rotated 4 Gaussians}}
& SSS cyclic
& \shortstack{$\mathbf{2.000}$\\{\scriptsize $(3.94\times10^{-4})$}}
& \shortstack{$\mathbf{28.573}$\\{\scriptsize $(5.63\times10^{-3})$}}
& $5.774\times10^{-3}$ & $2$ \\
& Adaptive SK-SOR
& \shortstack{$16.725$\\{\scriptsize $(0.013)$}}
& \shortstack{$1858.285$\\{\scriptsize $(1.402)$}}
& $6.084\times10^{-3}$ & $18$ \\
& Anderson SK
& \shortstack{$3.714$\\{\scriptsize $(2.26\times10^{-4})$}}
& \shortstack{$1856.802$\\{\scriptsize $(0.113)$}}
& $7.599\times10^{-3}$ & $4$ \\
& Semi-dual L-BFGS
& \shortstack{$6.069$\\{\scriptsize $(3.88\times10^{-4})$}}
& \shortstack{$1517.316$\\{\scriptsize $(0.097)$}}
& $7.524\times10^{-3}$ & $4$ \\
\midrule
\multirow{4}{*}{\shortstack[l]{8 Gaussians $\rightarrow$\\Noisy Ring}}
& SSS cyclic
& \shortstack{$\mathbf{9.031}$\\{\scriptsize $(0.059)$}}
& \shortstack{$\mathbf{28.670}$\\{\scriptsize $(0.187)$}}
& $8.990\times10^{-3}$ & $9$ \\
& Adaptive SK-SOR
& \shortstack{$16.758$\\{\scriptsize $(0.100)$}}
& \shortstack{$1862.053$\\{\scriptsize $(11.157)$}}
& $5.642\times10^{-3}$ & $18$ \\
& Anderson SK
& \shortstack{$9.341$\\{\scriptsize $(0.119)$}}
& \shortstack{$1868.227$\\{\scriptsize $(23.834)$}}
& $7.485\times10^{-3}$ & $10$ \\
& Semi-dual L-BFGS
& \shortstack{$10.627$\\{\scriptsize $(0.016)$}}
& \shortstack{$1518.087$\\{\scriptsize $(2.279)$}}
& $3.834\times10^{-3}$ & $7$ \\
\midrule
\multirow{4}{*}{\shortstack[l]{Uniform Disk $\rightarrow$\\Two Rings}}
& SSS cyclic
& \shortstack{$\mathbf{2.999}$\\{\scriptsize $(5.96\times10^{-4})$}}
& \shortstack{$\mathbf{28.558}$\\{\scriptsize $(5.67\times10^{-3})$}}
& $9.774\times10^{-3}$ & $3$ \\
& Adaptive SK-SOR
& \shortstack{$20.434$\\{\scriptsize $(0.022)$}}
& \shortstack{$1857.615$\\{\scriptsize $(2.038)$}}
& $4.394\times10^{-3}$ & $22$ \\
& Anderson SK
& \shortstack{$9.285$\\{\scriptsize $(2.28\times10^{-3})$}}
& \shortstack{$1856.961$\\{\scriptsize $(0.456)$}}
& $8.904\times10^{-4}$ & $10$ \\
& Semi-dual L-BFGS
& \shortstack{$9.103$\\{\scriptsize $(2.38\times10^{-3})$}}
& \shortstack{$1517.230$\\{\scriptsize $(0.397)$}}
& $9.273\times10^{-3}$ & $6$ \\
\bottomrule
\end{tabular}
\end{table*}

\end{document}